\pdfoutput=1
\documentclass{article}
\usepackage{preprint,times}
\usepackage{amsmath,amssymb,booktabs,graphicx,longtable,array,multirow,wrapfig}
\usepackage{subcaption}
\usepackage{hyperref,url}
\usepackage{xcolor}
\hypersetup{hidelinks}
\title{What Does Logit Distillation Preserve in\\ Pre-Trained Class-Incremental Learning?}
\author{%
Chaofan Pan \quad Yonghao Li \quad Xin Yang\thanks{Corresponding author.}\\[4pt]
\normalfont Southwestern University of Finance and Economics\\[2pt]
{\small\normalfont\texttt{pan.chaofan@foxmail.com}, \texttt{liyonghao@swufe.edu.cn}, \texttt{yangxin@swufe.edu.cn}}%
}
\begin{document}
\maketitle
\begin{abstract}
Stored-logit replay mitigates forgetting in class-incremental learning by caching earlier outputs of the model and regressing to them during later training.
With a fixed classification head, however, every saved example also carries outputs for classes that had no positive training examples at the time of storage.
Discarding those coordinates and distilling only over classes already observed appears to be a harmless simplification.
We investigate what these omitted constraints preserve and show that the simplification is not harmless.
Removing them consistently eases the acquisition of new classes, yet its net effect on final accuracy reverses across training settings.
Amplifying the masked distillation gradient to match the full-gradient magnitude at the same model state does not recover full-distillation accuracy, and the remaining loss concentrates in discrimination between tasks rather than classification within a task.
Local gradient probes and partial-restoration experiments explain why.
Many omitted coordinates correspond to classes learned after the example was stored, so constraining them restricts updates that later tasks rely on.
Restoring only these later-learned coordinates reproduces most of the masking effect whether masking lowers or raises accuracy, whereas restoring coordinates for classes that remain unseen has a much smaller impact.
For classifiers evaluated without post-hoc bias correction, the gap between within-task and all-class accuracy also widens under temperature-scaled KL distillation, seen-class-only cross-entropy simulating an expanding head, and slow-learner fine-tuning.
Stored-logit constraints therefore shape cross-task discrimination in a way that scalar strength alone does not explain, and their value depends on which updates they restrict rather than on how strongly they constrain.

\end{abstract}
\section{Introduction}

A continual learner must preserve useful knowledge without losing the ability to learn what comes next. In class-incremental learning, this tension arises as new classes expand the classification problem \citep{de2021continual,zhou2024class}. Distillation offers a natural response by constraining the updated model to preserve earlier predictions \citep{li2017learning,rebuffi2017icarl}, and stored-logit replay implements this idea by saving historical outputs alongside replayed examples \citep{buzzega2020dark}. Yet preserving a prediction and preserving useful knowledge are not the same operation. A constraint that reduces forgetting can also make new classes harder to acquire, and this cost is rarely visible from a forgetting score alone.

Pre-trained representations sharpen this question. They support useful distinctions before incremental training begins, but adaptation can change those distinctions in ways that later tasks depend on \citep{zhou2025revisiting,wang2022learning}. Distillation must therefore decide which outputs should remain stable and which should be allowed to change. Judging that decision requires examining the constraints themselves, asking what each of them actually preserves, rather than reading only the final forgetting score.

Stored-logit replay exposes this balance in a particularly revealing form. In this family of methods, an example is saved together with the outputs that the model produced when the example entered memory \citep{buzzega2020dark}. When the classification head contains all classes from the outset, as is common in pre-trained pipelines, these stored outputs also cover classes not yet encountered in training. At the moment an example is stored, the model has received no positive training examples of those classes, although full-head cross-entropy already updates their output weights as negative classes. It therefore seems reasonable to discard these \emph{unseen-at-storage} outputs and distill only over classes already observed. Whether this simplification is harmless, however, is not obvious: even outputs recorded without positive examples of those classes restrict how the shared representation is allowed to move, and later tasks must be learned within those restrictions. \emph{Does removing these constraints improve learning, or does it discard a useful source of stability?}

\begin{figure}[t]
\centering
\includegraphics[width=.85\linewidth]{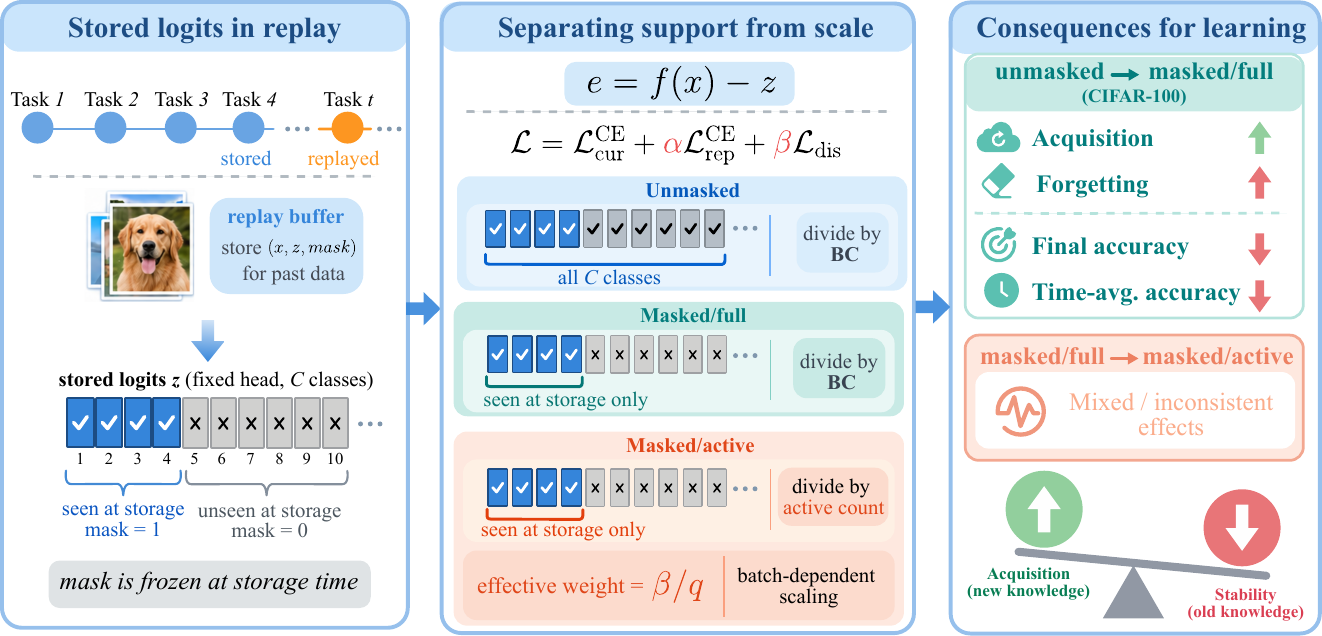}
\caption{Separating support from scale in stored-logit distillation. Masked/full removes unseen-at-storage errors; masked/active additionally amplifies the retained terms by $1/q$, where $q$ is the active-coordinate fraction. The right panel summarizes the CIFAR-100 results, not a universal tradeoff. Section~\ref{sec:decomposition} defines the objective and symbols. ImageNet-100 experiments test setting dependence and same-state gradient-norm compensation.}
\label{fig:mechanism}
\vspace{-7mm}
\end{figure}

This paper answers this question for stored-logit replay. Doing so requires more than a direct comparison, because removing a constraint rarely comes alone. Masking the unseen-at-storage outputs removes error terms from the distillation loss, but the standard objective averages over the outputs that remain, so every retained term silently receives a larger weight. A comparison that changes both choices at once cannot attribute its outcome to either. We therefore decompose the objective into its support, its averaging denominator, and its nominal distillation weight, as Figure~\ref{fig:mechanism} illustrates, within a DER++-style \citep{buzzega2020dark} recipe that combines current-data classification, label-based replay, and stored-logit regression. This decomposition allows us to delete the unseen-at-storage constraints with or without the induced amplification of the remaining terms, and to observe what each choice costs and buys.

The results of this separation do not match the cleanup intuition. On CIFAR-100, deleting the unseen-at-storage constraints improves the acquisition of new classes but worsens forgetting and accuracy, and this tradeoff is consistent across the tested class orders and distillation weights in both pipelines. On ImageNet-100, the same deletion instead improves acquisition, retention, and both accuracy measures in one pipeline. The operation is therefore neither harmless nor universally harmful; its net value depends on the training setting. This contrast sharpens the central question: does the value of the omitted constraints come from how strongly they restrict an update, or from which update directions they constrain?

We answer this question with a compensation test. The masked distillation gradient is amplified to match the full-gradient norm at the same model state and replay batch, so that any remaining difference reflects the direction of the constraint rather than its magnitude at that state. If the strength of the constraint were the whole story, this compensation should close the gap. It does not: across a separate set of ImageNet-100 order--seed pairs, the masked direction at matched magnitude still loses substantial final accuracy in both pipelines, and the loss concentrates in cross-task discrimination rather than within-task classification. Local probes of loss residuals and parameter gradients point to an explanation: many omitted coordinates correspond to classes learned after the targets were stored, so the removed terms constrain features that later tasks actively use, not only untouched future outputs. Restoring one group of omitted coordinates at a time confirms this mechanism during training: the constraints on classes learned after storage account for most of the masking effect in both directions, and the widening gap between within-task and all-class accuracy persists when the distillation loss, classification-loss support, and learning rates change. Together, these results support a central finding: \emph{stored-logit constraints shape cross-task discrimination in a way that their magnitude alone does not explain, and their value must be judged by which updates they restrict rather than by how strongly they constrain}.

Our contributions are as follows.
\begin{itemize}
\setlength{\itemsep}{1pt}
\item We decompose stored-logit distillation into support, averaging denominator, and nominal weight, and show that changing several of these choices at once, as complete recipes do, can obscure the underlying component tradeoffs.
\item We show with paired CIFAR-100 and ImageNet-100 experiments that restricting the support improves acquisition at a stability cost across class orders and distillation weights, and that this tradeoff reverses in one ImageNet-100 pipeline, where all outcomes improve.
\item We test a scalar-strength explanation with same-state gradient-norm matching on the distillation component across seven independent ImageNet-100 order--seed pairs and static weights up to sixty-four times the default weight, locate the accuracy loss primarily in the gap between within-task and all-class accuracy, and show through local gradient measurements and four-arm partial restoration that constraints on classes learned after storage drive the masking effect.
\item We show that the widening within-to-all-class accuracy gap persists under temperature-scaled KL distillation, seen-class-only cross-entropy simulating an expanding head, slow-learner fine-tuning, additional vision and text benchmarks, and public stored-logit replay implementations, while constraints on still-unseen classes carry a much smaller measured impact than constraints on later-learned classes.
\end{itemize}

\section{Related Work}

Continual learning methods constrain parameters, predictions, or training data to reduce forgetting \citep{kirkpatrick2017overcoming,li2017learning,chaudhry2019tiny}, and class-incremental learning additionally requires distinguishing old and new classes without task identifiers \citep{vandeven2019scenarios,zhou2024class}. Distillation supports this goal through prediction preservation in Learning without Forgetting and iCaRL or through feature preservation in PODNet \citep{li2017learning,rebuffi2017icarl,douillard2020podnet}. Replay-based variants revisit stored examples together with their predictions: Dark Experience Replay regresses to stored logits and DER++ adds label-based replay \citep{chaudhry2019tiny,buzzega2020dark}, X-DER handles subsequently learned classes through target updates, future-output preparation, and constraints on past and future outputs \citep{boschini2022class}, and Idempotent Experience Replay constrains predictions through an idempotence objective \citep{liu2026ider}. LiDER and STAR add Lipschitz regularization and weight perturbation to such replay \citep{bonicelli2022lider,eskandar2025star}, and with abundant memory, weight space consolidation restores the plasticity that replay loses \citep{cho2026forget}. We study the fixed-target setting, separating support deletion, averaging, and weight rather than changing the targets or how predictions are preserved. Appendix~\ref{app:concurrent} discusses concurrent work examining the temporal structure of stored predictions in fixed-head logit replay.

Pre-training changes the balance between generalization and adaptation in class-incremental learning \citep{zhou2025revisiting}. Prompt-based methods control adaptation through learned prompts \citep{wang2022learning,wang2022dualprompt,smith2023coda}, while random projections and low-rank updates offer alternative ways to use a pre-trained model \citep{mcdonnell2023ranpac,liang2024inflora,he2025cl,wu2025sdlora}. Because architecture also affects continual learning behavior \citep{mirzadeh2022architecture}, we estimate objective-level effects within two fixed pipelines, treating architecture, checkpoint, and training recipe as a joint setting in our main comparisons rather than attributing differences to architecture alone.

Forgetting and intransigence distinguish retaining earlier tasks from learning later ones \citep{chaudhry2018riemannian}, and metric and protocol studies caution against judging a continual learner through one score \citep{diazrodriguez2018dontforget,hsu2018reevaluating,soutif2023comprehensive}. Relative measures introduce a reference for interpreting performance \citep{hayes2018newmetrics,serra2018hat,michel2023newmetrics}. We evaluate acquisition throughout the sequence alongside forgetting, final accuracy, and time-averaged accuracy to expose the learning costs of preservation, with relative repair supplying additional effect-size context.

\section{Setting and Evaluation}
\label{sec:setting}

To determine what a constraint preserves, we measure both what the learner acquires and what remains after later updates. We study continual learning over a sequence of $T$ disjoint class groups. At each stage $t$, the learner receives training examples from the current group and maintains a bounded memory for replay. Evaluation requires discrimination among all observed classes without task identifiers, using the trained classifier directly without post-hoc bias correction or task-level score offsets. Let $A_{t,k}\in[0,1]$ denote the accuracy on group $k$ after completing stage $t$. The four metrics below capture complementary aspects of this learning trajectory. We refer to the seven-condition, two-pipeline evaluation that follows as the \emph{component study}. These metrics average task-level quantities in fraction units, with differences in percentage points (pp) unless stated otherwise. Each task contains an equal number of classes.

\paragraph{Stored-logit replay.}
When example $i$ enters the bounded memory, the learner stores its input $x_i$, its label $y_i$, the logit vector $z_i\in\mathbb{R}^C$ that the current model produces for it, and the set of classes observed so far. Later stages replay stored examples with a cross-entropy term on the stored label and a regression term that keeps the current logits close to $z_i$ \citep{buzzega2020dark}. With a fixed $C$-output head, $z_i$ also contains outputs for classes that had no positive training examples when the example was stored, so distilling them appears unnecessary, and implementations that grow the head omit them by construction. Their role nevertheless changes over the sequence: with ten classes per task, an example stored during the first task and replayed during the fifth carries ten outputs for classes seen at storage, forty for classes learned since storage, and fifty for classes that remain unseen. Section~\ref{sec:decomposition} formalizes these groups, and Appendix~\ref{app:settings} specifies when examples enter memory and how their targets are recorded.

\paragraph{Acquisition, retention, and overall performance.}
Acquisition measures how well each group is learned when it first appears. Final average accuracy (FAA) measures the final classifier, whereas time-averaged incremental accuracy ($\mathrm{AIA}_{\mathrm{time}}$) also tracks performance along the way:
\begin{align}
\mathrm{Acquisition}&=\frac{1}{T}\sum_{t=1}^{T}A_{t,t}, &
\mathrm{FAA}&=\frac{1}{T}\sum_{k=1}^{T}A_{T,k},\label{eq:accuracy}\\
\mathrm{AIA}_{\mathrm{time}}&=\frac{1}{T}\sum_{t=1}^{T}\frac{1}{t}\sum_{k=1}^{t}A_{t,k}.&&\nonumber
\end{align}
We also report \emph{final old-task accuracy}, $\frac{1}{T-1}\sum_{k=1}^{T-1}A_{T,k}$, which averages the final-stage accuracies of all but the last group, isolating retained performance from the final acquisition stage.
Average forgetting (AF) measures the decline of each earlier task from its best observed accuracy:
\begin{equation}
\mathrm{AF}=\frac{1}{T-1}\sum_{k=1}^{T-1}\left(\max_{k\leq j\leq T}A_{j,k}-A_{T,k}\right).
\label{eq:af}
\end{equation}
The last task is excluded because no subsequent learning stage follows it. Including the final stage in the maximum makes this quantity nonnegative. Because an intervention can change the peak as well as the subsequent decline, a lower AF must be interpreted alongside acquisition and accuracy. We measure acquisition over the full sequence rather than substituting the final current-task accuracy $A_{T,T}$.

\paragraph{Controlled study.}
The component study splits CIFAR-100 \citep{Krizhevsky09learningmultiple} into ten tasks of ten classes. Five random class orders (exact sequences in Appendix~\ref{app:classorders}), three optimization seeds per order, and seven conditions give 210 runs across two pre-trained pipelines: ResNet-18 from ImageNet-1K and ViT-Tiny from AugReg ImageNet-21K followed by ImageNet-1K fine-tuning \citep{steiner2021train}. Both update all parameters with a randomly initialized, fixed 100-output head and $224\times224$ inputs. Training uses 2,000 memory examples, 20 epochs per stage, batches of 64, and SGD with initial learning rate $.005$. Replay reuses stored augmented inputs and fixed logits, with sampling and memory-update streams paired across conditions. Appendix~\ref{app:settings} specifies storage semantics and differences from reference DER++, and Appendix~\ref{app:statistics} gives transformations and randomization settings. We use \emph{retention} for preserved earlier performance, reflected in lower AF and higher final old-task accuracy.

\paragraph{Paired effects and uncertainty.}
We define each component effect as the treatment-minus-control difference within the same pipeline, class order, and optimization seed. We average paired differences over the three seeds within each order, then take the unweighted mean over five orders. Component-effect tables report pointwise 95\% Student-$t$ intervals over these order means, as do the error bars in Figure~\ref{fig:scale} and Appendix Figure~\ref{fig:weight}. A positive AF effect indicates increased forgetting, whereas positive effects on the other three outcomes indicate improvement. Appendix~\ref{app:statistics} gives exact two-sided sign-flip sensitivities, Holm-adjusted $p$-values, and leave-one-order-out (LOO) summaries. With five orders, the minimum possible two-sided exact $p$-value is $.0625$. We therefore emphasize effect sizes and directional consistency without claiming multiplicity-adjusted significance. Appendix~\ref{app:reproducibility} lists the pre-specified design, run inventory, and reproduction requirements.

\section{Disentangling Distillation Support and Scale}
\label{sec:decomposition}

A stored-logit objective specifies which outputs should remain stable and how strongly to penalize their changes. Masking and averaging can alter both choices together, so we change one at a time with replay examples and classification losses fixed.

Let $x_i$ and $z_{ic}$ denote the input and stored logit for replay example $i$ and class coordinate $c$, and let $e_{ic}=f_\theta(x_i)_c-z_{ic}$ be the deviation of the current pre-softmax output of the parameterized model $f_\theta$ from that stored value. A replay batch contains $B$ examples, and the fixed head has $C$ outputs. We attach a binary mask $M_{ic}$ to each example: it equals one for classes observed when that example entered memory. The mask remains fixed even after more classes arrive. For example, an image saved at the first ten-class task retains ten active coordinates when replayed during the final task. The other outputs exist in the head but do not provide access to future examples or labels.

When example $i$ is replayed during stage $t$, we partition the $C$ output coordinates relative to its storage stage into three disjoint subsets, namely $S_i$ for classes already observed at storage ($M_{ic}=1$), $N_i(t)$ for classes introduced after storage up to stage $t$, and $F_i(t)$ for classes still unseen at stage $t$. We write $S$, $N$, and $F$ when the example and stage are clear. As training progresses, classes move from $F$ into $N$ while $S$ remains fixed, so omitting $F$ from the loss at replay time does not by itself eliminate storing future coordinates when an example enters memory.

We compare three regression losses in the component study:
\begin{align}
\mathcal{L}_{\mathrm{unmasked}}&=\frac{1}{BC}\sum_{i,c}e_{ic}^{2},\label{eq:losses}  \quad
\mathcal{L}_{\mathrm{mask,full}}&=\frac{1}{BC}\sum_{i,c}M_{ic}e_{ic}^{2}, \quad
\mathcal{L}_{\mathrm{mask,active}}&=\frac{\sum_{i,c}M_{ic}e_{ic}^{2}}{\sum_{i,c}M_{ic}}.
\end{align}
The training objective is $\mathcal{L}_{\mathrm{cur\,CE}}+\alpha \mathcal{L}_{\mathrm{rep\,CE}}+\beta \mathcal{L}_{\mathrm{dis}}$, where $\mathcal{L}_{\mathrm{cur\,CE}}$ is the cross-entropy (CE) on current-task examples, $\mathcal{L}_{\mathrm{rep\,CE}}$ is the cross-entropy on replayed inputs and their stored labels, $\mathcal{L}_{\mathrm{dis}}$ is one of the regression losses in Equation~\ref{eq:losses}, and $\alpha=.1$. In this notation, $\beta$ always multiplies the logit-regression loss. With the unmasked loss, this objective is the DER++ objective \citep{buzzega2020dark}, which assigns the names $\alpha$ and $\beta$ to the opposite terms. Our implementation draws one replay minibatch for both replay terms, as Appendix~\ref{app:settings} details, and Appendix Table~\ref{tab:ctrl-symbols} lists all symbols. Both cross-entropy terms use the full head during training unless stated otherwise. Table~\ref{tab:design} summarizes the seven conditions formed by the loss variants and weights.

\paragraph{Support restriction and four-arm attribution.}
At each fixed $\beta\in\{.1,.5\}$, we compare masked/full ($\mathrm{M}$, constraining $S$) with unmasked distillation ($\mathrm{U}$, constraining $S\cup N\cup F$). The denominator remains $BC$, so the intervention deletes precisely the error terms in $N\cup F$. This contrast measures the total deletion effect, including changes in objective and gradient magnitude. Throughout the paper, every pairwise comparison $X - Y$ denotes arm $X$ minus arm $Y$ within the same pipeline, class order, and seed, so support restriction is always oriented as $\mathrm{M} - \mathrm{U}$. To attribute this deletion effect separately to $N$ and $F$, Section~\ref{sec:addback} adds two intermediate full-denominator arms constraining $S\cup N$ and $S\cup F$, enabling direct comparisons of adding $N$ with or without $F$ and adding $F$ with or without $N$.

\paragraph{Active-output averaging.}
\emph{Active-output averaging} compares masked/active with masked/full at the same weight, changing only the reduction denominator. Let $q=\sum_{i,c}M_{ic}/(BC)>0$ be the active fraction. On a common batch and error tensor,
\begin{equation}
\mathcal{L}_{\mathrm{mask,active}}=q^{-1}\mathcal{L}_{\mathrm{mask,full}}.
\label{eq:scale}
\end{equation}
For a batch with one tenth of the coordinates active, averaging multiplies each retained error term by ten. In general, it applies an effective weight $\beta/q$ to both the masked loss and its parameter gradient at the same state. Because memory contains examples stored at different stages, $q$ varies across batches, making this an implicit weight schedule. Appendix Table~\ref{tab:diagnostics} summarizes the measured active fractions and resulting trajectories. The identity concerns a common state and batch, not average losses along separately trained trajectories.

\begin{wraptable}[12]{r}{0.5\textwidth}
\centering
\vspace{-5mm}
\renewcommand{\arraystretch}{0.75}
\caption{Seven-condition design grouped by support, averaging denominator, and nominal weight $\beta$. All conditions share current-data and replay cross-entropy terms. Experience replay (ER) sets distillation weight $\beta=0$.}
\label{tab:design}
\scriptsize
\begin{tabular}{l|p{1.4cm}cc}
\toprule
\renewcommand{\arraystretch}{0.7}
\textbf{Condition} & \textbf{Support} & \textbf{Denominator} & \textbf{Weight} $\boldsymbol{\beta}$ \\
\midrule
ER & None & --- & $0$ \\
\midrule
Unmasked & All head outputs & $BC$ & $.1$, $.5$ \\
Masked/full & \multirow{2}{*}{Seen at storage} & $BC$ & $.1$, $.5$ \\
Masked/active & & $\sum_{i,c}M_{ic}$ & $.1$, $.5$ \\
\bottomrule
\end{tabular}

\end{wraptable}

\paragraph{Static weighting.}
The batch-dependent scaling above motivates a comparison with explicit weight changes. For the unmasked objective, we compare $\beta=0$ with $.1$, and $.1$ with $.5$, distinguishing the introduction of distillation from the strengthening of an existing constraint. The $\beta=0$ condition supplies an experience replay (ER) control under the same implementation. These compare specified objectives with a fixed ER control, not independently tuned methods.

\paragraph{Matching magnitude while retaining the masked direction.}
Neither a shared nominal weight nor active-output averaging equates parameter-gradient norms. To test whether matching the current-state distillation gradient magnitude recovers the effect of full distillation, let $g_U=\nabla_\theta\mathcal L_{\mathrm{unmasked}}$ and $g_M=\nabla_\theta\mathcal L_{\mathrm{mask,full}}$ on the same replay batch at the current state of the masked learner. We replace its distillation gradient by
\begin{equation}
\widetilde g_M=\|g_U\|_2\frac{g_M}{\|g_M\|_2},\qquad
g_{\mathrm{train}}=g_{\mathrm{cur\,CE}}+\alpha g_{\mathrm{rep\,CE}}+\beta\widetilde g_M,
\label{eq:normmatch}
\end{equation}
where $g_{\mathrm{cur\,CE}}=\nabla_\theta\mathcal{L}_{\mathrm{cur\,CE}}$ and $g_{\mathrm{rep\,CE}}=\nabla_\theta\mathcal{L}_{\mathrm{rep\,CE}}$ denote the parameter gradients of the current and replay cross-entropy losses, respectively. The norm covers all trainable parameters, and $\beta=.5$ in both treatment and unmasked control. We construct this vector directly, without differentiating the norm ratio or clipping its coefficient. This intervention controls only the magnitude of the distillation gradient at the current state of the masked learner, not its alignment with classification gradients, accumulated optimizer momentum, or gradients across two separately evolving trajectories. Appendix~\ref{app:normmatch} specifies the numerical checks and paired evaluation.

\section{Empirical Findings}
\label{sec:findings}

We begin with the learning consequences of removing unseen-at-storage constraints, then examine why their value differs across settings. Active-output averaging and gradient-norm matching test two increasingly direct ways of compensating for the lost constraint strength. Partial restoration isolates which omitted coordinates drive the effect, recipe and method controls test its scope, and comparisons with ER and complete recipes place these findings in the broader acquisition--stability tradeoff.

\subsection{Removing Constraints Exposes an Acquisition--Stability Tradeoff}

\begin{figure}[t]
\centering
\begin{subfigure}[t]{0.24\linewidth}
  \centering
  \includegraphics[width=\linewidth]{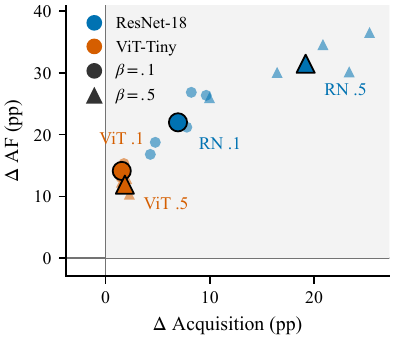}
  \caption{}
  \label{fig:overview-af}
\end{subfigure}
\begin{subfigure}[t]{0.24\linewidth}
  \centering
  \includegraphics[width=\linewidth]{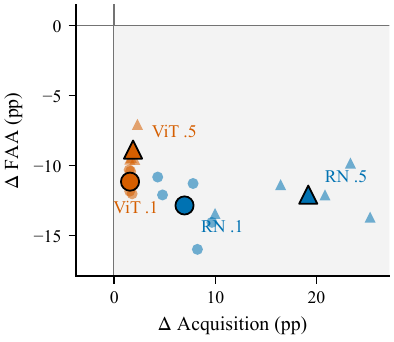}
  \caption{}
  \label{fig:overview-faa}
\end{subfigure}
\begin{subfigure}[t]{0.24\linewidth}
  \centering
  \includegraphics[width=\linewidth]{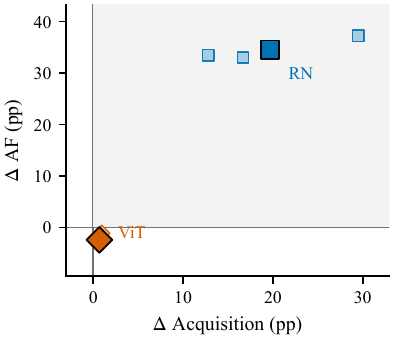}
  \caption{}
  \label{fig:overview-in100-af}
\end{subfigure}
\begin{subfigure}[t]{0.24\linewidth}
  \centering
  \includegraphics[width=\linewidth]{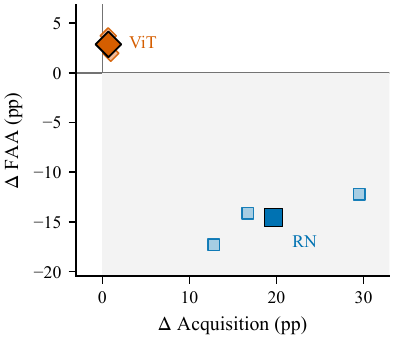}
  \caption{}
  \label{fig:overview-in100-faa}
\end{subfigure}
\caption{More acquisition, more forgetting, with a setting-dependent tradeoff. Masked/full minus unmasked ($\mathrm{M}-\mathrm{U}$) effects at fixed denominator and weight, in pp. $\Delta$AF appears in (a) and (c) and $\Delta$FAA in (b) and (d), both against $\Delta$acquisition. Panels (a) and (b) report CIFAR-100: small points average three paired seeds per order and outlined points average five orders, and circles and triangles denote $\beta=.1$ and $.5$. Panels (c) and (d) report ImageNet-100 at $\beta=.5$: open markers are the three order means and filled markers their average, and squares and diamonds denote ResNet-18 (RN) and ViT-Tiny (ViT). Appendix Tables~\ref{tab:support} and~\ref{tab:in100-support} give all four outcomes and intervals.}
\label{fig:overview}
\end{figure}

On CIFAR-100, removing the unseen-at-storage error terms eases acquiring new classes at a substantial retention cost. Figure~\ref{fig:overview} shows the shift in both pipelines and at both weights: every order mean moves toward higher acquisition and forgetting, and final accuracy falls in every case. Even outputs recorded without positive examples of those classes preserve substantial performance.

This tradeoff is consistent across class orders despite differences in magnitude between pipelines: the mean final-accuracy loss ranges from about 9 to 13 percentage points, and Appendix Table~\ref{tab:support} shows that time-averaged accuracy also decreases. The order-level estimates agree in direction for every pipeline, weight, and outcome, and Appendix Table~\ref{tab:orders} shows that each leave-one-order-out mean retains that direction.

The same deletion need not produce the same tradeoff everywhere. On ImageNet-100, three class orders with three paired seeds each reproduce the ResNet-18 pattern at $\beta=.5$, but yield simultaneous improvements in acquisition, forgetting, and both accuracy metrics for ViT-Tiny, as Figures~\ref{fig:overview-in100-af} and~\ref{fig:overview-in100-faa} show. Final-accuracy effects of $-14.6$ and $+2.9$~pp arise with all three orders agreeing within each pipeline (Appendix Table~\ref{tab:in100-support}). The value of preserving these outputs thus depends on the training setting rather than an architecture label alone.

\paragraph{Where do the outcomes diverge?}
An analysis of the completed trajectories separates classification within a task from competition across tasks, evaluated on the trained classifiers without post-hoc bias correction. Let $W$ denote accuracy when prediction is restricted to the true task, $G=W-A$ the gap to all-class accuracy $A$ (FAA), and $T_{\mathrm{pred}}$ the rate at which the all-class argmax belongs to the true task. The gap $G$ measures examples classified correctly within their true task that fail under all-class prediction, so it omits examples that fail both within their true task and in task selection. Consequently, $G$ and $T_{\mathrm{pred}}$ are distinct quantities and cannot be treated as interchangeable. At $\beta=.5$, support restriction increases both $W$ and $G$ in all four dataset--pipeline settings, while $T_{\mathrm{pred}}$ falls in three of the four settings (Appendix Table~\ref{tab:competition-posthoc}). On the three-order ImageNet-100 ViT-Tiny runs, masking changes $W$, $G$, $A$, and $T_{\mathrm{pred}}$ by $+9.79$, $+6.93$, $+2.86$, and $+2.65$~pp, illustrating that $T_{\mathrm{pred}}$ can rise even while $G$ widens. The identity $A=W-G$ is an accounting decomposition that locates where accuracy changes appear rather than explaining why training produces them, and these three-order estimates come from a separate experiment from the seven-pair study in Section~\ref{sec:normmatch}.

\subsection{Amplifying the Remaining Errors Does Not Consistently Compensate}

Active-output averaging retains the same errors as masked/full regression while increasing their weight by $1/q$ on each batch (Equation~\ref{eq:scale}). In the CIFAR-100 component study, the effects of this first response depend on the pipeline and the nominal weight.

\begin{figure}[t]
\centering
\includegraphics[width=0.72\linewidth]{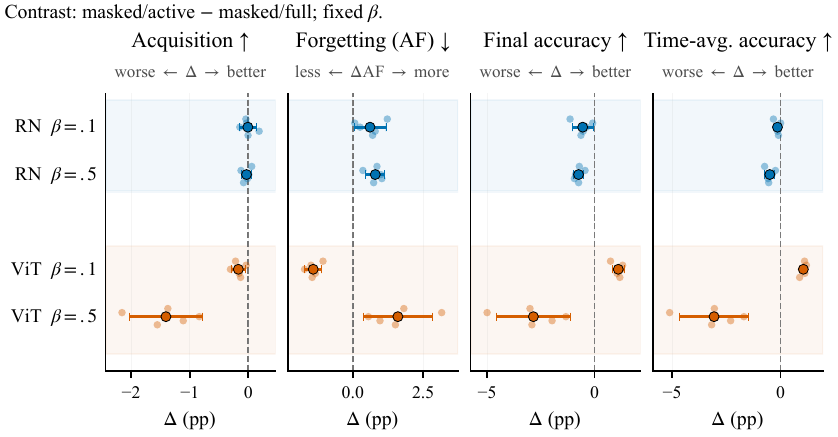}
\caption{Rescaling does not consistently recover performance. Masked/active minus masked/full effects at fixed weight, in pp. Small points show five order means, large points their average, and bars pointwise 95\% $t$ intervals. Blue denotes ResNet-18 (RN), orange ViT-Tiny (ViT). Appendix Tables~\ref{tab:full-rn} and~\ref{tab:full-vit} give numerical estimates.}
\label{fig:scale}
\end{figure}

ViT-Tiny at $\beta=.1$ exhibits a partial recovery: active-output averaging improves both accuracy metrics and reduces forgetting, at a small acquisition cost. At $\beta=.5$, the same operation reduces accuracy and acquisition while increasing forgetting. ResNet-18 shows small mean accuracy decreases and AF increases at both weights with little acquisition change (Figure~\ref{fig:scale}). Appendix Tables~\ref{tab:full-rn} and~\ref{tab:full-vit} show that its $\mathrm{AIA}_{\mathrm{time}}$ interval at $\beta=.1$ spans zero.

Multiplying the retained errors increases their influence without restoring the omitted coordinates, so it does not consistently substitute for them (Appendix Tables~\ref{tab:diagnostics} and~\ref{tab:scale-modification}).

\subsection{Matching Gradient Magnitude Does Not Recover Cross-Task Discrimination}
\label{sec:normmatch}

Active-output averaging depends on the number of retained coordinates, not on their gradients. We therefore test the more direct control in Equation~\ref{eq:normmatch} on ImageNet-100. Seven independently sampled class-order and optimization-seed pairs are shared across pipelines, each with a fresh unmasked control and norm-matched masked treatment, giving 28 complete runs. The intervention and the two primary FAA tests are fixed in advance, and Appendix~\ref{app:normmatch} verifies that all training batches satisfy the specified numerical matching criterion.

\begin{table}[t]
\centering\footnotesize
\renewcommand{\arraystretch}{0.85}
\setlength{\tabcolsep}{3pt}
\caption{\textbf{Same-state norm matching does not recover the full constraint.} Norm-matched masked minus unmasked ($\mathrm{NM}-\mathrm{U}$) effects on ImageNet-100, in pp, with pointwise 95\% $t$ intervals over seven order--seed pairs. $W$ uses true task identity for evaluation only, $T_{\mathrm{pred}}$ is the accuracy of the task containing the all-class argmax, and $E_{\mathrm{comp}}=(W-A)/W$. FAA is the primary outcome (Holm-adjusted $p=.03125$ in both pipelines), and remaining outcomes are descriptive.}
\label{tab:normmatch}
\begin{tabular}{@{}l | cc@{}}
\toprule
\renewcommand{\arraystretch}{0.7}
\textbf{Outcome} & \textbf{ResNet-18} & \textbf{ViT-Tiny} \\
\midrule
FAA & $-41.10$ [$-45.00$, $-37.19$] & $-31.83$ [$-34.18$, $-29.47$] \\
$\mathrm{AIA}_{\mathrm{time}}$ & $-24.55$ [$-27.33$, $-21.77$] & $-17.31$ [$-20.05$, $-14.57$] \\
AF & $+61.58$ [$+55.51$, $+67.65$] & $+30.78$ [$+29.03$, $+32.53$] \\
Acquisition & $+19.16$ [$+9.00$, $+29.33$] & $-4.12$ [$-5.33$, $-2.92$] \\
Final old-task accuracy & $-46.97$ [$-50.66$, $-43.28$] & $-34.66$ [$-37.13$, $-32.19$] \\
Within-task $W$ & $-2.41$ [$-3.73$, $-1.10$] & $+0.34$ [$-0.53$, $+1.21$] \\
Task prediction $T_{\mathrm{pred}}$ & $-41.37$ [$-45.22$, $-37.51$] & $-31.26$ [$-33.42$, $-29.10$] \\
Competition $E_{\mathrm{comp}}$ & $+44.34$ [$+40.39$, $+48.29$] & $+37.21$ [$+34.41$, $+40.02$] \\
\bottomrule
\end{tabular}

\vspace{-3mm}
\end{table}

Matching the current-state distillation gradient magnitude leaves a large performance gap: Table~\ref{tab:normmatch} shows final-accuracy losses of $41.10$~pp in ResNet-18 and $31.83$~pp in ViT-Tiny. Every pair has a negative FAA effect in both pipelines, and Appendix Table~\ref{tab:normmatch-orders} shows that each leave-one-pair-out mean retains that direction. Final old-task accuracy also falls sharply, so the increased forgetting reflects loss of retained performance rather than only a higher learning peak.

The dominant loss concerns competition across tasks. Within-task accuracy changes by only $-2.41$~pp and $+0.34$~pp, whereas task-prediction accuracy falls by $41.37$~pp and $31.26$~pp, and the competition error share $E_{\mathrm{comp}}=(W-A)/W$ rises by $44.34$~pp and $37.21$~pp, as Table~\ref{tab:normmatch} reports. The accuracy loss is concentrated in examples that remain classifiable given task identity: matching the same-state distillation gradient magnitude along the masked direction does not restore the discrimination of full distillation.

Because norm matching controls only the distillation gradient norm at the current state, it does not equate alignment with classification gradients or accumulated momentum along training. Two whole-trajectory comparisons on the same seven pairs include those interactions, as Appendix Table~\ref{tab:ctrl-threearm} reports. Norm matching lowers final accuracy far below unamplified masking in both pipelines, and below it in every order under KL distillation on CIFAR-100, as shown in Appendix Table~\ref{tab:ctrl-kl-full}. Static weights four to sixty-four times the default weight, which are standard objectives optimized with momentum, also fail to reproduce unmasked training. As Appendix Table~\ref{tab:ctrl-coefficient} documents, the amplification factor applied by norm matching has a median of $97.3$ in ResNet-18 and $336.6$ in ViT-Tiny and grows across tasks, indicating that the retained coordinates carry roughly one percent of the full distillation gradient or less. These controls rule out the tested same-state norm and static scalar compensations, though they do not exhaust every possible scalar schedule.

\paragraph{Which omitted constraints remain active?}
Local probes clarify why ``unseen at storage'' is an incomplete description of their later role. Using the partition into coordinates seen at storage ($S$), learned since storage ($N$), and still unseen ($F$) defined in Section~\ref{sec:decomposition}, Appendix Figure~\ref{fig:component-probe} shows that at the end of three-task masked trajectories, $N$ carries residuals and gradient norms one to two orders of magnitude larger than $F$ in all four dataset--pipeline settings, with most of its gradient energy in the backbone (Appendix Table~\ref{tab:component-probe}). Thus the removed terms actively constrain updates involving subsequently learned classes rather than untouched future outputs alone.

\subsection{Separating Later-Learned and Still-Unseen Constraints}
\label{sec:addback}

To test whether the coordinates located by these probes drive the training-level outcome, we evaluate all four support arms at $\beta=.5$ with the common full-head denominator for squared error and renormalized distributions for KL: unmasked ($\mathrm{U}$), masked/full ($\mathrm{M}$), $S\cup N$ (which omits only still-unseen classes $F$), and $S\cup F$ (which omits only later-learned classes $N$). Comparing $(S\cup N)-\mathrm{M}$ and $(S\cup F)-\mathrm{U}$ measures the effect of $N$ without and with $F$, while $(S\cup F)-\mathrm{M}$ and $(S\cup N)-\mathrm{U}$ measure the effect of $F$ without and with $N$.

\begin{table}[t]
\centering\footnotesize
\renewcommand{\arraystretch}{0.9}
\setlength{\tabcolsep}{3pt}
\caption{\textbf{Constraints on classes learned since storage ($N$) drive the masking effect in both directions.} Paired FAA differences ($X-Y$) in pp with the number of positive orders or pairs. CIFAR-100 uses the five component-study orders and ImageNet-100 uses the seven pairs of Table~\ref{tab:normmatch}. Appendix Tables~\ref{tab:ctrl-addback-full} and~\ref{tab:ctrl-kl-full} report $W$, $T_{\mathrm{pred}}$, $G$, and 95\% intervals.}
\label{tab:addback}
\begin{tabular}{ll|c|cc|cc}
\toprule
\textbf{Dataset} & \textbf{Pipeline} & $\mathrm{M}-\mathrm{U}$ & $(S\cup N)-\mathrm{M}$ & $(S\cup F)-\mathrm{M}$ & $(S\cup N)-\mathrm{U}$ & $(S\cup F)-\mathrm{U}$ \\
\midrule
CIFAR-100 & ResNet-18 & $-9.22$ {\scriptsize (1/5)} & $+9.42$ {\scriptsize (4/5)} & $+0.67$ {\scriptsize (4/5)} & $+0.20$ {\scriptsize (2/5)} & $-8.55$ {\scriptsize (1/5)} \\
CIFAR-100 & ViT-Tiny & $-9.36$ {\scriptsize (0/5)} & $+7.98$ {\scriptsize (5/5)} & $+0.95$ {\scriptsize (5/5)} & $-1.37$ {\scriptsize (0/5)} & $-8.41$ {\scriptsize (0/5)} \\
ImageNet-100 & ResNet-18 & $-13.89$ {\scriptsize (0/7)} & $+13.49$ {\scriptsize (7/7)} & $+0.14$ {\scriptsize (5/7)} & $-0.40$ {\scriptsize (3/7)} & $-13.75$ {\scriptsize (0/7)} \\
ImageNet-100 & ViT-Tiny & $+3.41$ {\scriptsize (7/7)} & $-4.80$ {\scriptsize (0/7)} & $+0.61$ {\scriptsize (6/7)} & $-1.39$ {\scriptsize (0/7)} & $+4.02$ {\scriptsize (7/7)} \\
CIFAR-100 (KL) & ResNet-18 & $-12.16$ {\scriptsize (0/5)} & $+12.33$ {\scriptsize (5/5)} & -- & $+0.17$ {\scriptsize (3/5)} & -- \\
CIFAR-100 (KL) & ViT-Tiny & $-6.50$ {\scriptsize (0/5)} & $+7.18$ {\scriptsize (5/5)} & -- & $+0.68$ {\scriptsize (5/5)} & -- \\
\bottomrule
\end{tabular}

\vspace{-3mm}
\end{table}

Table~\ref{tab:addback} shows that constraints on $N$ drive both the accuracy loss and the ImageNet-100 reversal. Where masking lowers accuracy, restoring $N$ without $F$ recovers nearly the entire loss, raising final accuracy by $+7.98$ to $+13.49$~pp under squared error while shrinking $G$ by $12.27$ to $16.97$~pp in Appendix Table~\ref{tab:ctrl-addback-full}, with the same pattern under KL distillation in Appendix Table~\ref{tab:ctrl-kl-full}. Adding $F$ alone changes accuracy by less than one percentage point, and omitting only $N$ reproduces almost the full masking drop.

ImageNet-100 contrasts the two outcomes directly. On ResNet-18, restoring $N$ raises final accuracy by $+13.49$~pp and narrows $G$ by $16.97$~pp, whereas on ViT-Tiny it \emph{lowers} final accuracy by $4.80$~pp across all seven pairs because a $9.24$~pp drop in within-task accuracy $W$ outweighs the $4.44$~pp narrowing of $G$ in Appendix Table~\ref{tab:ctrl-addback-full}. Direct paired comparisons $(S\cup N)-(S\cup F)$ mirror this reversal, ranging from $+7.03$ to $+13.35$~pp in the loss settings versus $-5.41$~pp (95\% interval [$-6.55$, $-4.27$]) on ImageNet-100 with ViT-Tiny, where $G$ drops by $4.12$~pp while $W$ falls by $9.53$~pp. Because $(S\cup N)-(S\cup F)$ exchanges two groups simultaneously, attribution relies on the four-arm contrasts in Table~\ref{tab:addback}.

Constraints on still-unseen classes ($F$) carry a much smaller measured effect than constraints on $N$, yet their omission is not universally zero-cost: omitting only $F$ lowers final accuracy by $-1.37$~pp on CIFAR-100 and $-1.39$~pp on ImageNet-100 with ViT-Tiny under squared error, while raising it slightly under KL. The same dominance of $N$ over $F$ recurs in CSReL--DER++ on CIFAR-100 ($+15.60$ versus $-0.80$~pp in Appendix Table~\ref{tab:ctrl-csrel-addback}) and in intent classification on CLINC150 with BERT-base ($+7.75$ versus $+1.33$~pp in Appendix Table~\ref{tab:ctrl-text}).

\subsection{The Support Effect Beyond the Reference Recipe}
\label{sec:beyond}

We repeat the masked minus unmasked ($\mathrm{M}-\mathrm{U}$) comparison under three changes to the recipe. Temperature-scaled KL distillation is invariant to a common logit shift, and its masked version renormalizes over the classes seen at storage, as LwF and iCaRL do for old classes \citep{li2017learning,rebuffi2017icarl}. Restricting both cross-entropy terms to currently observed classes simulates an expanding head on the fixed classifier by removing classification gradients on unseen outputs, while leaving parameter initialization and optimizer state fixed rather than allocating new output rows at task boundaries. The slow learner uses learning rates of $10^{-4}$ for the backbone and $10^{-2}$ for the head \citep{zhang2023slca}. We also apply the reference recipe to CUB-200, ImageNet-R, ImageNet-A, and Stanford Cars, the slow learner to ViT-B/16 pre-trained on ImageNet-21K in the CUB-200 setting of SLCA and on ImageNet-R, and support restriction alone to public implementations of DER++, X-DER-RPC, LiDER, STAR, CSReL, and ProNC, which train ResNet-18 from scratch (Appendix~\ref{app:ctrl-methods}), as well as text intent classification (Appendix~\ref{app:ctrl-text}).

\begin{table}[t]
\centering\footnotesize
\renewcommand{\arraystretch}{0.9}
\setlength{\tabcolsep}{3.5pt}
\caption{\textbf{Masking widens the within-to-all-class gap $G$ beyond the reference recipe.} Masked minus unmasked ($\mathrm{M}-\mathrm{U}$) effects in pp, with positive orders for $\Delta$FAA, where $G=W-A$. Seen-class CE simulates an expanding head on a fixed classifier. Appendix~\ref{app:ctrl-recipes} gives $W$, $T_{\mathrm{pred}}$, $A$, and all remaining outcomes.}
\label{tab:generality}
\begin{tabular}{ll|cc|cc}
\toprule
& & \multicolumn{2}{c|}{\textbf{ResNet-18}} & \multicolumn{2}{c}{\textbf{ViT}} \\
\textbf{Setting} & \textbf{Dataset} & $\Delta$FAA & $\Delta G$ & $\Delta$FAA & $\Delta G$ \\
\midrule
KL, $T=2$ & CIFAR-100 & $-12.16$ {\scriptsize (0/5)} & $+14.50$ & $-6.50$ {\scriptsize (0/5)} & $+9.08$ \\
Seen-class CE & CIFAR-100 & $-17.20$ {\scriptsize (0/5)} & $+19.75$ & $-11.07$ {\scriptsize (0/5)} & $+13.33$ \\
Slow learner & CIFAR-100 & $-6.76$ {\scriptsize (0/5)} & $+8.51$ & $-3.73$ {\scriptsize (0/5)} & $+5.87$ \\
Slow learner & ImageNet-100 & $-6.47$ {\scriptsize (0/3)} & $+8.76$ & $-0.40$ {\scriptsize (0/3)} & $+3.55$ \\
KL, $T=2$ & ImageNet-100 & $-10.27$ {\scriptsize (0/3)} & $+11.62$ & $-0.29$ {\scriptsize (0/3)} & $+3.72$ \\
Reference recipe & CUB-200 & $-11.47$ {\scriptsize (0/3)} & $+11.97$ & $-5.07$ {\scriptsize (0/3)} & $+6.25$ \\
Reference recipe & ImageNet-R & $-12.76$ {\scriptsize (0/3)} & $+18.20$ & $-0.65$ {\scriptsize (0/3)} & $+12.11$ \\
Reference recipe & Stanford Cars & $-11.87$ {\scriptsize (0/3)} & $+14.65$ & $-6.22$ {\scriptsize (0/3)} & $+9.42$ \\
Reference recipe & ImageNet-A & $-1.89$ {\scriptsize (0/3)} & $+4.30$ & $-1.89$ {\scriptsize (0/3)} & $+6.22$ \\
Slow learner, ViT-B/16 & CUB-200 & -- & -- & $-4.94$ {\scriptsize (0/3)} & $+6.16$ \\
Slow learner, ViT-B/16 & ImageNet-R & -- & -- & $-8.45$ {\scriptsize (0/3)} & $+12.48$ \\
\bottomrule
\end{tabular}

\vspace{-3mm}
\end{table}

Masking widens the within-to-all-class gap $G=W-A$ in every setting of Table~\ref{tab:generality}, and in all five methods of the official Mammoth code it lowers final accuracy and widens $G$ in every seed (Appendix Table~\ref{tab:ctrl-methods}). KL distillation reproduces the accuracy loss on CIFAR-100 and with ResNet-18 on ImageNet-100, and seen-class-only cross-entropy enlarges the loss in both pipelines. The slow learner shrinks the accuracy effect, and both it and KL distillation eliminate the ImageNet-100 ViT-Tiny accuracy gain while $G$ still increases. On the four transfer benchmarks, masking lowers final accuracy in every class order of both pipelines. With ViT-Tiny checkpoints pre-trained only on ImageNet-21K or only on ImageNet-1K, the accuracy gain persists on ImageNet-100 and does not appear on CIFAR-100 (Appendix Table~\ref{tab:ctrl-recipe-full}), while Appendix Tables~\ref{tab:ctrl-recipe-full}--\ref{tab:ctrl-benchmark-full} report $W$, $T_{\mathrm{pred}}$, and $A$ separately for all controls. The widening of $G$ is thus consistent across recipes, whereas the net accuracy sign depends on how strongly within-task classification changes in each setting.

\subsection{Adding Distillation and Strengthening It Have Different Effects}

The comparisons so far modify an existing distillation objective. Against ER, which is the same replay implementation at zero distillation weight, unmasked distillation at $\beta=.1$ improves both accuracy metrics and reduces forgetting in every order of both pipelines, at a cost to acquisition. Raising the weight to $.5$ reduces acquisition further without continuing the accuracy gains, and forgetting decreases further only in ResNet-18 (Appendix Figures~\ref{fig:weight} and~\ref{fig:weight-increments}). Introducing a useful constraint and strengthening it thus have distinct consequences.

\subsection{A Complete Recipe Can Hide the Component Tradeoffs}

Complete recipes often change several objective choices at once. A masked/active recipe at $\beta=.1$, selected on a development order and tested on another order with three paired seeds, improves acquisition against unmasked regression at $\beta=.5$ but worsens forgetting and both accuracy metrics in every test seed, and its effect relative to ER reverses between pipelines (Appendix Tables~\ref{tab:combined} and~\ref{tab:combined-posthoc}). The Mammoth recipes \citep{boschini2022class} show the same pattern: each step from ER through DER, DER++, and X-DER improves final accuracy and reduces forgetting while lowering acquisition (Appendix Table~\ref{tab:mammoth}), so a final score alone does not show what a recipe changes.

\vspace{-3mm}
\section{What Counts as a Stability Gain?}
\label{sec:interpretation}

Preserving predictions cannot be judged by forgetting alone. The CIFAR-100 tradeoffs in Figure~\ref{fig:overview} and Appendix Figure~\ref{fig:weight} and the ImageNet-100 reversal in Appendix Table~\ref{tab:in100-support} show that the value of a constraint depends on what the learner acquires as well as what it retains. The norm-matching result in Table~\ref{tab:normmatch} sharpens this interpretation: full distillation supplies a constraint that same-state scalar compensation on the distillation gradient does not replace. Local probes in Appendix~\ref{app:local-probes} and four-arm restoration in Table~\ref{tab:addback} reveal its temporal scope, showing that outputs unseen at storage later correspond to learned classes ($N$) that shape both the within-to-all-class gap $G$ and within-task accuracy $W$.

\paragraph{What relative repair adds.}
Relative repair expresses forgetting reduction as a fraction of headroom to a chosen reference, so its validity depends on that reference: the large-buffer sequential reference in Appendix Table~\ref{tab:seq-reference} supplies positive headroom over ER in both pipelines but not over DER++ in ResNet-18. Appendices~\ref{app:headroom}--\ref{app:uncertainty} develop this perspective and its statistical reliability.

\paragraph{Implications for methods that distill stored logits.}
In our four-arm comparisons, constraints on classes still unseen at replay ($F$) carry a much smaller measured impact than constraints on classes learned after storage ($N$), although removing $F$ is not always zero-cost. For example, $(S\cup N)-\mathrm{U}$ is $-1.39$~pp across all seven ImageNet-100 ViT-Tiny pairs and $-1.37$~pp across all five CIFAR-100 ViT-Tiny orders, and omitting $F$ from the replay loss does not directly save memory because those coordinates later move into $N$. Constraints on $N$ decide whether support restriction hurts or helps: keeping them narrows $G$, yet can also reduce $W$ enough to yield a net loss, as in ImageNet-100 with ViT-Tiny. A dynamically growing head never stores these outputs, and our seen-class-only cross-entropy simulation on a fixed head exhibits a larger accuracy loss under masking in Table~\ref{tab:generality}, although true growing heads also differ in initialization and optimizer state. By contrast, X-DER refreshes stored targets once their classes are learned and outperforms both freezing and masking them in Appendix Table~\ref{tab:ctrl-xder}, whereas LwF and iCaRL renew the teacher at every task and never accumulate unrefreshed coordinates \citep{li2017learning,rebuffi2017icarl}. As Appendix~\ref{app:ctrl-early} shows, simple two-task sign heuristics do not improve upon always retaining unmasked distillation once wrong selections are counted, so they do not provide a reliable early-selection rule.

\paragraph{Limitations.}
All accuracy and gap measurements evaluate classifiers as trained, without post-hoc bias correction or task-level score offsets. Our results concern stored-logit replay under squared-error or temperature-scaled KL distillation, with fixed heads, a seen-class-only cross-entropy simulation of an expanding head, and fixed targets except in X-DER, as detailed in Appendix~\ref{app:ctrl-methods}. In public implementations of recent replay methods, Appendix Table~\ref{tab:ctrl-author} shows that masking lowers accuracy in CSReL across CIFAR-100 and Tiny-ImageNet, whereas in ProNC, which predicts with fixed prototypes, recomputes targets from the previous-task model, and applies strong prototype distillation, no clear accuracy loss is observed under prototype prediction. These runs do not establish equivalence between masked and unmasked training or isolate which design difference explains this boundary. Except for intent-classification checks on two datasets and two encoders in Appendix~\ref{app:ctrl-text}, all evidence comes from images, and methods that do not distill stored logits such as SLCA classifier alignment \citep{zhang2023slca} lie outside this study. The checkpoint and learning-rate controls show that the ImageNet-100 reversal is not explained by pre-training source alone, while architecture and recipe remain coupled within each pipeline as noted in Appendix~\ref{app:scope}. Appendix~\ref{app:concurrent} relates these findings to concurrent work on fixed-head logit replay.

\section{Conclusion}

This paper asks what stored-logit distillation preserves in pre-trained class-incremental learning. Stored predictions remain consequential even for classes that had no positive training examples at storage time. Separating support, averaging, and weight shows how these constraints shape acquisition and stability, with net accuracy effects that reverse across training settings. Matching the current-state distillation gradient magnitude along the masked direction does not recover the cross-task discrimination of full distillation, and local measurements show that the omitted constraints act mainly on classes learned after storage, beyond the classification head. Four-arm restoration confirms that these later-learned constraints drive the masking effect whether masking lowers or raises accuracy, whereas constraints on still-unseen classes carry a much smaller measured impact, and the widening within-to-all-class accuracy gap persists across recipes and stored-logit methods for classifiers evaluated without post-hoc bias correction. Continual learning must therefore weigh how stored-logit constraints balance within-task classification against cross-task discrimination, and their value depends on which updates they restrict rather than on how strongly they constrain.

\bibliography{references}
\bibliographystyle{preprint}
\clearpage
\appendix
\part*{Appendix}

\section{Metrics and Implementation Details}
\label{app:settings}

This appendix specifies the evaluation conventions, the training procedure, the replay and target-storage semantics, and the relationship of our implementation to the reference DER++ recipe.

\paragraph{Evaluation.}
At each stage, predictions are restricted to classes seen so far and evaluated without task identities. Equations~\ref{eq:accuracy}--\ref{eq:af} use task-average accuracies. With unequal task sizes this is different from pooling examples. The current experiments have equal class-group sizes. AF uses the maximum over observations from the introduction of each task through the evaluation stage, including the evaluation stage itself. This convention measures nonnegative loss from the observed peak. A learner with a low peak may consequently have low AF without high final accuracy.

\paragraph{Training.}
Both component-study pipelines train all backbone and head parameters over ten stages with 20 epochs per stage. Current-data and replay batches each contain up to 64 examples. SGD uses momentum $.9$, zero weight decay, and an initial learning rate of $.005$, followed by epoch-wise cosine decay to zero within each stage. Optimizer and scheduler states reset at stage boundaries. Automatic mixed precision is enabled. ResNet-18 uses the torchvision ImageNet-1K V1 pre-trained checkpoint. ViT-Tiny uses the AugReg ImageNet-21K pre-trained checkpoint followed by ImageNet-1K fine-tuning (\texttt{vit\_tiny\_patch16\_224}) \citep{steiner2021train}. The pre-trained classifier is replaced by a randomly initialized 100-output head, retained throughout the sequence. ResNet-18 uses the default linear-layer initialization, and ViT-Tiny uses the default timm initialization. The replay memory holds at most 2,000 examples. Label-based replay has coefficient $.1$, and Table~\ref{tab:design} summarizes the conditions with distillation coefficients $0$, $.1$, and $.5$.

\paragraph{Replay and stored targets.}
Label-based replay and logit regression share a minibatch, sampled uniformly without replacement from the buffer. Reservoir updates occur after each optimizer step during the final epoch of a stage. The inserted input is the already augmented, normalized training tensor. Its target logits come from the training-mode forward pass before that step and are saved in FP32 together with the seen-class mask. Replay reuses the stored input tensor without further augmentation, with the model in training mode. Replay terms are omitted while the buffer is empty. Once insertion begins, later minibatches can replay examples from the current stage, including during the final epoch of the first stage. Sampling and reservoir-update random streams are paired across conditions. Masking changes only logit regression. Training cross-entropy uses the full head, whereas evaluation restricts predictions to seen classes.

\paragraph{Relation to DER++.}
Our DER++-style implementation combines label-based replay with stored-logit regression. In our notation, $\alpha$ multiplies replay cross-entropy and $\beta$ multiplies MSE. The original DER++ notation assigns these symbols to the opposite terms \citep{buzzega2020dark}. The reference DER++ implementation in Mammoth draws separate replay minibatches for the two terms, whereas our implementation shares a batch and uses the buffer-update schedule specified above. The component study concerns this specified training procedure rather than an exact reproduction of the reference recipe.

\section{Complete Component Statistics}
\label{app:statistics}

This section collects the complete numerical record of the component study: the randomization settings, the four-outcome support estimates, and all planned contrasts with their intervals and sensitivities. The exact order and optimization seeds appear in Table~\ref{tab:seeds}, and the class permutations in Table~\ref{tab:classorders}. For CIFAR-100 training, images are resized to 256 pixels with antialiasing, randomly cropped to $224\times224$, and horizontally flipped with probability $.5$. Evaluation uses the same resize followed by a center crop. Both use channel means $(.485,.456,.406)$ and standard deviations $(.229,.224,.225)$. This protocol uses a random crop after resizing, not a random-resized crop.

\begin{table}[ht]
\centering
\caption{Randomness specification for the component study. The listed optimization seeds are shared across conditions and pipelines for each order.}
\label{tab:seeds}
\begin{tabular}{ll | p{.58\linewidth}}\toprule \textbf{Order} & \textbf{Order Seed} & \textbf{Optimization Seeds} \\ \midrule
1 & 247176437 & 235524199, 604717161, 726207697 \\
2 & 561540886 & 1086574640, 273178405, 725278836 \\
3 & 1180412353 & 1494926324, 1867088480, 939781018 \\
4 & 1643143863 & 128948184, 643021955, 723797120 \\
5 & 299903581 & 1514821603, 575672428, 934740505 \\
\bottomrule\end{tabular}

\end{table}

\begin{table}[ht]
\centering\small
\setlength{\tabcolsep}{3pt}
\caption{Support restriction: masked/full minus unmasked at fixed weight. Entries are mean paired differences in percentage points with pointwise 95\% $t$ intervals across five class orders. For each pipeline, \textbf{bold} indicates the more favorable effect between weights and \underline{underline} indicates the secondary effect ($\downarrow$ lower is better, $\uparrow$ higher is better).}
\label{tab:support}
\begin{tabular}{lc | *{4}{c}}
\toprule
\textbf{Pipeline} & $\boldsymbol{\beta}$ & \multicolumn{4}{c}{\textbf{Performance differences (pp)}} \\
\cmidrule(lr){3-6}
& & $\Delta\mathrm{Acquisition}$ ($\uparrow$) & $\Delta\mathrm{AF}$ ($\downarrow$) & $\Delta\mathrm{FAA}$ ($\uparrow$) & $\Delta\mathrm{AIA}_{\mathrm{time}}$ ($\uparrow$) \\
\midrule
\multirow{2}{*}{\textbf{ResNet-18}} & .1 & \shortstack{\underline{$+6.95$}\\{}[$+4.07$, $+9.82$]} & \shortstack{\textbf{$+21.99$}\\{}[$+16.41$, $+27.56$]} & \shortstack{\underline{$-12.85$}\\{}[$-15.52$, $-10.19$]} & \shortstack{\underline{$-8.63$}\\{}[$-9.33$, $-7.93$]} \\[4pt]
 & .5 & \shortstack{\textbf{$+19.19$}\\{}[$+11.58$, $+26.80$]} & \shortstack{\underline{$+31.47$}\\{}[$+26.31$, $+36.62$]} & \shortstack{\textbf{$-12.08$}\\{}[$-14.04$, $-10.12$]} & \shortstack{\textbf{$-7.81$}\\{}[$-9.25$, $-6.37$]} \\[4pt]
\midrule
\multirow{2}{*}{\textbf{ViT-Tiny}} & .1 & \shortstack{\underline{$+1.55$}\\{}[$+1.39$, $+1.72$]} & \shortstack{\underline{$+14.12$}\\{}[$+12.94$, $+15.29$]} & \shortstack{\underline{$-11.15$}\\{}[$-12.13$, $-10.18$]} & \shortstack{\underline{$-7.38$}\\{}[$-7.52$, $-7.24$]} \\[4pt]
 & .5 & \shortstack{\textbf{$+1.85$}\\{}[$+1.48$, $+2.23$]} & \shortstack{\textbf{$+11.91$}\\{}[$+10.71$, $+13.10$]} & \shortstack{\textbf{$-8.86$}\\{}[$-10.19$, $-7.53$]} & \shortstack{\textbf{$-5.58$}\\{}[$-6.29$, $-4.87$]} \\[4pt]
\bottomrule
\end{tabular}

\end{table}

Table~\ref{tab:support} gives the full four-outcome estimates underlying Figure~\ref{fig:overview}.
Tables~\ref{tab:full-rn} and~\ref{tab:full-vit} report all eight planned contrasts for every outcome and pipeline. Support contrasts are masked/full minus unmasked at the indicated weight. Active-output averaging contrasts, shortened to ``Averaging'' in the tables, are masked/active minus masked/full. Weight contrasts are higher minus lower unmasked weight. The support interaction is the support effect at $.5$ minus that at $.1$, and the averaging interaction is defined analogously. These differences of effects describe weight dependence without merging support restriction and active-output averaging into one intervention.

\begin{figure}[ht]
\centering
\includegraphics[width=0.85\linewidth]{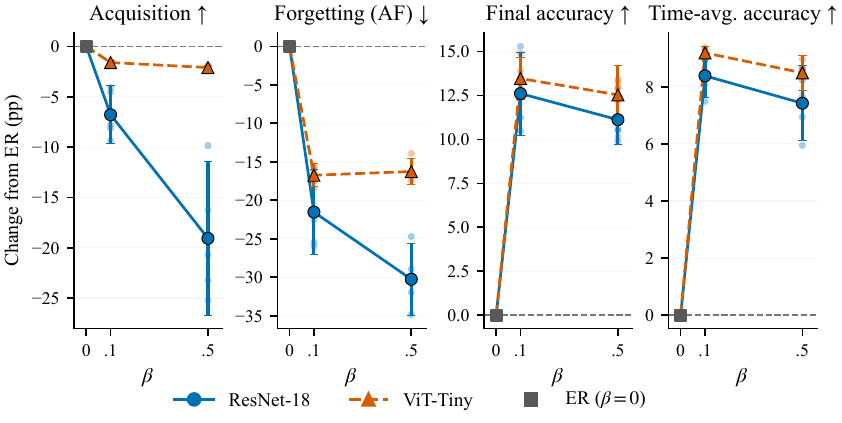}
\caption{Stronger unmasked distillation does not improve every outcome. Changes from ER in pp: five order-level differences, their means, and pointwise 95\% $t$ intervals. The square is the shared ER reference and connecting lines are visual guides. Appendix Figure~\ref{fig:weight-increments} isolates the adjacent increments.}
\label{fig:weight}
\end{figure}

\begin{figure}[ht]
\centering
\includegraphics[width=\linewidth]{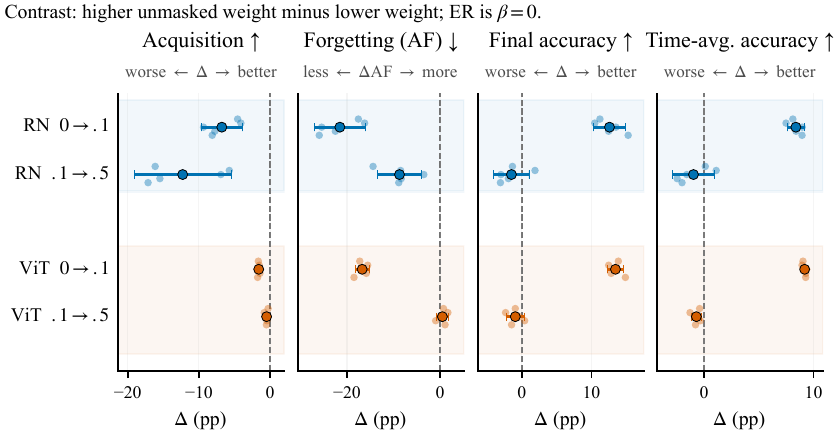}
\caption{Adjacent unmasked-weight increments, reported as higher weight minus lower weight, in percentage points. The $\beta=0$ condition is ER under the same implementation. Small points are the five order means, large points are their average, and bars are pointwise 95\% $t$ intervals over those five orders. These adjacent contrasts are the direct tests of introducing versus strengthening distillation. They are not obtained by adding or subtracting the intervals in Figure~\ref{fig:weight}.}
\label{fig:weight-increments}
\end{figure}

Each pointwise interval is $\bar d\pm t_{.975,4}s_d/\sqrt{5}$, where $\bar d$ and $s_d$ are the mean and sample standard deviation of the five order-level paired differences. Here $t_{.975,4}$ is the $.975$ quantile of the Student-$t$ distribution with four degrees of freedom. Exact sign-flip calculations enumerate the $2^5$ signs under a sign-symmetry null. Holm correction uses eight contrasts separately for each pipeline and outcome. The minimum adjusted value is $.5$, so the tables support directional and effect-size descriptions rather than multiplicity-adjusted rejection at $.05$. The tables that follow constitute the complete numerical record: Tables~\ref{tab:full-rn} and~\ref{tab:full-vit} report every planned contrast for each pipeline, and Table~\ref{tab:orders} gives the underlying order-level estimates together with the range of means obtained by leaving out one order. Figure~\ref{fig:weight-increments} reports the adjacent unmasked-weight increments that underlie the three-point comparison in Figure~\ref{fig:weight}. 

\begin{longtable}{ll | rrr}
\caption{Complete component effects for the ResNet-18 pipeline. Raw differences in percentage points, with pointwise 95\% $t$ intervals. Exact two-sided sign-flip $p$-values and Holm-adjusted $p$-values are reported as descriptive sensitivities.}\label{tab:full-rn}\\
\toprule \textbf{Contrast} & \textbf{Outcome} & \textbf{Mean [95\% CI]} & \textbf{Exact} $\boldsymbol{p}$ & \textbf{Holm} $\boldsymbol{p}$ \\ \midrule
\endfirsthead
\toprule \textbf{Contrast} & \textbf{Outcome} & \textbf{Mean [95\% CI]} & \textbf{Exact} $\boldsymbol{p}$ & \textbf{Holm} $\boldsymbol{p}$ \\ \midrule
\endhead
\multirow{4}{*}{\textbf{Support, $\beta=.1$}} & $\mathrm{Acquisition}$ & $+6.95$ [$+4.07$, $+9.82$] & 0.0625 & 0.5000 \\
 & $\mathrm{AF}$ & $+21.99$ [$+16.41$, $+27.56$] & 0.0625 & 0.5000 \\
 & $\mathrm{FAA}$ & $-12.85$ [$-15.52$, $-10.19$] & 0.0625 & 0.5000 \\
 & $\mathrm{AIA}_{\mathrm{time}}$ & $-8.63$ [$-9.33$, $-7.93$] & 0.0625 & 0.5000 \\
\midrule
\multirow{4}{*}{\textbf{Support, $\beta=.5$}} & $\mathrm{Acquisition}$ & $+19.19$ [$+11.58$, $+26.80$] & 0.0625 & 0.5000 \\
 & $\mathrm{AF}$ & $+31.47$ [$+26.31$, $+36.62$] & 0.0625 & 0.5000 \\
 & $\mathrm{FAA}$ & $-12.08$ [$-14.04$, $-10.12$] & 0.0625 & 0.5000 \\
 & $\mathrm{AIA}_{\mathrm{time}}$ & $-7.81$ [$-9.25$, $-6.37$] & 0.0625 & 0.5000 \\
\midrule
\multirow{4}{*}{\textbf{Averaging, $\beta=.1$}} & $\mathrm{Acquisition}$ & $-0.01$ [$-0.16$, $+0.14$] & 0.9375 & 1.0000 \\
 & $\mathrm{AF}$ & $+0.61$ [$+0.04$, $+1.18$] & 0.0625 & 0.5000 \\
 & $\mathrm{FAA}$ & $-0.56$ [$-1.04$, $-0.08$] & 0.0625 & 0.5000 \\
 & $\mathrm{AIA}_{\mathrm{time}}$ & $-0.14$ [$-0.29$, $+0.01$] & 0.1250 & 0.5000 \\
\midrule
\multirow{4}{*}{\textbf{Averaging, $\beta=.5$}} & $\mathrm{Acquisition}$ & $-0.03$ [$-0.12$, $+0.06$] & 0.3750 & 1.0000 \\
 & $\mathrm{AF}$ & $+0.80$ [$+0.46$, $+1.14$] & 0.0625 & 0.5000 \\
 & $\mathrm{FAA}$ & $-0.75$ [$-0.99$, $-0.51$] & 0.0625 & 0.5000 \\
 & $\mathrm{AIA}_{\mathrm{time}}$ & $-0.50$ [$-0.73$, $-0.26$] & 0.0625 & 0.5000 \\
\midrule
\multirow{4}{*}{\textbf{Weight, $0\to .1$}} & $\mathrm{Acquisition}$ & $-6.79$ [$-9.67$, $-3.91$] & 0.0625 & 0.5000 \\
 & $\mathrm{AF}$ & $-21.53$ [$-27.08$, $-15.99$] & 0.0625 & 0.5000 \\
 & $\mathrm{FAA}$ & $+12.60$ [$+10.24$, $+14.96$] & 0.0625 & 0.5000 \\
 & $\mathrm{AIA}_{\mathrm{time}}$ & $+8.38$ [$+7.61$, $+9.15$] & 0.0625 & 0.5000 \\
\midrule
\multirow{4}{*}{\textbf{Weight, $.1\to .5$}} & $\mathrm{Acquisition}$ & $-12.28$ [$-19.09$, $-5.47$] & 0.0625 & 0.5000 \\
 & $\mathrm{AF}$ & $-8.73$ [$-13.53$, $-3.93$] & 0.0625 & 0.5000 \\
 & $\mathrm{FAA}$ & $-1.49$ [$-4.00$, $+1.03$] & 0.1875 & 0.5625 \\
 & $\mathrm{AIA}_{\mathrm{time}}$ & $-0.96$ [$-2.84$, $+0.92$] & 0.2500 & 0.5000 \\
\midrule
\multirow{4}{*}{\textbf{Support interaction}} & $\mathrm{Acquisition}$ & $+12.25$ [$+5.39$, $+19.11$] & 0.0625 & 0.5000 \\
 & $\mathrm{AF}$ & $+9.48$ [$+4.14$, $+14.82$] & 0.0625 & 0.5000 \\
 & $\mathrm{FAA}$ & $+0.77$ [$-1.90$, $+3.44$] & 0.5000 & 0.6250 \\
 & $\mathrm{AIA}_{\mathrm{time}}$ & $+0.82$ [$-1.09$, $+2.73$] & 0.3125 & 0.5000 \\
\midrule
\multirow{4}{*}{\textbf{Averaging interaction}} & $\mathrm{Acquisition}$ & $-0.02$ [$-0.20$, $+0.16$] & 0.7500 & 1.0000 \\
 & $\mathrm{AF}$ & $+0.19$ [$-0.31$, $+0.69$] & 0.4375 & 0.5000 \\
 & $\mathrm{FAA}$ & $-0.19$ [$-0.66$, $+0.28$] & 0.3125 & 0.6250 \\
 & $\mathrm{AIA}_{\mathrm{time}}$ & $-0.35$ [$-0.49$, $-0.22$] & 0.0625 & 0.5000 \\
\midrule
\end{longtable}

\begin{longtable}{ll | rrr}
\caption{Complete component effects for the ViT-Tiny pipeline. Raw differences in percentage points, with pointwise 95\% $t$ intervals. Exact two-sided sign-flip $p$-values and Holm-adjusted $p$-values are reported as descriptive sensitivities.}\label{tab:full-vit}\\
\toprule \textbf{Contrast} & \textbf{Outcome} & \textbf{Mean [95\% CI]} & \textbf{Exact} $\boldsymbol{p}$ & \textbf{Holm} $\boldsymbol{p}$ \\ \midrule
\endfirsthead
\toprule \textbf{Contrast} & \textbf{Outcome} & \textbf{Mean [95\% CI]} & \textbf{Exact} $\boldsymbol{p}$ & \textbf{Holm} $\boldsymbol{p}$ \\ \midrule
\endhead
\multirow{4}{*}{\textbf{Support, $\beta=.1$}} & $\mathrm{Acquisition}$ & $+1.55$ [$+1.39$, $+1.72$] & 0.0625 & 0.5000 \\
 & $\mathrm{AF}$ & $+14.12$ [$+12.94$, $+15.29$] & 0.0625 & 0.5000 \\
 & $\mathrm{FAA}$ & $-11.15$ [$-12.13$, $-10.18$] & 0.0625 & 0.5000 \\
 & $\mathrm{AIA}_{\mathrm{time}}$ & $-7.38$ [$-7.52$, $-7.24$] & 0.0625 & 0.5000 \\
\midrule
\multirow{4}{*}{\textbf{Support, $\beta=.5$}} & $\mathrm{Acquisition}$ & $+1.85$ [$+1.48$, $+2.23$] & 0.0625 & 0.5000 \\
 & $\mathrm{AF}$ & $+11.91$ [$+10.71$, $+13.10$] & 0.0625 & 0.5000 \\
 & $\mathrm{FAA}$ & $-8.86$ [$-10.19$, $-7.53$] & 0.0625 & 0.5000 \\
 & $\mathrm{AIA}_{\mathrm{time}}$ & $-5.58$ [$-6.29$, $-4.87$] & 0.0625 & 0.5000 \\
\midrule
\multirow{4}{*}{\textbf{Averaging, $\beta=.1$}} & $\mathrm{Acquisition}$ & $-0.17$ [$-0.29$, $-0.05$] & 0.0625 & 0.5000 \\
 & $\mathrm{AF}$ & $-1.41$ [$-1.70$, $-1.11$] & 0.0625 & 0.5000 \\
 & $\mathrm{FAA}$ & $+1.10$ [$+0.82$, $+1.38$] & 0.0625 & 0.5000 \\
 & $\mathrm{AIA}_{\mathrm{time}}$ & $+1.05$ [$+0.89$, $+1.21$] & 0.0625 & 0.5000 \\
\midrule
\multirow{4}{*}{\textbf{Averaging, $\beta=.5$}} & $\mathrm{Acquisition}$ & $-1.41$ [$-2.03$, $-0.79$] & 0.0625 & 0.5000 \\
 & $\mathrm{AF}$ & $+1.60$ [$+0.36$, $+2.84$] & 0.0625 & 0.5000 \\
 & $\mathrm{FAA}$ & $-2.85$ [$-4.57$, $-1.13$] & 0.0625 & 0.5000 \\
 & $\mathrm{AIA}_{\mathrm{time}}$ & $-3.07$ [$-4.67$, $-1.46$] & 0.0625 & 0.5000 \\
\midrule
\multirow{4}{*}{\textbf{Weight, $0\to .1$}} & $\mathrm{Acquisition}$ & $-1.61$ [$-1.77$, $-1.44$] & 0.0625 & 0.5000 \\
 & $\mathrm{AF}$ & $-16.74$ [$-18.21$, $-15.28$] & 0.0625 & 0.5000 \\
 & $\mathrm{FAA}$ & $+13.46$ [$+12.28$, $+14.64$] & 0.0625 & 0.5000 \\
 & $\mathrm{AIA}_{\mathrm{time}}$ & $+9.18$ [$+8.96$, $+9.41$] & 0.0625 & 0.5000 \\
\midrule
\multirow{4}{*}{\textbf{Weight, $.1\to .5$}} & $\mathrm{Acquisition}$ & $-0.50$ [$-0.76$, $-0.25$] & 0.0625 & 0.5000 \\
 & $\mathrm{AF}$ & $+0.48$ [$-0.79$, $+1.74$] & 0.3750 & 0.5000 \\
 & $\mathrm{FAA}$ & $-0.93$ [$-2.23$, $+0.37$] & 0.1875 & 0.5000 \\
 & $\mathrm{AIA}_{\mathrm{time}}$ & $-0.70$ [$-1.16$, $-0.23$] & 0.0625 & 0.5000 \\
\midrule
\multirow{4}{*}{\textbf{Support interaction}} & $\mathrm{Acquisition}$ & $+0.30$ [$-0.11$, $+0.71$] & 0.0625 & 0.5000 \\
 & $\mathrm{AF}$ & $-2.21$ [$-3.53$, $-0.90$] & 0.0625 & 0.5000 \\
 & $\mathrm{FAA}$ & $+2.29$ [$+0.81$, $+3.77$] & 0.0625 & 0.5000 \\
 & $\mathrm{AIA}_{\mathrm{time}}$ & $+1.80$ [$+1.15$, $+2.45$] & 0.0625 & 0.5000 \\
\midrule
\multirow{4}{*}{\textbf{Averaging interaction}} & $\mathrm{Acquisition}$ & $-1.24$ [$-1.97$, $-0.50$] & 0.0625 & 0.5000 \\
 & $\mathrm{AF}$ & $+3.01$ [$+1.81$, $+4.21$] & 0.0625 & 0.5000 \\
 & $\mathrm{FAA}$ & $-3.95$ [$-5.74$, $-2.15$] & 0.0625 & 0.5000 \\
 & $\mathrm{AIA}_{\mathrm{time}}$ & $-4.12$ [$-5.81$, $-2.43$] & 0.0625 & 0.5000 \\
\midrule
\end{longtable}

\begingroup\small
\setlength{\tabcolsep}{1.5pt}
\begin{longtable}{ll | rrrrr | r}
\caption{Order-level differences and leave-one-order-out (LOO) range, in percentage points across five paired class orders ($O_1$--$O_5$). The LOO range denotes the minimum and maximum of the five leave-one-order-out means.}\label{tab:orders}\\
\toprule \textbf{Pipeline / Contrast} & \textbf{Outcome} & $\boldsymbol{O_1}$ & $\boldsymbol{O_2}$ & $\boldsymbol{O_3}$ & $\boldsymbol{O_4}$ & $\boldsymbol{O_5}$ & \textbf{LOO Range} \\ \midrule
\endfirsthead
\toprule \textbf{Pipeline / Contrast} & \textbf{Outcome} & $\boldsymbol{O_1}$ & $\boldsymbol{O_2}$ & $\boldsymbol{O_3}$ & $\boldsymbol{O_4}$ & $\boldsymbol{O_5}$ & \textbf{LOO Range} \\ \midrule
\endhead
\multirow{4}{*}{RN / Support, $\beta=.1$} & $\mathrm{Acquisition}$ & $+8.22$ & $+7.79$ & $+9.66$ & $+4.29$ & $+4.77$ & [$+6.27$, $+7.61$] \\
 & $\mathrm{AF}$ & $+26.84$ & $+21.20$ & $+26.35$ & $+16.80$ & $+18.74$ & [$+20.77$, $+23.28$] \\
 & $\mathrm{FAA}$ & $-15.99$ & $-11.28$ & $-14.06$ & $-10.82$ & $-12.10$ & [$-13.36$, $-12.07$] \\
 & $\mathrm{AIA}_{\mathrm{time}}$ & $-8.99$ & $-8.63$ & $-9.24$ & $-7.75$ & $-8.54$ & [$-8.85$, $-8.48$] \\
\cmidrule(lr){2-8}
\multirow{4}{*}{RN / Support, $\beta=.5$} & $\mathrm{Acquisition}$ & $+25.32$ & $+23.37$ & $+16.46$ & $+9.97$ & $+20.85$ & [$+17.66$, $+21.50$] \\
 & $\mathrm{AF}$ & $+36.53$ & $+30.17$ & $+30.07$ & $+25.99$ & $+34.57$ & [$+30.20$, $+32.83$] \\
 & $\mathrm{FAA}$ & $-13.69$ & $-9.82$ & $-11.37$ & $-13.42$ & $-12.10$ & [$-12.64$, $-11.68$] \\
 & $\mathrm{AIA}_{\mathrm{time}}$ & $-7.13$ & $-6.29$ & $-7.76$ & $-8.95$ & $-8.94$ & [$-8.19$, $-7.53$] \\
\cmidrule(lr){2-8}
\midrule
\multirow{4}{*}{RN / Averaging, $\beta=.1$} & $\mathrm{Acquisition}$ & $-0.00$ & $+0.19$ & $-0.14$ & $-0.03$ & $-0.04$ & [$-0.05$, $+0.03$] \\
 & $\mathrm{AF}$ & $+0.70$ & $+0.80$ & $+0.26$ & $+0.07$ & $+1.23$ & [$+0.46$, $+0.75$] \\
 & $\mathrm{FAA}$ & $-0.64$ & $-0.53$ & $-0.38$ & $-0.09$ & $-1.14$ & [$-0.67$, $-0.41$] \\
 & $\mathrm{AIA}_{\mathrm{time}}$ & $-0.10$ & $-0.14$ & $-0.15$ & $+0.00$ & $-0.33$ & [$-0.18$, $-0.10$] \\
\cmidrule(lr){2-8}
\multirow{4}{*}{RN / Averaging, $\beta=.5$} & $\mathrm{Acquisition}$ & $-0.08$ & $-0.01$ & $+0.01$ & $-0.12$ & $+0.06$ & [$-0.05$, $-0.01$] \\
 & $\mathrm{AF}$ & $+0.74$ & $+1.03$ & $+1.00$ & $+0.36$ & $+0.86$ & [$+0.74$, $+0.91$] \\
 & $\mathrm{FAA}$ & $-0.75$ & $-0.94$ & $-0.89$ & $-0.45$ & $-0.71$ & [$-0.82$, $-0.70$] \\
 & $\mathrm{AIA}_{\mathrm{time}}$ & $-0.55$ & $-0.58$ & $-0.39$ & $-0.24$ & $-0.73$ & [$-0.56$, $-0.44$] \\
\cmidrule(lr){2-8}
\midrule
\multirow{4}{*}{RN / Weight, $0\to .1$} & $\mathrm{Acquisition}$ & $-8.13$ & $-7.77$ & $-9.36$ & $-4.11$ & $-4.57$ & [$-7.46$, $-6.15$] \\
 & $\mathrm{AF}$ & $-25.96$ & $-22.50$ & $-25.43$ & $-16.22$ & $-17.56$ & [$-22.86$, $-20.43$] \\
 & $\mathrm{FAA}$ & $+15.29$ & $+12.48$ & $+13.53$ & $+10.49$ & $+11.23$ & [$+11.93$, $+13.13$] \\
 & $\mathrm{AIA}_{\mathrm{time}}$ & $+8.95$ & $+8.40$ & $+8.97$ & $+7.49$ & $+8.11$ & [$+8.24$, $+8.61$] \\
\cmidrule(lr){2-8}
\multirow{4}{*}{RN / Weight, $.1\to .5$} & $\mathrm{Acquisition}$ & $-17.14$ & $-15.48$ & $-6.92$ & $-5.74$ & $-16.14$ & [$-13.92$, $-11.07$] \\
 & $\mathrm{AF}$ & $-8.89$ & $-8.36$ & $-3.51$ & $-8.49$ & $-14.41$ & [$-10.03$, $-7.31$] \\
 & $\mathrm{FAA}$ & $-3.07$ & $-1.92$ & $-3.00$ & $+1.90$ & $-1.34$ & [$-2.33$, $-1.09$] \\
 & $\mathrm{AIA}_{\mathrm{time}}$ & $-2.01$ & $-2.45$ & $-1.58$ & $+1.11$ & $+0.12$ & [$-1.48$, $-0.59$] \\
\cmidrule(lr){2-8}
\midrule
\multirow{4}{*}{RN / Support interaction} & $\mathrm{Acquisition}$ & $+17.10$ & $+15.57$ & $+6.80$ & $+5.68$ & $+16.08$ & [$+11.03$, $+13.89$] \\
 & $\mathrm{AF}$ & $+9.70$ & $+8.97$ & $+3.71$ & $+9.20$ & $+15.83$ & [$+7.89$, $+10.92$] \\
 & $\mathrm{FAA}$ & $+2.30$ & $+1.46$ & $+2.69$ & $-2.60$ & $-0.00$ & [$+0.29$, $+1.61$] \\
 & $\mathrm{AIA}_{\mathrm{time}}$ & $+1.86$ & $+2.35$ & $+1.48$ & $-1.20$ & $-0.40$ & [$+0.43$, $+1.32$] \\
\cmidrule(lr){2-8}
\multirow{4}{*}{RN / Averaging interaction} & $\mathrm{Acquisition}$ & $-0.08$ & $-0.20$ & $+0.15$ & $-0.09$ & $+0.10$ & [$-0.07$, $+0.02$] \\
 & $\mathrm{AF}$ & $+0.04$ & $+0.24$ & $+0.74$ & $+0.29$ & $-0.37$ & [$+0.05$, $+0.33$] \\
 & $\mathrm{FAA}$ & $-0.11$ & $-0.41$ & $-0.51$ & $-0.35$ & $+0.43$ & [$-0.35$, $-0.11$] \\
 & $\mathrm{AIA}_{\mathrm{time}}$ & $-0.45$ & $-0.44$ & $-0.24$ & $-0.24$ & $-0.41$ & [$-0.38$, $-0.33$] \\
\cmidrule(lr){2-8}
\midrule[\heavyrulewidth]
\multirow{4}{*}{ViT / Support, $\beta=.1$} & $\mathrm{Acquisition}$ & $+1.76$ & $+1.47$ & $+1.61$ & $+1.41$ & $+1.52$ & [$+1.50$, $+1.59$] \\
 & $\mathrm{AF}$ & $+15.31$ & $+13.09$ & $+13.36$ & $+13.99$ & $+14.84$ & [$+13.82$, $+14.37$] \\
 & $\mathrm{FAA}$ & $-12.02$ & $-10.31$ & $-10.41$ & $-11.18$ & $-11.83$ & [$-11.36$, $-10.93$] \\
 & $\mathrm{AIA}_{\mathrm{time}}$ & $-7.26$ & $-7.42$ & $-7.33$ & $-7.35$ & $-7.56$ & [$-7.41$, $-7.34$] \\
\cmidrule(lr){2-8}
\multirow{4}{*}{ViT / Support, $\beta=.5$} & $\mathrm{Acquisition}$ & $+2.03$ & $+1.68$ & $+1.75$ & $+2.28$ & $+1.53$ & [$+1.75$, $+1.93$] \\
 & $\mathrm{AF}$ & $+12.88$ & $+12.33$ & $+11.63$ & $+10.37$ & $+12.31$ & [$+11.66$, $+12.29$] \\
 & $\mathrm{FAA}$ & $-9.56$ & $-9.42$ & $-8.72$ & $-7.05$ & $-9.55$ & [$-9.31$, $-8.68$] \\
 & $\mathrm{AIA}_{\mathrm{time}}$ & $-5.57$ & $-5.92$ & $-5.70$ & $-4.62$ & $-6.09$ & [$-5.82$, $-5.45$] \\
\cmidrule(lr){2-8}
\midrule
\multirow{4}{*}{ViT / Averaging, $\beta=.1$} & $\mathrm{Acquisition}$ & $-0.13$ & $-0.16$ & $-0.30$ & $-0.04$ & $-0.22$ & [$-0.20$, $-0.14$] \\
 & $\mathrm{AF}$ & $-1.44$ & $-1.33$ & $-1.71$ & $-1.49$ & $-1.06$ & [$-1.49$, $-1.33$] \\
 & $\mathrm{FAA}$ & $+1.17$ & $+1.04$ & $+1.24$ & $+1.30$ & $+0.74$ & [$+1.05$, $+1.19$] \\
 & $\mathrm{AIA}_{\mathrm{time}}$ & $+0.88$ & $+1.12$ & $+0.96$ & $+1.19$ & $+1.11$ & [$+1.02$, $+1.10$] \\
\cmidrule(lr){2-8}
\multirow{4}{*}{ViT / Averaging, $\beta=.5$} & $\mathrm{Acquisition}$ & $-1.55$ & $-1.11$ & $-0.84$ & $-2.16$ & $-1.37$ & [$-1.55$, $-1.22$] \\
 & $\mathrm{AF}$ & $+1.51$ & $+0.97$ & $+0.56$ & $+3.16$ & $+1.81$ & [$+1.21$, $+1.86$] \\
 & $\mathrm{FAA}$ & $-2.92$ & $-1.98$ & $-1.34$ & $-5.00$ & $-3.01$ & [$-3.23$, $-2.31$] \\
 & $\mathrm{AIA}_{\mathrm{time}}$ & $-3.18$ & $-2.30$ & $-1.69$ & $-5.11$ & $-3.05$ & [$-3.41$, $-2.56$] \\
\cmidrule(lr){2-8}
\midrule
\multirow{4}{*}{ViT / Weight, $0\to .1$} & $\mathrm{Acquisition}$ & $-1.76$ & $-1.43$ & $-1.67$ & $-1.52$ & $-1.66$ & [$-1.65$, $-1.57$] \\
 & $\mathrm{AF}$ & $-18.50$ & $-15.86$ & $-16.53$ & $-15.56$ & $-17.26$ & [$-17.04$, $-16.30$] \\
 & $\mathrm{FAA}$ & $+14.89$ & $+12.85$ & $+13.21$ & $+12.48$ & $+13.88$ & [$+13.10$, $+13.71$] \\
 & $\mathrm{AIA}_{\mathrm{time}}$ & $+9.28$ & $+9.29$ & $+9.37$ & $+8.95$ & $+9.03$ & [$+9.14$, $+9.24$] \\
\cmidrule(lr){2-8}
\multirow{4}{*}{ViT / Weight, $.1\to .5$} & $\mathrm{Acquisition}$ & $-0.52$ & $-0.46$ & $-0.41$ & $-0.83$ & $-0.29$ & [$-0.55$, $-0.42$] \\
 & $\mathrm{AF}$ & $+1.05$ & $-0.97$ & $-0.07$ & $+1.66$ & $+0.72$ & [$+0.18$, $+0.84$] \\
 & $\mathrm{FAA}$ & $-1.47$ & $+0.41$ & $-0.34$ & $-2.33$ & $-0.93$ & [$-1.27$, $-0.58$] \\
 & $\mathrm{AIA}_{\mathrm{time}}$ & $-0.77$ & $-0.33$ & $-0.71$ & $-1.28$ & $-0.40$ & [$-0.79$, $-0.55$] \\
\cmidrule(lr){2-8}
\midrule
\multirow{4}{*}{ViT / Support interaction} & $\mathrm{Acquisition}$ & $+0.27$ & $+0.21$ & $+0.14$ & $+0.87$ & $+0.01$ & [$+0.16$, $+0.37$] \\
 & $\mathrm{AF}$ & $-2.43$ & $-0.76$ & $-1.73$ & $-3.61$ & $-2.53$ & [$-2.58$, $-1.86$] \\
 & $\mathrm{FAA}$ & $+2.46$ & $+0.89$ & $+1.70$ & $+4.12$ & $+2.29$ & [$+1.83$, $+2.64$] \\
 & $\mathrm{AIA}_{\mathrm{time}}$ & $+1.69$ & $+1.50$ & $+1.62$ & $+2.73$ & $+1.47$ & [$+1.57$, $+1.88$] \\
\cmidrule(lr){2-8}
\multirow{4}{*}{ViT / Averaging interaction} & $\mathrm{Acquisition}$ & $-1.42$ & $-0.95$ & $-0.53$ & $-2.12$ & $-1.16$ & [$-1.41$, $-1.02$] \\
 & $\mathrm{AF}$ & $+2.96$ & $+2.30$ & $+2.27$ & $+4.64$ & $+2.87$ & [$+2.60$, $+3.19$] \\
 & $\mathrm{FAA}$ & $-4.09$ & $-3.02$ & $-2.58$ & $-6.30$ & $-3.74$ & [$-4.29$, $-3.36$] \\
 & $\mathrm{AIA}_{\mathrm{time}}$ & $-4.06$ & $-3.42$ & $-2.65$ & $-6.30$ & $-4.16$ & [$-4.49$, $-3.57$] \\
\cmidrule(lr){2-8}
\bottomrule
\end{longtable}

\endgroup

\section{Loss and Gradient Diagnostics}
\label{app:diagnostics}

The diagnostics help describe how the objectives behave during training. Because the active fraction $q$ depends only on the masks of sampled memory examples, paired conditions use matching $q$ sequences even as their model parameters diverge. Table~\ref{tab:diagnostics} summarizes losses, logit norms, and relative gradient magnitudes by averaging recorded measurements within runs, then across seeds within orders, then equally across orders. Measurements are taken at minibatch indices $0,10,20,\ldots$ of each epoch whenever the buffer is nonempty. The gradient ratio is $\beta\|\nabla_{\theta_s}\mathcal{L}_{\mathrm{dis}}\|_2/(\alpha\|\nabla_{\theta_s}\mathcal{L}_{\mathrm{rep\,CE}}\|_2)$, where $\theta_s$ includes all trainable backbone and head parameters with gradients from both losses. Norms combine squared FP32 gradients over these parameters. Undefined ratios with zero denominator are omitted. The reported value is a mean of minibatch ratios, not a ratio of mean norms. Current and stored logit norms are minibatch means of the per-example Euclidean norm over all $C$ outputs. These diagnostics describe trajectories rather than interventions on gradient magnitude.

\begin{table}[ht]
\centering\small
\setlength{\tabcolsep}{3pt}
\caption{Descriptive loss, gradient, and logit norm summaries averaged across minibatches and class orders. The active fraction $q=.300$ reflects memory replay composition.}
\label{tab:diagnostics}
\begin{tabular}{ll | rrr | rr}
\toprule \textbf{Pipeline} & \textbf{Arm} & $\boldsymbol{q}$ & \textbf{Weighted MSE} & \textbf{Gradient ratio} & \multicolumn{2}{c}{\textbf{Logit norm}} \\ 
\cmidrule(lr){6-7}
& & & & & \textbf{Current} & \textbf{Stored} \\ \midrule
\multirow{7}{*}{\textbf{ResNet-18}} & ER & 0.300 & 0.000 & 0.000 & 30.373 & 30.334 \\
\addlinespace[2pt]
 & Unmasked .1 & 0.300 & 0.231 & 4.117 & 32.676 & 36.134 \\
 & Unmasked .5 & 0.300 & 0.457 & 19.313 & 33.312 & 34.671 \\
\addlinespace[2pt]
 & Masked/full .1 & 0.300 & 0.052 & 1.392 & 100.612 & 64.502 \\
 & Masked/full .5 & 0.300 & 0.101 & 3.289 & 103.830 & 65.148 \\
\addlinespace[2pt]
 & Masked/active .1 & 0.300 & 0.087 & 3.043 & 103.176 & 64.996 \\
 & Masked/active .5 & 0.300 & 0.212 & 9.029 & 104.305 & 65.196 \\
\midrule
\multirow{7}{*}{\textbf{ViT-Tiny}} & ER & 0.300 & 0.000 & 0.000 & 31.177 & 31.668 \\
\addlinespace[2pt]
 & Unmasked .1 & 0.300 & 0.118 & 19.785 & 24.171 & 26.079 \\
 & Unmasked .5 & 0.300 & 0.195 & 77.390 & 25.380 & 26.067 \\
\addlinespace[2pt]
 & Masked/full .1 & 0.300 & 0.069 & 1.765 & 69.315 & 47.301 \\
 & Masked/full .5 & 0.300 & 0.089 & 2.597 & 75.364 & 50.104 \\
\addlinespace[2pt]
 & Masked/active .1 & 0.300 & 0.085 & 2.507 & 74.878 & 49.911 \\
 & Masked/active .5 & 0.300 & 0.169 & 3.469 & 78.028 & 51.129 \\
\bottomrule\end{tabular}

\end{table}

Equation~\ref{eq:scale} is exact on the same error tensor. Across separate trained models, both the errors and parameters differ, so the ratio of average losses need not equal the reciprocal of average $q$. In particular, $1/\mathbb{E}[q]$ is generally different from $\mathbb{E}[1/q]$. These summaries describe the optimization trajectories associated with each objective. The same-state norm intervention in Appendix~\ref{app:normmatch} separately tests scalar compensation, and Appendix~\ref{app:local-probes} examines the gradients of omitted components.

\section{Complementary Recipe and Dataset Comparisons}
\label{app:complementary}

This section reports comparisons that complement the component study: a combined recipe that changes support, averaging, and weight together, cross-dataset support-restriction experiments on ImageNet-100, external-framework replay and distillation comparisons in Mammoth, and an empirical sequential reference. Each comparison uses protocols that differ from the component study, as specified in Appendix~\ref{app:protocols}, and their estimates remain separate from the five-order component effects.

\subsection{A Combined-Recipe Comparison}
\label{app:combined}
\begin{figure}[ht]
\centering
\includegraphics[width=\linewidth]{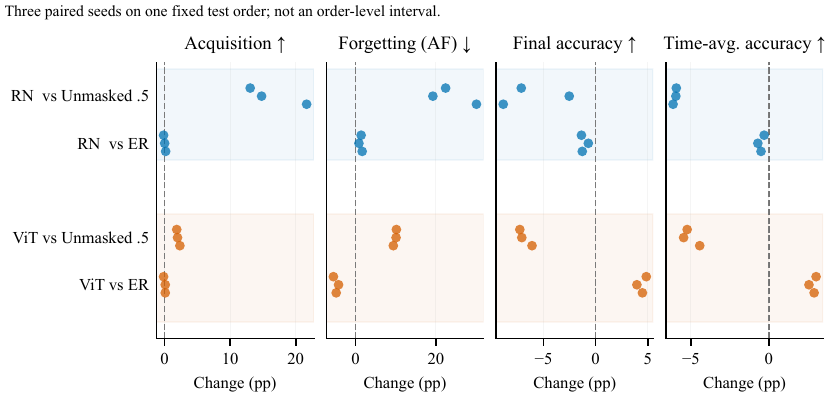}
\caption{Combined masked/active recipe at $\beta=.1$ minus each control, in percentage points. Each point is a paired optimization-seed difference on a separate fixed test order. The three seeds describe variation within that order and are not five order means. This panel does not share the 95\% order-level interval encoding of the component figures.}
\label{fig:recipe}
\end{figure}

The combined-recipe comparison complements the component study by examining a change that affects support, averaging, and weight together: unmasked regression at $\beta=.5$ is replaced by masked/active regression at $\beta=.1$. Selection uses a development order, followed by evaluation on a separate test order with three seeds per pipeline. Appendix~\ref{app:protocols:cifar-dev-confirm} specifies the candidates, selection criterion, and both orders. Table~\ref{tab:combined} reports all paired test-seed effects, and Figure~\ref{fig:recipe} displays the same three seeds. Relative to unmasked regression, the selected recipe improves acquisition while reducing accuracy and retention. Its comparison with ER instead depends on the pipeline, illustrating why both the control and the outcome matter. These estimates describe the combined recipe on one test order and remain separate from the five-order component effects. The three seeds are optimization-seed differences within that order. They do not provide an order-level confidence interval.

\begin{table}[ht]
\centering\small
\caption{Combined masked/active recipe at $\beta=.1$ minus each control across three paired seeds on a separate test order, in percentage points ($\downarrow$ lower AF is better, $\uparrow$ higher is better).}
\label{tab:combined}
\setlength{\tabcolsep}{4.5pt}
\begin{tabular}{lll | rrrr}\toprule \textbf{Pipeline} & \textbf{Control} & \textbf{Seed} & $\Delta\mathrm{Acquisition}$ ($\uparrow$) & $\Delta\mathrm{AF}$ ($\downarrow$) & $\Delta\mathrm{FAA}$ ($\uparrow$) & $\Delta\mathrm{AIA}_{\mathrm{time}}$ ($\uparrow$) \\ \midrule
\multirow{6}{*}{\textbf{ResNet-18}} & \multirow{3}{*}{Unmasked .5} & 25013 & $+21.66$ & $+30.12$ & $-8.86$ & $-6.14$ \\
 &  & 60127 & $+14.80$ & $+19.26$ & $-2.53$ & $-5.97$ \\
 &  & 88191 & $+13.06$ & $+22.43$ & $-7.13$ & $-5.94$ \\
\cmidrule(lr){2-7}
 & \multirow{3}{*}{ER} & 25013 & $+0.18$ & $+1.62$ & $-1.28$ & $-0.49$ \\
 &  & 60127 & $+0.03$ & $+0.81$ & $-0.70$ & $-0.70$ \\
 &  & 88191 & $-0.13$ & $+1.37$ & $-1.36$ & $-0.29$ \\
\midrule
\multirow{6}{*}{\textbf{ViT-Tiny}} & \multirow{3}{*}{Unmasked .5} & 25013 & $+2.35$ & $+9.39$ & $-6.10$ & $-4.43$ \\
 &  & 60127 & $+1.99$ & $+10.08$ & $-7.08$ & $-5.47$ \\
 &  & 88191 & $+1.87$ & $+10.16$ & $-7.27$ & $-5.24$ \\
\cmidrule(lr){2-7}
 & \multirow{3}{*}{ER} & 25013 & $+0.12$ & $-4.86$ & $+4.49$ & $+2.92$ \\
 &  & 60127 & $+0.12$ & $-4.27$ & $+3.96$ & $+2.59$ \\
 &  & 88191 & $-0.13$ & $-5.54$ & $+4.86$ & $+3.05$ \\
\bottomrule\end{tabular}

\end{table}

\subsection{ImageNet-100 Support Restriction}
\label{app:in100-support}

An independent ImageNet-100 experiment examines whether the support-restriction tradeoff observed in CIFAR-100 extends to a second dataset at $\beta=.5$. Three class orders, each with three paired optimization seeds and two conditions (masked/full vs.\ unmasked, both with full denominator), yield 36 training runs and 18 paired comparisons. Table~\ref{tab:in100-support} reports the order-level means and ranges for each pipeline and outcome. The protocol is specified in Appendix~\ref{app:protocols:in100-support}.

\begin{table}[ht]
\centering\small
\caption{ImageNet-100 support restriction: masked/full minus unmasked at $\beta=.5$, in percentage points across three class orders. Entries report the order mean and [min, max] range. \textbf{Bold} marks the more favorable pipeline outcome and \underline{underline} marks the secondary outcome ($\downarrow$ lower is better, $\uparrow$ higher is better).}
\label{tab:in100-support}
\setlength{\tabcolsep}{4pt}
\begin{tabular}{l | *{4}{c}}
\toprule
\textbf{Pipeline} & \multicolumn{4}{c}{\textbf{Performance differences (pp)}} \\
\cmidrule(lr){2-5}
& $\Delta\mathrm{Acquisition}$ ($\uparrow$) & $\Delta\mathrm{AF}$ ($\downarrow$) & $\Delta\mathrm{FAA}$ ($\uparrow$) & $\Delta\mathrm{AIA}_{\mathrm{time}}$ ($\uparrow$) \\
\midrule
ResNet-18 & \textbf{+19.7} [+12.8, +29.5] & \underline{+34.6} [+33.0, +37.2] & \underline{-14.6} [-17.3, -12.2] & \underline{-9.5} [-11.2, -6.8] \\
\midrule
ViT-Tiny & \underline{+0.7} [+0.5, +1.0] & \textbf{-2.4} [-3.4, -1.1] & \textbf{+2.9} [+2.0, +3.7] & \textbf{+3.4} [+3.2, +3.7] \\
\bottomrule
\end{tabular}

\end{table}

In ResNet-18, support restriction produces an acquisition--stability tradeoff consistent with the CIFAR-100 component study: acquisition rises while forgetting increases and both accuracy metrics fall, with all three orders in agreement. The ViT-Tiny pipeline on ImageNet-100 instead improves all four outcomes in every order. With three independent orders, the minimum two-sided exact sign-flip $p$-value is $.25$, so these estimates describe effect sizes and direction rather than statistical rejection. Appendix~\ref{app:competition-posthoc} locates the differing accuracy effects in within-task classification and cross-task competition.

\subsection{ImageNet-100 Stability Effects}

Table~\ref{tab:in100-stability} analyzes an independent ImageNet-100 experiment with No Replay, ER, and stored-logit distillation in each of two pipelines. The order is a fixed stress order, with five optimization seeds rather than five independent orders. The raw quantity is the forgetting reduction $u$ defined in Appendix~\ref{app:headroom}. Shared and nested repair use structural zero with No Replay and ER as the denominator baseline, respectively. Relative columns report the mean of paired seed ratios. All intervals in this table are pointwise seed-level $t$ intervals.

\begin{table}[ht]
\centering\small
\caption{ImageNet-100 stability effects under a fixed order across five optimization seeds, with pointwise 95\% $t$ intervals. Raw repair is in percentage points; shared and nested repair are dimensionless. \textbf{Bold} denotes the higher stability gain between pipelines and \underline{underline} denotes the secondary value.}
\label{tab:in100-stability}
\begin{tabular}{l | ccc}\toprule \textbf{Pipeline} & \textbf{Raw Repair (pp)} & \textbf{Shared Repair} & \textbf{Nested Repair} \\ \midrule
\textbf{ResNet-18} & \textbf{$31.676$} [$27.411$, $35.940$] & \textbf{$0.331$} [$0.286$, $0.375$] & \textbf{$0.643$} [$0.562$, $0.724$] \\
\midrule
\textbf{ViT-Tiny} & \underline{$-0.520$} [$-1.999$, $0.959$] & \underline{$-0.006$} [$-0.021$, $0.010$] & \underline{$-0.011$} [$-0.044$, $0.021$] \\
\bottomrule\end{tabular}

\end{table}

Adding stored-logit distillation to ER does not reduce forgetting in every pre-trained pipeline. In ResNet-18, forgetting decreases by about 32~pp relative to ER, with the interval wholly above zero. In ViT-Tiny, the mean change is instead a small increase of $0.5$~pp, and the interval spans zero. Here, dataset, recipe, and random-stream control differ from the component study, and support is not manipulated. The comparison therefore supplies context for adding distillation rather than evidence of cross-dataset generalization of the support effect. Its seed-level estimates remain separate from the five-order analysis.

\subsection{External-Framework Replay and Distillation Comparisons}
\label{app:mammoth}

To examine acquisition and retention beyond our implementation, we run ER, DER, DER++, and X-DER in the Mammoth framework \citep{buzzega2020dark,boschini2022class} under specified sequential CIFAR-100 recipes with 50 epochs, batch size 32, and five optimization seeds. Five paired contrasts compare adjacent methods and their cumulative differences from ER. Table~\ref{tab:mammoth} reports the mean paired differences and 95\% $t$ intervals. Appendix~\ref{app:protocols:mammoth} specifies the framework and configuration sources.

\begin{table}[ht]
\centering\small
\caption{External-framework replay and distillation comparisons in Mammoth across five seeds, in percentage points with 95\% $t$ intervals. The DER++~$-$~ER and X-DER~$-$~ER rows are algebraic composites of the adjacent-step contrasts and share training runs with them ($\downarrow$ lower is better, $\uparrow$ higher is better).}
\label{tab:mammoth}
\begin{tabular}{ll | r}
\toprule
\textbf{Contrast} & \textbf{Outcome} & \textbf{Mean [95\% CI] (pp)} \\
\midrule
\multirow{4}{*}{DER $-$ ER} & $\mathrm{Acquisition}$ ($\uparrow$) & -2.4 [-2.9, -2.0] \\
 & $\mathrm{AF}$ ($\downarrow$) & -17.6 [-18.3, -16.8] \\
 & $\mathrm{FAA}$ ($\uparrow$) & +13.4 [+12.8, +14.0] \\
 & $\mathrm{AIA}_{\mathrm{time}}$ ($\uparrow$) & +10.5 [+8.9, +12.1] \\
\cmidrule(lr){2-3}
\multirow{4}{*}{DER++ $-$ DER} & $\mathrm{Acquisition}$ ($\uparrow$) & -1.6 [-2.0, -1.2] \\
 & $\mathrm{AF}$ ($\downarrow$) & -3.0 [-3.8, -2.1] \\
 & $\mathrm{FAA}$ ($\uparrow$) & +1.0 [+0.5, +1.6] \\
 & $\mathrm{AIA}_{\mathrm{time}}$ ($\uparrow$) & +1.8 [-0.0, +3.7] \\
\cmidrule(lr){2-3}
\midrule
\multirow{4}{*}{DER++ $-$ ER (composite)} & $\mathrm{Acquisition}$ ($\uparrow$) & \textbf{-4.0} [-4.8, -3.2] \\
 & $\mathrm{AF}$ ($\downarrow$) & \underline{-20.5} [-21.6, -19.4] \\
 & $\mathrm{FAA}$ ($\uparrow$) & \underline{+14.4} [+14.0, +14.8] \\
 & $\mathrm{AIA}_{\mathrm{time}}$ ($\uparrow$) & \underline{+12.3} [+11.1, +13.6] \\
\cmidrule(lr){2-3}
\multirow{4}{*}{X-DER $-$ DER++} & $\mathrm{Acquisition}$ ($\uparrow$) & -17.2 [-17.6, -16.7] \\
 & $\mathrm{AF}$ ($\downarrow$) & -33.6 [-35.0, -32.3] \\
 & $\mathrm{FAA}$ ($\uparrow$) & +13.9 [+12.8, +15.0] \\
 & $\mathrm{AIA}_{\mathrm{time}}$ ($\uparrow$) & +8.6 [+7.6, +9.5] \\
\cmidrule(lr){2-3}
\midrule
\multirow{4}{*}{X-DER $-$ ER (composite)} & $\mathrm{Acquisition}$ ($\uparrow$) & \underline{-21.2} [-22.3, -20.1] \\
 & $\mathrm{AF}$ ($\downarrow$) & \textbf{-54.2} [-54.6, -53.7] \\
 & $\mathrm{FAA}$ ($\uparrow$) & \textbf{+28.3} [+27.5, +29.2] \\
 & $\mathrm{AIA}_{\mathrm{time}}$ ($\uparrow$) & \textbf{+20.9} [+20.1, +21.7] \\
\bottomrule
\end{tabular}

\end{table}

Across the five specified contrasts, final accuracy improves and forgetting decreases while acquisition falls. X-DER has the largest accuracy and stability gains relative to ER, accompanied by the largest acquisition cost. This comparison illustrates the value of evaluating acquisition alongside final performance in an external implementation. The methods change target handling, classification losses, and buffer operations, so their ordering is not a controlled increase in a single distillation strength.

\subsection{Sequential Empirical Reference}
\label{app:seq-reference}

A large-buffer experiment supplies a sequential empirical reference for the forgetting reduction achievable through replay alone. This reference uses the same class order and paired seeds as the retrospective ImageNet-100 stability comparison, but expands the replay memory from 2,000 to 20,000 examples. It trains ER with the same procedure and no distillation. Table~\ref{tab:seq-reference} compares the forgetting reduction of this 20,000-example ER reference relative to the standard 2,000-example ER and DER++ baselines. Appendix~\ref{app:protocols:seq-reference} specifies the protocol.

\begin{table}[ht]
\centering\small
\caption{Sequential empirical reference: AF headroom from 20,000-example ER over the indicated baseline under a fixed ImageNet-100 class order (in percentage points with 95\% $t$ intervals). \textbf{Bold} marks the larger headroom within each pipeline and \underline{underline} marks the smaller headroom. Supported indicates lower bound exceeding $\tau=.01$.}
\label{tab:seq-reference}
\begin{tabular}{ll | cc | c}
\toprule
\textbf{Pipeline} & \textbf{Baseline} & \textbf{AF headroom (pp)} & \textbf{95\% CI} & \textbf{Supported} \\
\midrule
\multirow{2}{*}{ResNet-18} & ER & \textbf{$+23.4$} & [$+22.5$, $+24.3$] & $\checkmark$ \\
 & DER++ & \underline{$-8.3$} & [$-12.8$, $-3.9$] & $\times$ \\
\midrule
\multirow{2}{*}{ViT-Tiny} & ER & \underline{$+23.0$} & [$+21.6$, $+24.4$] & $\checkmark$ \\
 & DER++ & \textbf{$+23.5$} & [$+22.0$, $+25.1$] & $\checkmark$ \\
\bottomrule
\end{tabular}

\end{table}

Relative to 2,000-example ER, the large-buffer reference reduces forgetting substantially in both pipelines, with intervals wholly above zero. Relative to DER++, however, the headroom is negative in ResNet-18, indicating that ten times the replay budget without distillation does not match the stability provided by stored-logit regression at the smaller buffer size. In ViT-Tiny, the headroom relative to DER++ remains positive. The reference therefore characterizes what replay volume alone can achieve. It is not an equal-budget competitor or a theoretical lower bound on forgetting.

\section{Relative Repair and Empirical Scope}
\label{app:headroom}

Let $u=\mathrm{AF}_{\mathrm{ER}}-\mathrm{AF}_{\mathrm{dis}}$ denote forgetting repaired by adding distillation to ER. Positive $u$ means less forgetting, reversing the treatment-minus-control AF sign. For denominator baseline $b$ and reference forgetting $r$, define
\begin{equation}
R_b=\frac{u}{b-r},\qquad b>r.
\label{eq:relative}
\end{equation}
Choosing $b=\mathrm{AF}_{\mathrm{NoReplay}}$ gives \emph{shared repair}, the additional forgetting reduction beyond ER as a fraction of No Replay headroom. Choosing $b=\mathrm{AF}_{\mathrm{ER}}$ gives \emph{nested repair}, the fraction of remaining ER headroom repaired by distillation. A structural-zero reference sets $r=0$, meaning zero measured forgetting, not an optimal learner. These evaluation denominators differ from the training-loss denominators in Equation~\ref{eq:losses}.

\paragraph{What outcome conditioning changes.}
Table~\ref{tab:context} reports the retrospective CIFAR-100 panel, including replay and parameter-efficient comparisons. Each row averages three paired seeds within one of three class orders. Appendix~\ref{app:protocols:cifar-replay} specifies the orders, seeds, and replay objectives. The endpoint rule flags positive AF repair when FAA, final old-task accuracy, or final current-task accuracy decreases. Table~\ref{tab:context-endpoints} supplies the latter two outcomes. The trajectory rule instead checks time-averaged accuracy and mean acquisition. Both use a zero-decrease threshold, so these are descriptive sign-based classifications, not practical-equivalence tests. The endpoint rule identifies tradeoffs in 12 of the 24 comparison--order rows, whereas the trajectory rule identifies 14, differing in two rows. Shared orders and baselines mean that these rows are not independent studies or an estimated population frequency. The continuous effects show how outcome choice changes the interpretation of stability gains.

\paragraph{Adaptation settings.}
The full-fine-tuning comparisons use the ResNet-18 and ViT-Tiny checkpoints described in Appendix~\ref{app:settings}. No Replay denotes sequential fine-tuning on the current class group without replay, not joint training. The parameter-efficient comparisons use the same ViT-Tiny AugReg checkpoint. The Frozen baseline trains only the classification head. L2P uses a pool of ten prompts of length five, selects five prompts using class-token features and learned keys, and uses a pull-constraint coefficient of one \citep{wang2022learning}. No transformer blocks are unfrozen, and no replay is used. CL-LoRA uses rank-16 adapters with scaling coefficient 16 and zero adapter dropout on the combined query/key/value and attention-output projections \citep{he2025cl}. Its replay and no-replay conditions share the adaptation setup. Replay uses a 2,000-example memory and a replay cross-entropy coefficient of $.05$, while the no-replay condition disables that term. All panel runs use ten stages, 20 epochs per stage, batch size 64, SGD with initial learning rate $.005$ and momentum $.9$, zero weight decay, mixed precision, and the $224\times224$ input protocol. These fixed-recipe comparisons characterize outcome tradeoffs rather than tuned method rankings. The parameter-efficient rows serve the relative-repair analysis and do not test the support mechanism.

\begingroup\small
\setlength{\tabcolsep}{2.5pt}
\begin{longtable}{@{}lll | rrrr | cc@{}}
\caption{Retrospective CIFAR-100 comparisons. Differences in percentage points averaged over three paired seeds per order. Acq., End., and Traj. denote acquisition, endpoint, and trajectory rules. \textbf{T} marks a forgetting reduction accompanied by an outcome tradeoff; dashes indicate no tradeoff.}\label{tab:context}\\
\toprule \textbf{Setting} & \textbf{Method / Baseline} & \textbf{Order} & \textbf{$\Delta\mathrm{Acq.}$} & \textbf{$\Delta\mathrm{AF}$} & \textbf{$\Delta\mathrm{FAA}$} & \textbf{$\Delta\mathrm{AIA}_{\mathrm{time}}$} & \textbf{End.} & \textbf{Traj.} \\ \midrule
\endfirsthead
\toprule \textbf{Setting} & \textbf{Method / Baseline} & \textbf{Order} & \textbf{$\Delta\mathrm{Acq.}$} & \textbf{$\Delta\mathrm{AF}$} & \textbf{$\Delta\mathrm{FAA}$} & \textbf{$\Delta\mathrm{AIA}_{\mathrm{time}}$} & \textbf{End.} & \textbf{Traj.} \\ \midrule
\endhead
\multirow{3}{*}{\textbf{RN}} & \multirow{3}{*}{ER / No Replay} & 1 & $+0.41$ & $-39.81$ & $+36.24$ & $+36.59$ & --- & --- \\
 &  & 2 & $+0.61$ & $-41.58$ & $+38.04$ & $+38.39$ & --- & --- \\
 &  & 3 & $+0.33$ & $-39.25$ & $+35.66$ & $+37.00$ & --- & --- \\
\midrule
\multirow{3}{*}{\textbf{RN}} & \multirow{3}{*}{DER++-style / No Replay} & 1 & $-27.42$ & $-76.59$ & $+47.20$ & $+44.74$ & \textbf{T} & \textbf{T} \\
 &  & 2 & $-21.81$ & $-73.84$ & $+47.90$ & $+45.90$ & \textbf{T} & \textbf{T} \\
 &  & 3 & $-8.53$ & $-64.48$ & $+49.50$ & $+45.22$ & \textbf{T} & \textbf{T} \\
\midrule
\multirow{3}{*}{\textbf{RN}} & \multirow{3}{*}{KL target update / No Replay} & 1 & $-0.97$ & $-52.70$ & $+46.45$ & $+43.34$ & --- & \textbf{T} \\
 &  & 2 & $-1.18$ & $-54.00$ & $+47.42$ & $+45.53$ & \textbf{T} & \textbf{T} \\
 &  & 3 & $-1.69$ & $-52.16$ & $+45.25$ & $+44.13$ & \textbf{T} & \textbf{T} \\
\midrule
\multirow{3}{*}{\textbf{ViT}} & \multirow{3}{*}{ER / No Replay} & 1 & $+1.46$ & $-43.37$ & $+40.49$ & $+36.60$ & --- & --- \\
 &  & 2 & $+0.08$ & $-53.41$ & $+48.15$ & $+44.70$ & --- & --- \\
 &  & 3 & $+0.20$ & $-51.57$ & $+46.61$ & $+44.36$ & --- & --- \\
\midrule
\multirow{3}{*}{\textbf{ViT}} & \multirow{3}{*}{DER++-style / No Replay} & 1 & $-0.54$ & $-55.47$ & $+49.38$ & $+43.36$ & --- & \textbf{T} \\
 &  & 2 & $-2.15$ & $-67.83$ & $+58.89$ & $+52.52$ & \textbf{T} & \textbf{T} \\
 &  & 3 & $-1.64$ & $-67.47$ & $+59.08$ & $+52.81$ & \textbf{T} & \textbf{T} \\
\midrule
\multirow{3}{*}{\textbf{ViT}} & \multirow{3}{*}{KL target update / No Replay} & 1 & $+0.25$ & $-52.10$ & $+47.14$ & $+41.60$ & --- & --- \\
 &  & 2 & $-1.87$ & $-63.01$ & $+54.84$ & $+49.41$ & \textbf{T} & \textbf{T} \\
 &  & 3 & $-1.69$ & $-61.45$ & $+53.61$ & $+48.88$ & \textbf{T} & \textbf{T} \\
\midrule
\multirow{3}{*}{\textbf{ViT}} & \multirow{3}{*}{L2P / Frozen} & 1 & $+6.62$ & $+2.99$ & $+3.93$ & $+3.40$ & --- & --- \\
 &  & 2 & $+6.95$ & $+3.22$ & $+4.05$ & $+3.10$ & --- & --- \\
 &  & 3 & $+5.74$ & $+3.41$ & $+2.67$ & $+2.74$ & --- & --- \\
\midrule
\multirow{3}{*}{\textbf{ViT/LoRA}} & \multirow{3}{*}{Replay / No Replay} & 1 & $-0.50$ & $-48.11$ & $+42.80$ & $+37.03$ & \textbf{T} & \textbf{T} \\
 &  & 2 & $-0.51$ & $-48.82$ & $+43.43$ & $+35.69$ & \textbf{T} & \textbf{T} \\
 &  & 3 & $-0.50$ & $-50.18$ & $+44.66$ & $+35.70$ & \textbf{T} & \textbf{T} \\
\bottomrule\end{longtable}

\begin{longtable}{lll | rr | c}
\caption{Final old-task ($A_{T,\mathrm{old}}$) and current-task ($A_{T,T}$) accuracy differences for the retrospective CIFAR-100 panel in percentage points. Together with Table~\ref{tab:context}, these determine the endpoint rule. \textbf{T} denotes a tradeoff.}\label{tab:context-endpoints}\\
\toprule \textbf{Setting} & \textbf{Method / Baseline} & \textbf{Order} & $\Delta A_{T,\mathrm{old}}$ & $\Delta A_{T,T}$ & \textbf{End.} \\ \midrule
\endfirsthead
\toprule \textbf{Setting} & \textbf{Method / Baseline} & \textbf{Order} & $\Delta A_{T,\mathrm{old}}$ & $\Delta A_{T,T}$ & \textbf{End.} \\ \midrule
\endhead
\multirow{3}{*}{\textbf{RN}} & \multirow{3}{*}{ER / No Replay} & 1 & $+40.08$ & $+1.70$ & --- \\
 &  & 2 & $+42.17$ & $+0.80$ & --- \\
 &  & 3 & $+39.51$ & $+0.97$ & --- \\
\midrule
\multirow{3}{*}{\textbf{RN}} & \multirow{3}{*}{DER++-style / No Replay} & 1 & $+57.47$ & $-45.23$ & \textbf{T} \\
 &  & 2 & $+55.67$ & $-22.07$ & \textbf{T} \\
 &  & 3 & $+56.07$ & $-9.67$ & \textbf{T} \\
\midrule
\multirow{3}{*}{\textbf{RN}} & \multirow{3}{*}{KL target update / No Replay} & 1 & $+51.60$ & $+0.17$ & --- \\
 &  & 2 & $+52.75$ & $-0.57$ & \textbf{T} \\
 &  & 3 & $+50.37$ & $-0.77$ & \textbf{T} \\
\midrule
\multirow{3}{*}{\textbf{ViT}} & \multirow{3}{*}{ER / No Replay} & 1 & $+44.62$ & $+3.33$ & --- \\
 &  & 2 & $+53.44$ & $+0.57$ & --- \\
 &  & 3 & $+51.66$ & $+1.17$ & --- \\
\midrule
\multirow{3}{*}{\textbf{ViT}} & \multirow{3}{*}{DER++-style / No Replay} & 1 & $+54.81$ & $+0.57$ & --- \\
 &  & 2 & $+65.57$ & $-1.27$ & \textbf{T} \\
 &  & 3 & $+65.82$ & $-1.60$ & \textbf{T} \\
\midrule
\multirow{3}{*}{\textbf{ViT}} & \multirow{3}{*}{KL target update / No Replay} & 1 & $+52.24$ & $+1.20$ & --- \\
 &  & 2 & $+61.01$ & $-0.73$ & \textbf{T} \\
 &  & 3 & $+59.63$ & $-0.57$ & \textbf{T} \\
\midrule
\multirow{3}{*}{\textbf{ViT}} & \multirow{3}{*}{L2P / Frozen} & 1 & $+3.63$ & $+6.60$ & --- \\
 &  & 2 & $+3.89$ & $+5.57$ & --- \\
 &  & 3 & $+2.47$ & $+4.47$ & --- \\
\midrule
\multirow{3}{*}{\textbf{ViT/LoRA}} & \multirow{3}{*}{Replay / No Replay} & 1 & $+47.61$ & $-0.47$ & \textbf{T} \\
 &  & 2 & $+48.35$ & $-0.83$ & \textbf{T} \\
 &  & 3 & $+49.69$ & $-0.57$ & \textbf{T} \\
\bottomrule\end{longtable}

\endgroup

\paragraph{Connecting total and incremental repair.}
For baseline forgetting $b$, intervention forgetting $a$, and reference forgetting $r$, write the total relative repair as $\rho(a;b,r)=(b-a)/(b-r)$, with $b>r$. With a common No Replay denominator, the shared increment in Equation~\ref{eq:relative} is
\begin{equation}
R_{\mathrm{AF}_{\mathrm{NoReplay}}}=\rho(\mathrm{AF}_{\mathrm{dis}};\mathrm{AF}_{\mathrm{NoReplay}},r)-\rho(\mathrm{AF}_{\mathrm{ER}};\mathrm{AF}_{\mathrm{NoReplay}},r).
\end{equation}
The nested increment is instead $R_{\mathrm{AF}_{\mathrm{ER}}}=\rho(\mathrm{AF}_{\mathrm{dis}};\mathrm{AF}_{\mathrm{ER}},r)$. Thus, shared repair subtracts two total repairs with a common denominator, whereas nested repair directly treats ER as the baseline. Structural zero is a reference on the forgetting functional, not a chance accuracy or a joint-training score. Full-sequence joint training uses future data and therefore cannot supply a sequentially attainable forgetting reference. Alternative normalized accuracy measures also require their original inputs and time axes rather than substitution of an accuracy reference into an AF formula \citep{serra2018hat,hayes2018newmetrics,michel2023newmetrics}.

Tables~\ref{tab:context} and~\ref{tab:context-endpoints} show that accuracy and acquisition change the interpretation of some stability gains, while normalization preserves rankings within comparable strata. All ratios in this panel remain estimable at headroom thresholds $\tau\in\{.005,.01,.02\}$. As Table~\ref{tab:headroom} shows, even the smallest nested headroom in the replay comparisons lies well above these thresholds. The observed tradeoffs therefore call for attention to learning outcomes, not a small-denominator explanation. The large-buffer sequential reference in Appendix~\ref{app:seq-reference} uses a different class order and protocol and is therefore not part of these ratio calculations. The next section uses simulation to examine ratio reliability where headroom is less informative.

\begin{table}[ht]
\centering\small
\caption{Observed shared (No Replay AF) and nested (ER AF) headroom in percentage points, reporting the mean and [min, max] range across paired seed realizations ($\tau=.01$ equals 1 pp).}
\label{tab:headroom}
\begin{tabular}{ll | cc}\toprule \textbf{Dataset} & \textbf{Pipeline} & \textbf{Shared Headroom} & \textbf{Nested Headroom} \\ \midrule
\multirow{2}{*}{\textbf{ImageNet-100}} & ResNet-18 & 95.71 [95.51, 95.87] & 49.24 [48.53, 50.18] \\
 & ViT-Tiny & 94.64 [93.93, 94.93] & 46.01 [45.33, 47.42] \\
\midrule
\multirow{2}{*}{\textbf{CIFAR-100}} & ResNet-18 & 93.93 [93.40, 94.46] & 53.71 [51.24, 56.19] \\
 & ViT-Tiny & 92.52 [77.37, 95.04] & 43.07 [39.40, 51.92] \\
\bottomrule\end{tabular}

\end{table}

\section{Numerical Simulations of Ratio Reliability}
\label{app:uncertainty}

\begin{figure}[t]
\centering
\begin{subfigure}[t]{0.48\linewidth}
  \centering
  \includegraphics[width=\linewidth]{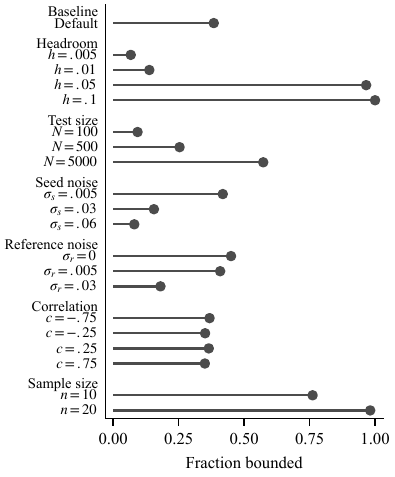}
  \caption{Bounded Fieller-set rate.}
  \label{fig:uncertainty-bounded}
\end{subfigure}
\hfill
\begin{subfigure}[t]{0.48\linewidth}
  \centering
  \includegraphics[width=\linewidth]{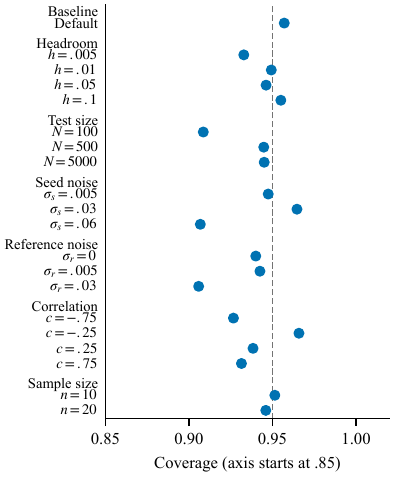}
  \caption{Fieller coverage conditional on boundedness.}
  \label{fig:uncertainty-fieller}
\end{subfigure}
\vskip 0.5\baselineskip
\begin{subfigure}[t]{0.48\linewidth}
  \centering
  \includegraphics[width=\linewidth]{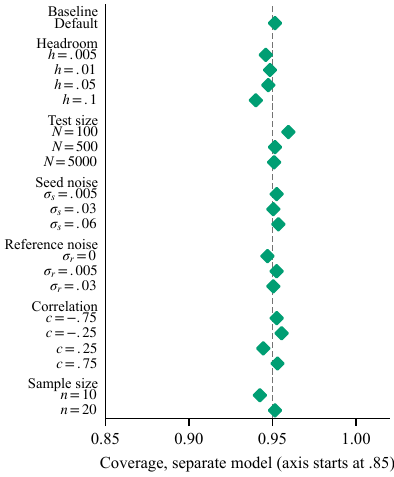}
  \caption{Mean-of-ratios coverage.}
  \label{fig:uncertainty-mor}
\end{subfigure}
\hfill
\begin{subfigure}[t]{0.48\linewidth}
  \centering
  \includegraphics[width=\linewidth]{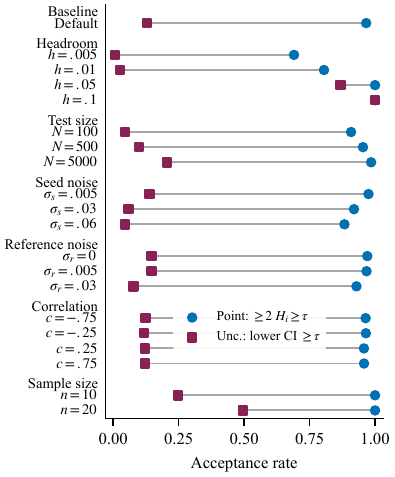}
  \caption{Acceptance of reporting rules.}
  \label{fig:uncertainty-acceptance}
\end{subfigure}
\caption{Ratio reliability under aggregate noise, grouped by the one-factor-at-a-time setting (where ``sd'' denotes standard deviation). Coverage axes in (b) and (c) start at $.85$, and the dashed line marks nominal 95\% coverage. In (d), lines join the two rules within a setting and are not confidence intervals. Subfigures (b) and (c) are not a comparison of two interval methods on the same data-generating model. High conditional coverage need not imply frequent availability of a finite interval. Each row uses 2,000 repetitions.}
\label{fig:uncertainty}
\end{figure}

When headroom is small or uncertain, reporting a ratio requires considering both whether a finite interval is available and how reliably it covers the target. We examine these questions in 20 one-factor-at-a-time settings with 2,000 repetitions each. A point-threshold rule accepts a sample when at least two individual headroom observations satisfy $H_i\geq\tau$, with $\tau=.01$. An uncertainty-aware rule instead requires the lower endpoint of the 95\% $t$ interval for the mean headroom to reach $\tau$. Figure~\ref{fig:uncertainty} compares their acceptance rates with interval boundedness and coverage under the aggregate noise models specified below. This is a simulation-based characterization of the rules rather than an independently validated decision criterion for continual learners.

For each repetition, we draw $n$ independent pairs
\begin{equation}
U_i=\rho h+\epsilon_{u,i}+\eta_{u,i},\qquad
H_i=h+\epsilon_{h,i}+\xi_i+\eta_{h,i},
\end{equation}
where $(\epsilon_{u,i},\epsilon_{h,i})$ is zero-mean Gaussian with marginal standard deviation $\sigma_s$ and correlation $c$. Independently, $\xi_i\sim\mathcal N(0,\sigma_r^2)$ and $\eta_{u,i},\eta_{h,i}\sim\mathcal N(0,.25/N)$. The test-size parameter $N$ controls this Gaussian measurement noise, rather than indexing a sampled classification test set. The ratio-of-means truth is $\mathbb E[U]/\mathbb E[H]=\rho=.4$. Defaults are $h=.02$, $n=5$, $N=1000$, $\sigma_s=\sigma_r=.01$, and $c=0$. Each nondefault setting changes one factor: $h\in\{.005,.01,.05,.1\}$, $N\in\{100,500,5000\}$, $\sigma_s\in\{.005,.03,.06\}$, $\sigma_r\in\{0,.005,.03\}$, $c\in\{-.75,-.25,.25,.75\}$, or $n\in\{10,20\}$. Random seeds are $20260919+j$ for settings indexed $j=0,\ldots,19$ in the displayed order.

The mean-of-ratios calculation uses a separate positive-denominator model. Set $v=\log(1+\min(\sigma_s/h,1)^2)$, draw $\log H_i\sim\mathcal N(\log h-v/2,v)$, and independently draw $R_i\sim\mathcal N(\rho,s_R^2)$ with $s_R=\min(.2,\sqrt{.25/N}/h)$. Taking $U_i=R_iH_i$ makes $\mathbb E[U_i/H_i]=\rho$. Coverage is measured for the ordinary 95\% Student-$t$ interval of the $n$ individual ratios. It is not a comparison of two interval methods on the same data-generating model.

Figure~\ref{fig:uncertainty} compares two interval constructions for a ratio of means. Fieller sets retain numerator--denominator covariance when targeting a ratio of means, whereas the separate mean-of-ratios analysis targets the average of individual ratios. We retain unbounded confidence sets rather than making them finite with an added constant. The figure shows the practical consequence: reasonable coverage among bounded cases can coexist with infrequent availability of a bounded interval. Both quantities are therefore needed to describe ratio reliability. The simulation concerns noisy aggregate quantities and does not reconstruct the task-level historical maximum from summary statistics. Together with the headroom analysis in Appendix~\ref{app:headroom}, these simulations delimit the conditions under which a normalized stability gain can be reported reliably.

\section{Weight-Scaled Component Effects}
\label{app:weight-scaled}
To compare component effects relative to the nominal weight at which they are measured, we introduce a weight-scaled descriptor. For component $X\in\{M,D\}$, where $M$ denotes the support-restriction effect and $D$ the active-output averaging effect, define $S_X=X_{.5}/.5-X_{.1}/.1$ using raw treatment-minus-control differences. This descriptor compares effects per unit nominal weight. It is distinct from the unscaled interaction $X_{.5}-X_{.1}$. Table~\ref{tab:scale-modification} reports order-level means, pointwise intervals, and leave-one-order-out (LOO) ranges in accuracy-fraction units per unit weight. These summaries describe effect modification between the two tested weights, without specifying a response curve or distinguishing linear from nonlinear mechanisms. Under a linear response to the nominal weight, the per-unit effects would agree across weights and $S_X$ would be zero; departures from zero therefore describe how each component effect changes per unit weight, with signs following the raw outcome directions.

\begin{table}[ht]
\centering\small
\caption{Weight-scaled component effects $S_X$ in fraction units per unit weight, where components $M$ and $D$ denote support restriction and active-output averaging, respectively. Entries report order-level means with pointwise 95\% $t$ intervals and five leave-one-order-out (LOO) means.}
\label{tab:scale-modification}
\begin{tabular}{lll | rr}\toprule \textbf{Pipeline} & \textbf{Component} & \textbf{Outcome} & \textbf{Mean [95\% CI]} & \textbf{LOO Range} \\ \midrule
\multirow{8}{*}{\textbf{ResNet-18}} & \multirow{4}{*}{$M$} & $\mathrm{FAA}$ & $1.0435$ [$0.7887$, $1.2982$] & [$0.9731$, $1.1009$] \\
 &  & $\mathrm{AIA}_{\mathrm{time}}$ & $0.7067$ [$0.6177$, $0.7957$] & [$0.6912$, $0.7344$] \\
 &  & $\mathrm{AF}$ & $-1.5692$ [$-2.0822$, $-1.0562$] & [$-1.6716$, $-1.4530$] \\
 &  & $\mathrm{Acquisition}$ & $-0.3109$ [$-0.5710$, $-0.0508$] & [$-0.3736$, $-0.2294$] \\
\cmidrule(lr){2-5}
 & \multirow{4}{*}{$D$} & $\mathrm{FAA}$ & $0.0406$ [$-0.0062$, $0.0875$] & [$0.0258$, $0.0507$] \\
 &  & $\mathrm{AIA}_{\mathrm{time}}$ & $0.0043$ [$-0.0068$, $0.0154$] & [$0.0009$, $0.0066$] \\
 &  & $\mathrm{AF}$ & $-0.0451$ [$-0.0990$, $0.0087$] & [$-0.0565$, $-0.0301$] \\
 &  & $\mathrm{Acquisition}$ & $0.0000$ [$-0.0152$, $0.0152$] & [$-0.0036$, $0.0048$] \\
\midrule
\multirow{8}{*}{\textbf{ViT-Tiny}} & \multirow{4}{*}{$M$} & $\mathrm{FAA}$ & $0.9379$ [$0.8421$, $1.0338$] & [$0.9197$, $0.9617$] \\
 &  & $\mathrm{AIA}_{\mathrm{time}}$ & $0.6267$ [$0.6125$, $0.6408$] & [$0.6228$, $0.6296$] \\
 &  & $\mathrm{AF}$ & $-1.1737$ [$-1.2842$, $-1.0631$] & [$-1.2015$, $-1.1487$] \\
 &  & $\mathrm{Acquisition}$ & $-0.1184$ [$-0.1371$, $-0.0997$] & [$-0.1241$, $-0.1141$] \\
\cmidrule(lr){2-5}
 & \multirow{4}{*}{$D$} & $\mathrm{FAA}$ & $-0.1667$ [$-0.2146$, $-0.1188$] & [$-0.1749$, $-0.1509$] \\
 &  & $\mathrm{AIA}_{\mathrm{time}}$ & $-0.1666$ [$-0.2089$, $-0.1242$] & [$-0.1757$, $-0.1529$] \\
 &  & $\mathrm{AF}$ & $0.1727$ [$0.1389$, $0.2065$] & [$0.1630$, $0.1803$] \\
 &  & $\mathrm{Acquisition}$ & $-0.0113$ [$-0.0354$, $0.0129$] & [$-0.0175$, $-0.0042$] \\
\bottomrule\end{tabular}

\end{table}

These descriptors complement the unscaled interactions reported in Tables~\ref{tab:full-rn} and~\ref{tab:full-vit}: the interaction measures how an effect changes between the two weights, whereas $S_X$ expresses the same comparison relative to the nominal weight at which each effect was measured.

\section{Study Design and Reproduction}
\label{app:reproducibility}

This section summarizes which design decisions were fixed before analysis and what is required to reproduce the study. The component design, contrasts, and analysis units were fixed in advance. The ImageNet-100 support-restriction and combined-recipe studies are independent experiments and are not pooled into the component estimates. The ImageNet-100 stability comparison and the CIFAR-100 panel are analyzed under pre-specified protocols, and the numerical simulations characterize ratio uncertainty under specified noise models.

The tables provide every planned component effect, its interval, order means, and inferential sensitivities. Reproduction requires the specified pre-trained checkpoints and the same class orders, optimization seeds, replay semantics, and input transformations. Appendix~\ref{app:settings} specifies the objective and training procedure, while Tables~\ref{tab:seeds} and~\ref{tab:classorders} provide the exact randomization settings.

The component study uses Python 3.11 and PyTorch 2.10.0 with CUDA 12.8 on an NVIDIA RTX 5070 Ti. The 210 component-study training runs take approximately 120 hours of single-GPU wall time. The ImageNet-100 support-restriction experiment contains 36 runs, the sequential reference contains 10 runs, and the external-framework comparison contains 20 runs in Mammoth. The gradient-norm experiment contains 28 complete runs, with ResNet-18 pairs on an RTX 4070 Ti SUPER and ViT-Tiny pairs on an RTX 5070 Ti. Appendix~\ref{app:normmatch} details the software environments and execution protocol. The masking controls in the official Mammoth code contain 55 runs, those in the public code of CSReL and ProNC contain 54 runs, and the text classification checks contain 40 runs (Appendices~\ref{app:ctrl-methods} and~\ref{app:ctrl-text}). The local probe measurements and trajectory decompositions are diagnostic exploratory analyses kept separate from these complete-run comparisons.

\section*{Reproducibility Statement}
Sections~\ref{sec:setting}--\ref{sec:decomposition} define the objectives and paired comparisons. Appendices~\ref{app:settings}--\ref{app:diagnostics} specify training, target storage, statistical aggregation, and diagnostics. Appendix~\ref{app:uncertainty} gives the simulation models, and Appendix~\ref{app:protocols} specifies the auxiliary comparison protocols. Appendices~\ref{app:normmatch}--\ref{app:controls} describe norm matching, the support-effect decomposition, local probes, the combined-recipe analysis, and the additional recipe, method, and text controls. Exact class orders and optimization seeds accompany the complete-run comparisons.

\subsection*{AI use statement}
In this work, we used generative AI tools to implement methods, assist with translation, create or modify scientific figures, draft parts of the paper, and edit the paper to improve readability. All AI-assisted outputs were reviewed and verified by the authors: generated text was checked against the experimental results and revised where it did not match them, and generated code was tested for correctness. We take responsibility for the final content of this work, including text, claims, and artifacts produced with the aid of generative AI.

\section{Exact Class Sequences}
\label{app:classorders}
The following table specifies the five class sequences used by all seven component-study conditions. Label indices refer to the standard CIFAR-100 dataset, and task boundaries follow each consecutive group of ten labels. Each order was drawn once and then held fixed for every condition in both pipelines, so differences between conditions within an order cannot be attributed to class composition. The additional orders used by the auxiliary comparisons, including the development and test orders of the combined-recipe study and the ImageNet-100 stress order, are listed separately in Appendix~\ref{app:protocols}.
\begin{longtable}{c | l | p{.72\linewidth}}
\caption{Exact CIFAR-100 class orders using standard dataset label indices. Each row is one sequential group of ten classes.}\label{tab:classorders}\\
\toprule \textbf{Order} & \textbf{Stage} & \textbf{Class Indices} \\ \midrule\endfirsthead
\caption[]{Exact CIFAR-100 class orders (continued).}\\
\toprule \textbf{Order} & \textbf{Stage} & \textbf{Class Indices} \\ \midrule\endhead
\multirow{10}{*}{Order 1} & 1 & 94, 60, 90, 27, 4, 18, 51, 99, 98, 89 \\
 & 2 & 64, 41, 68, 53, 82, 32, 57, 93, 91, 59 \\
 & 3 & 63, 34, 35, 16, 87, 54, 30, 44, 42, 70 \\
 & 4 & 26, 85, 10, 0, 45, 28, 33, 65, 52, 19 \\
 & 5 & 67, 25, 40, 50, 49, 88, 3, 73, 6, 80 \\
 & 6 & 2, 61, 83, 8, 86, 39, 47, 75, 11, 78 \\
 & 7 & 62, 71, 48, 81, 77, 14, 15, 74, 37, 95 \\
 & 8 & 20, 17, 66, 72, 38, 92, 76, 13, 29, 22 \\
 & 9 & 21, 46, 7, 24, 96, 9, 58, 36, 69, 5 \\
 & 10 & 23, 97, 1, 31, 79, 12, 56, 43, 55, 84 \\
\midrule
\multirow{10}{*}{Order 2} & 1 & 82, 65, 41, 67, 83, 31, 86, 21, 28, 7 \\
 & 2 & 89, 30, 44, 6, 78, 76, 13, 97, 98, 50 \\
 & 3 & 15, 3, 51, 45, 0, 66, 81, 71, 93, 42 \\
 & 4 & 47, 57, 20, 56, 70, 75, 54, 80, 2, 69 \\
 & 5 & 29, 96, 5, 92, 90, 32, 25, 26, 74, 49 \\
 & 6 & 48, 1, 91, 87, 36, 10, 94, 59, 95, 88 \\
 & 7 & 4, 55, 64, 99, 19, 79, 73, 12, 9, 77 \\
 & 8 & 39, 58, 38, 22, 72, 63, 16, 34, 60, 33 \\
 & 9 & 14, 85, 43, 37, 24, 40, 8, 27, 17, 61 \\
 & 10 & 11, 52, 68, 18, 84, 35, 53, 62, 23, 46 \\
\midrule
\multirow{10}{*}{Order 3} & 1 & 59, 66, 21, 67, 45, 16, 11, 31, 97, 24 \\
 & 2 & 55, 57, 74, 22, 76, 73, 29, 28, 49, 25 \\
 & 3 & 41, 69, 93, 38, 0, 89, 34, 56, 9, 53 \\
 & 4 & 72, 4, 58, 3, 5, 94, 42, 75, 12, 77 \\
 & 5 & 83, 46, 6, 37, 47, 81, 91, 26, 54, 51 \\
 & 6 & 70, 10, 8, 13, 80, 90, 85, 64, 60, 36 \\
 & 7 & 2, 87, 63, 33, 78, 14, 23, 71, 61, 39 \\
 & 8 & 32, 30, 48, 96, 40, 82, 17, 68, 79, 92 \\
 & 9 & 20, 50, 1, 19, 86, 95, 88, 65, 84, 43 \\
 & 10 & 99, 18, 35, 98, 52, 7, 27, 62, 15, 44 \\
\midrule
\multirow{10}{*}{Order 4} & 1 & 18, 40, 76, 59, 88, 12, 16, 31, 4, 51 \\
 & 2 & 39, 63, 60, 21, 19, 24, 14, 44, 33, 5 \\
 & 3 & 42, 22, 41, 85, 52, 73, 82, 98, 32, 25 \\
 & 4 & 64, 1, 3, 28, 84, 7, 17, 91, 0, 79 \\
 & 5 & 9, 43, 26, 92, 72, 48, 10, 23, 97, 70 \\
 & 6 & 65, 68, 45, 34, 30, 69, 11, 15, 96, 81 \\
 & 7 & 77, 56, 53, 6, 57, 47, 29, 94, 35, 50 \\
 & 8 & 13, 46, 86, 49, 89, 95, 58, 27, 80, 90 \\
 & 9 & 38, 37, 55, 71, 62, 75, 36, 2, 83, 74 \\
 & 10 & 93, 78, 67, 20, 61, 99, 54, 87, 66, 8 \\
\midrule
\multirow{10}{*}{Order 5} & 1 & 34, 52, 62, 38, 20, 3, 21, 15, 54, 69 \\
 & 2 & 29, 11, 0, 98, 19, 77, 37, 82, 71, 79 \\
 & 3 & 70, 31, 48, 16, 58, 59, 12, 45, 84, 60 \\
 & 4 & 24, 99, 91, 81, 25, 76, 43, 32, 94, 53 \\
 & 5 & 55, 67, 28, 75, 26, 17, 86, 18, 6, 13 \\
 & 6 & 88, 61, 93, 64, 68, 63, 87, 44, 4, 9 \\
 & 7 & 23, 92, 46, 8, 30, 2, 50, 56, 47, 10 \\
 & 8 & 49, 96, 83, 7, 40, 35, 14, 74, 1, 97 \\
 & 9 & 78, 90, 72, 41, 95, 85, 36, 33, 5, 66 \\
 & 10 & 51, 42, 73, 22, 27, 89, 65, 80, 57, 39 \\
\bottomrule\end{longtable}

\section{Protocols for Auxiliary Comparisons}
\label{app:protocols}

This appendix specifies the protocols of the auxiliary comparisons cited in the main text: the ImageNet-100 stability comparison, the retrospective CIFAR-100 panel, the combined-recipe selection procedure, the ImageNet-100 support-restriction comparison, the external-framework comparison, and the sequential empirical reference. Each of these comparisons differs from the component study in dataset, order construction, method implementation, or random-stream control, and the relevant differences are stated in the corresponding subsection.

\subsection{ImageNet-100 Stability Comparison}
\label{app:protocols:imagenet}

The ImageNet-100 comparison in Table~\ref{tab:in100-stability} uses the 100 synsets and ten task groups listed in Table~\ref{tab:protocol-imagenet-order}. The fixed order is constructed from two per-class scores computed from separate ImageNet-100 training runs: a difficulty score given by per-class reference accuracy, and a stress score given by a class-intrusion margin statistic. After reserving the final ten classes, the remaining 90 are sorted by difficulty into ten strata of nine classes. Within each stratum, classes are assigned to the first nine stages in descending stress-score order, one class per stratum per stage. The final group is held fixed. This construction defines the stress order used here, rather than a random draw from possible class orders, and Table~\ref{tab:protocol-imagenet-order} lists the resulting sequence exactly.

Each of No Replay, ER, and unmasked stored-logit distillation is evaluated under optimization seeds 123, 456, 789, 1024, and 2026 in both pipelines. All backbone and head parameters are trained for 20 epochs per stage with SGD, initial learning rate $.005$, momentum $.9$, and zero weight decay. The learning rate follows cosine decay within each stage, and optimizer state resets at stage boundaries. Current and replay batches contain up to 64 examples. ER uses a 2,000-example memory and replay coefficient $\alpha=.1$. Distillation adds full-head mean squared error with $\beta=.5$. These runs use full precision. Images undergo random-resized cropping to $224\times224$ and horizontal flipping for training, and resizing to 256 followed by center cropping for evaluation, with ImageNet normalization. The backbones use the pre-training sources described in Appendix~\ref{app:settings} and randomly initialized 100-output heads.

The buffer stores augmented input tensors and pre-step logits during the final epoch of each stage and reuses the stored tensors for replay. Both replay terms share a minibatch. Unlike the component study, these runs do not use separate paired random streams for replay sampling and reservoir updates. Together with the dataset and input transformation differences, this makes the comparison a setting-level illustration rather than a replication of an isolated component intervention.

\subsection{Retrospective CIFAR-100 Panel}
\label{app:protocols:cifar-replay}

The three retrospective orders use order seeds 73129, 88241, and 96457, each with paired optimization seeds 31415, 27182, and 16180. Table~\ref{tab:protocol-cifar-additional} gives their exact permutations, separately from the five orders of the component study. The training and input settings are specified in Appendix~\ref{app:headroom}. The DER++-style condition uses full-head unmasked MSE with $\alpha=.1$ and $\beta=.5$, while ER sets $\beta=0$. Current-data and DER++-style replay cross-entropy use the full head. The buffer-update and stored-input conventions match Appendix~\ref{app:settings}, without the separate deterministic replay streams used in the component study.

The KL target-update comparison, adapted from X-DER, examines target updating through a specified objective. Current-data cross-entropy uses the full head. Replay cross-entropy is restricted to classes seen at replay time and has coefficient $.5$. Distillation uses $T_d^2\operatorname{KL}(\operatorname{softmax}(z/T_d)\,\|\,\operatorname{softmax}(f_\theta(x)/T_d))$, averaged over replay examples, with coefficient $.5$ and temperature $T_d=2$. Before training each stage, an evaluation-mode forward pass on stored inputs refreshes target coordinates for the newly introduced classes, leaving other coordinates unchanged. This adaptation omits the additional future-output preparation and constraint terms of reference X-DER. It therefore characterizes a specified target-update recipe rather than reproducing or benchmarking the complete reference method.

\subsection{Combined-Recipe Selection and Testing}
\label{app:protocols:cifar-dev-confirm}

Recipe selection uses one development order (seed 61803) and two optimization seeds (48017 and 99139) in each pipeline. The candidates are masked/full and masked/active regression, each at $\beta\in\{.1,.25,.5,1\}$, with unmasked $\beta=.5$ and ER as controls. These ten conditions yield 40 development runs. Among masked candidates on the four-outcome Pareto frontier in both pipelines, masked/active at $.1$ and masked/full at $.5$ remain. The former is selected for its higher development FAA and lower AF in both pipelines, with an acquisition difference of at most $.00045$ in fraction units.

The selected recipe and the two controls are evaluated on a separate test order (seed 93479), not used for recipe selection, with optimization seeds 25013, 60127, and 88191. The resulting 18 runs supply Table~\ref{tab:combined}. Development and test runs use the component-study training settings, including paired replay streams, but do not enter its five-order estimates. Table~\ref{tab:protocol-cifar-additional} supplies both class permutations.

\subsection{ImageNet-100 Support-Restriction Comparison}
\label{app:protocols:in100-support}

The ImageNet-100 support-restriction experiment in Table~\ref{tab:in100-support} uses the same two pipelines (ResNet-18 ImageNet-1K and ViT-Tiny AugReg) with randomly initialized 100-output heads. Images use random-resized cropping to $224\times224$ and horizontal flipping for training, and resizing to 256 followed by center cropping for evaluation, with ImageNet normalization. Training uses 20 epochs per stage, batch size 64, SGD with initial learning rate $.005$, momentum $.9$, zero weight decay, mixed precision, and a 2,000-example memory with replay coefficient $\alpha=.1$. Both conditions use full denominator at $\beta=.5$: the unmasked condition constrains all $C$ outputs, while the masked/full condition constrains only outputs for classes observed when each example entered memory. Three independent class orders are drawn uniformly from the 100 ImageNet-100 synsets, each with three paired optimization seeds per pipeline. Table~\ref{tab:protocol-in100-support-orders} lists the three sequences together with their order seeds and paired optimization seeds. Replay sampling and memory-update random streams are paired across conditions within each order and seed. This experiment isolates the support-restriction intervention on a second dataset.

\subsection{External-Framework Comparison Protocol}
\label{app:protocols:mammoth}

The external-framework comparison in Table~\ref{tab:mammoth} uses the official Mammoth codebase \citep{boschini2022class} under the sequential CIFAR-100 benchmark. Four methods are evaluated: ER, DER, DER++, and X-DER, using a ResNet-18 backbone trained from scratch, 50 epochs, batch size 32, SGD with learning rate $.03$ and momentum $.9$, ten tasks, and a 500-example buffer. Optimization seeds are 0, 1, 2, 3, and 4. DER, DER++, and X-DER use the upstream sequential CIFAR-100 best configurations for this buffer size. ER uses the default codebase hyperparameters with the X-DER dataset configuration, not an upstream best ER configuration. Because this comparison traces how acquisition, forgetting, and accuracy move together as prediction constraints strengthen across complete recipes, rather than ranking methods under equal tuning budgets, the ER reference serves as a shared starting point for the adjacent contrasts. The framework manages its own buffer updates, data augmentation, and cross-entropy formulation. In particular, reference DER++ draws separate replay minibatches for the two loss terms. These runs train all parameters without mixed precision and compare the specified complete recipes rather than isolated objective components.

\subsection{Sequential Empirical Reference Protocol}
\label{app:protocols:seq-reference}

The sequential empirical reference in Table~\ref{tab:seq-reference} uses the same class order and optimization seeds as the ImageNet-100 stability comparison in Table~\ref{tab:in100-stability}, whose protocol is specified in Appendix~\ref{app:protocols:imagenet}. The memory capacity is expanded from 2,000 to 20,000 examples, and the replay coefficient is $\alpha=.1$. No distillation is applied ($\beta=0$). All other training settings, including the backbone, head initialization, optimizer, and input transformations, match the ImageNet-100 stability protocol. Five optimization seeds are run in each pipeline. The resulting forgetting is compared with the 2,000-example ER and DER++ results from the same order.

The three tables that follow list the exact class sequences referenced above: Table~\ref{tab:protocol-imagenet-order} for the ImageNet-100 stress order, Table~\ref{tab:protocol-cifar-additional} for the retrospective and combined-recipe CIFAR-100 orders, and Table~\ref{tab:protocol-in100-support-orders} for the ImageNet-100 support-restriction orders. Appendix~\ref{app:normmatch} separately specifies the seven-order gradient-norm experiment.

\begin{table}[ht]\centering\small
\caption{Exact ImageNet-100 synsets in the fixed stress order across ten tasks. Synsets use WordNet identifiers with five classes per row.}\label{tab:protocol-imagenet-order}
\begin{tabular}{c | l}\toprule Task & Synsets \\ \midrule
\multirow{2}{*}{Task 1} & n03995372, n02840245, n03498962, n03602883, n04332243 \\
 & n03271574, n04259630, n03584254, n02095570, n02417914 \\
\midrule
\multirow{2}{*}{Task 2} & n03041632, n02910353, n04179913, n04067472, n03223299 \\
 & n02115641, n03891251, n02666196, n02110063, n02346627 \\
\midrule
\multirow{2}{*}{Task 3} & n03481172, n02978881, n03047690, n04476259, n01616318 \\
 & n01560419, n03649909, n02791124, n01558993, n01860187 \\
\midrule
\multirow{2}{*}{Task 4} & n04392985, n02769748, n06596364, n04548362, n04380533 \\
 & n04033995, n02097209, n02109047, n02120079, n02825657 \\
\midrule
\multirow{2}{*}{Task 5} & n03658185, n04099969, n04429376, n01582220, n03424325 \\
 & n02097474, n02963159, n04008634, n02088238, n02007558 \\
\midrule
\multirow{2}{*}{Task 6} & n02979186, n09332890, n01797886, n04004767, n03337140 \\
 & n07695742, n02037110, n02423022, n01776313, n01817953 \\
\midrule
\multirow{2}{*}{Task 7} & n02095314, n03680355, n02124075, n01580077, n03388183 \\
 & n06794110, n02125311, n02101006, n01537544, n09288635 \\
\midrule
\multirow{2}{*}{Task 8} & n03376595, n09428293, n01592084, n03929855, n01796340 \\
 & n07614500, n02006656, n02077923, n01818515, n02342885 \\
\midrule
\multirow{2}{*}{Task 9} & n03016953, n03018349, n02128757, n02123394, n03710721 \\
 & n01819313, n01744401, n04201297, n03240683, n01950731 \\
\midrule
\multirow{2}{*}{Task 10} & n03954731, n04049303, n02916936, n01614925, n01608432 \\
 & n04596742, n01601694, n03935335, n02447366, n03742115 \\
\bottomrule\end{tabular}\end{table}

\begingroup\small\setlength{\tabcolsep}{3pt}\begin{longtable}{ll | p{.64\linewidth}}
\caption{Additional CIFAR-100 class sequences across ten tasks using standard indexing. Seeds: Retrospective 1--3 (73129, 88241, 96457), Development (61803), Test (93479).}\label{tab:protocol-cifar-additional}\\
\toprule Order & Task & Class indices \\ \midrule
\endfirsthead
\toprule Order & Task & Class indices \\ \midrule
\endhead
\multirow{10}{*}{Development} & 1 & 76, 37, 9, 69, 61, 55, 68, 11, 3, 84 \\
 & 2 & 60, 85, 36, 73, 62, 1, 40, 14, 26, 77 \\
 & 3 & 96, 7, 13, 53, 90, 44, 38, 93, 27, 39 \\
 & 4 & 43, 75, 45, 19, 91, 2, 56, 99, 95, 49 \\
 & 5 & 0, 67, 63, 48, 86, 59, 30, 23, 94, 33 \\
 & 6 & 97, 87, 5, 35, 92, 98, 47, 29, 17, 8 \\
 & 7 & 81, 89, 51, 72, 20, 6, 15, 42, 32, 46 \\
 & 8 & 88, 54, 34, 80, 78, 41, 70, 24, 71, 65 \\
 & 9 & 21, 66, 57, 64, 16, 4, 25, 52, 74, 22 \\
 & 10 & 12, 18, 50, 28, 10, 83, 31, 79, 58, 82 \\
\midrule
\multirow{10}{*}{Retrospective 1} & 1 & 66, 63, 97, 27, 17, 43, 0, 50, 40, 74 \\
 & 2 & 3, 4, 82, 39, 60, 79, 13, 68, 45, 57 \\
 & 3 & 10, 46, 91, 70, 1, 31, 33, 69, 71, 64 \\
 & 4 & 11, 92, 85, 87, 18, 76, 52, 26, 62, 15 \\
 & 5 & 89, 22, 7, 94, 8, 95, 25, 59, 61, 35 \\
 & 6 & 16, 84, 48, 12, 28, 14, 98, 96, 38, 86 \\
 & 7 & 73, 77, 42, 29, 41, 34, 30, 47, 2, 88 \\
 & 8 & 75, 44, 81, 80, 49, 9, 23, 51, 32, 20 \\
 & 9 & 37, 21, 36, 56, 99, 78, 54, 65, 55, 90 \\
 & 10 & 24, 19, 5, 58, 6, 93, 67, 53, 72, 83 \\
\midrule
\multirow{10}{*}{Retrospective 2} & 1 & 48, 44, 60, 41, 64, 16, 82, 74, 81, 68 \\
 & 2 & 56, 70, 73, 92, 23, 7, 63, 67, 54, 22 \\
 & 3 & 88, 72, 33, 96, 84, 25, 18, 36, 43, 40 \\
 & 4 & 19, 89, 37, 31, 53, 17, 42, 78, 49, 0 \\
 & 5 & 13, 35, 6, 69, 77, 32, 26, 98, 59, 61 \\
 & 6 & 79, 83, 75, 12, 76, 38, 65, 90, 47, 95 \\
 & 7 & 10, 55, 15, 3, 2, 8, 28, 34, 45, 93 \\
 & 8 & 66, 85, 99, 11, 27, 50, 21, 29, 62, 57 \\
 & 9 & 9, 58, 86, 97, 71, 46, 80, 20, 52, 5 \\
 & 10 & 30, 87, 51, 1, 4, 39, 94, 91, 14, 24 \\
\midrule
\multirow{10}{*}{Retrospective 3} & 1 & 52, 83, 84, 7, 81, 25, 19, 49, 17, 10 \\
 & 2 & 75, 87, 39, 59, 68, 95, 73, 48, 15, 92 \\
 & 3 & 91, 55, 44, 40, 38, 67, 98, 71, 77, 32 \\
 & 4 & 28, 54, 8, 27, 21, 88, 37, 14, 64, 29 \\
 & 5 & 24, 31, 35, 13, 90, 62, 93, 9, 18, 4 \\
 & 6 & 79, 72, 11, 99, 45, 89, 43, 34, 63, 46 \\
 & 7 & 2, 41, 1, 6, 50, 78, 70, 3, 42, 94 \\
 & 8 & 56, 61, 51, 66, 58, 60, 47, 26, 12, 65 \\
 & 9 & 53, 36, 85, 22, 30, 16, 23, 86, 20, 0 \\
 & 10 & 5, 96, 74, 69, 57, 97, 80, 82, 33, 76 \\
\midrule
\multirow{10}{*}{Test} & 1 & 81, 10, 84, 19, 27, 65, 62, 80, 32, 11 \\
 & 2 & 72, 26, 31, 12, 54, 8, 20, 56, 39, 98 \\
 & 3 & 78, 95, 2, 68, 44, 70, 85, 94, 48, 90 \\
 & 4 & 17, 86, 24, 15, 21, 18, 47, 33, 60, 76 \\
 & 5 & 5, 55, 83, 3, 23, 92, 4, 99, 96, 52 \\
 & 6 & 69, 73, 50, 67, 59, 0, 25, 43, 35, 58 \\
 & 7 & 89, 51, 74, 40, 16, 14, 30, 77, 6, 22 \\
 & 8 & 29, 9, 71, 87, 63, 57, 37, 28, 1, 46 \\
 & 9 & 88, 93, 34, 82, 7, 42, 41, 36, 49, 53 \\
 & 10 & 66, 79, 75, 38, 61, 64, 97, 45, 13, 91 \\
\bottomrule\end{longtable}\endgroup

\begingroup\small\setlength{\tabcolsep}{3pt}\begin{longtable}{ll | p{.64\linewidth}}
\caption{ImageNet-100 support-restriction class sequences across ten tasks, in WordNet synsets with five classes per row. Support 1 (order seed 1616461789, optimization seeds 380286043, 1046393546, 1236356477); Support 2 (order seed 1401189492, optimization seeds 416151448, 454674231, 531387718); Support 3 (order seed 1624133933, optimization seeds 1654451320, 1826329731, 1914896595).}\label{tab:protocol-in100-support-orders}\\
\toprule Order & Task & Synsets \\ \midrule
\endfirsthead
\toprule Order & Task & Synsets \\ \midrule
\endhead
\multirow{10}{*}{Support 1} & 1 & n02910353, n03649909, n03498962, n02979186, n02109047, n01601694, n02037110, n06794110, n02123394, n01582220 \\
 & 2 & n01558993, n03481172, n02115641, n03240683, n02125311, n03891251, n03018349, n03742115, n04201297, n01537544 \\
 & 3 & n03016953, n04429376, n03223299, n03584254, n04033995, n09428293, n04380533, n03710721, n03041632, n02769748 \\
 & 4 & n01744401, n09288635, n04476259, n03047690, n02077923, n01818515, n07614500, n02342885, n02124075, n02110063 \\
 & 5 & n04008634, n03935335, n02006656, n02101006, n02007558, n09332890, n03376595, n04548362, n02423022, n04332243 \\
 & 6 & n02097474, n03995372, n07695742, n03658185, n02417914, n01616318, n01614925, n02791124, n01860187, n04049303 \\
 & 7 & n03680355, n02840245, n02097209, n02825657, n01817953, n04099969, n01797886, n02916936, n01950731, n01608432 \\
 & 8 & n02963159, n01819313, n03271574, n04596742, n02095570, n04067472, n04259630, n04004767, n04392985, n03424325 \\
 & 9 & n02120079, n01580077, n02095314, n03337140, n02128757, n02088238, n01776313, n03929855, n02346627, n02447366 \\
 & 10 & n06596364, n04179913, n01796340, n01560419, n02666196, n03388183, n01592084, n03602883, n02978881, n03954731 \\
\midrule
\multirow{10}{*}{Support 2} & 1 & n02115641, n04004767, n01608432, n02769748, n02916936, n01776313, n03742115, n01560419, n04179913, n04596742 \\
 & 2 & n01537544, n02910353, n03271574, n02123394, n02109047, n01950731, n03649909, n02963159, n02037110, n03680355 \\
 & 3 & n01860187, n04392985, n03935335, n03584254, n04067472, n04380533, n01819313, n02840245, n01817953, n02077923 \\
 & 4 & n03223299, n07695742, n03929855, n02095570, n02128757, n04476259, n03602883, n03376595, n01601694, n02346627 \\
 & 5 & n06794110, n01797886, n02423022, n01582220, n01616318, n02095314, n02666196, n02825657, n03658185, n03016953 \\
 & 6 & n06596364, n02006656, n03424325, n03047690, n04429376, n03388183, n02125311, n02101006, n01796340, n03995372 \\
 & 7 & n01818515, n03337140, n04049303, n02342885, n04548362, n04008634, n04099969, n02791124, n09332890, n02979186 \\
 & 8 & n01614925, n01592084, n02120079, n01744401, n01558993, n02088238, n02007558, n03710721, n02097209, n03954731 \\
 & 9 & n01580077, n02124075, n02110063, n02447366, n02417914, n03240683, n04259630, n09428293, n04033995, n04201297 \\
 & 10 & n03498962, n04332243, n03481172, n07614500, n03891251, n02097474, n03018349, n02978881, n03041632, n09288635 \\
\midrule
\multirow{10}{*}{Support 3} & 1 & n06794110, n01582220, n03018349, n01817953, n03584254, n03710721, n01560419, n02840245, n03498962, n03995372 \\
 & 2 & n03742115, n02095314, n03047690, n02097209, n02825657, n02791124, n01776313, n02095570, n02128757, n03649909 \\
 & 3 & n01818515, n02037110, n03891251, n02123394, n03935335, n01616318, n02979186, n04033995, n03376595, n07614500 \\
 & 4 & n01608432, n03424325, n04099969, n07695742, n02007558, n04179913, n03016953, n01744401, n02417914, n03240683 \\
 & 5 & n03929855, n09288635, n02916936, n02447366, n01537544, n09428293, n02124075, n02088238, n03337140, n01797886 \\
 & 6 & n06596364, n02346627, n02963159, n02666196, n02769748, n03271574, n02006656, n02110063, n03680355, n01819313 \\
 & 7 & n03388183, n04548362, n04008634, n01592084, n04392985, n02077923, n01614925, n03481172, n01558993, n04004767 \\
 & 8 & n04596742, n02109047, n04049303, n01950731, n04380533, n01601694, n02342885, n01796340, n01580077, n03602883 \\
 & 9 & n02115641, n04332243, n04259630, n03658185, n04067472, n02423022, n01860187, n02097474, n02120079, n02125311 \\
 & 10 & n03954731, n02910353, n02101006, n04429376, n03041632, n04476259, n04201297, n02978881, n03223299, n09332890 \\
\bottomrule\end{longtable}\endgroup

\section{Gradient-Norm Matching and Cross-Task Discrimination}
\label{app:normmatch}

The experiment in Section~\ref{sec:normmatch} compares unmasked distillation with the norm-matched masked gradient in Equation~\ref{eq:normmatch}. It uses the ImageNet-100 training settings in Appendix~\ref{app:protocols:in100-support}, including mixed precision, 20 epochs per task, a 2,000-example memory, full-head classification losses, $\alpha=.1$, and $\beta=.5$. Seven class permutations and one optimization seed per permutation are sampled separately from the three-order support study. Both conditions are trained from the same initialization within each pair, with matched replay sampling, reservoir updates, and stored inputs. The two pipelines share the order--seed specification but are analyzed separately. Table~\ref{tab:normmatch-classorders} lists their exact class sequences and optimization seeds.

\paragraph{Numerical implementation.}
Both candidate gradients are measured on the same forward graph using the current mixed-precision loss scale. After removing that scale, the masked direction is normalized in FP32 parameter space and multiplied by the full-gradient norm. The resulting distillation vector is added to the classification gradient with coefficient $\beta$ before the optimizer step. No gradient of the norm ratio is taken, and no coefficient cap is applied. The procedure stops on nonfinite values, a masked norm at most $\max(10^{-12},10^{-6}\|g_U\|_2)$, or a relative vector-norm error above $5\%$. Every training batch satisfies these checks. They establish numerical matching of the distillation vector, not equality of the full SGD updates along different trajectories.

\paragraph{Statistical units and outcomes.}
The independent unit is an order--seed pair, giving seven units per pipeline. The primary outcome is FAA. Two-sided exact sign-flip tests enumerate the $2^7$ signs of the paired differences under a sign-symmetry null, with Holm correction across the two pipeline tests. Both raw $p$-values are $.015625$ and both adjusted values are $.03125$. Pointwise intervals use $\bar d\pm t_{.975,6}s_d/\sqrt7$. Table~\ref{tab:normmatch} includes all specified secondary outcomes as descriptive estimates, without a second family of confirmatory tests. The FAA differences in Table~\ref{tab:normmatch-orders} are negative in every pair. Leave-one-pair-out means range from $-42.47$ to $-40.21$~pp for ResNet-18 and from $-32.23$ to $-30.95$~pp for ViT-Tiny.

\begin{table}[ht]
\centering\small
\caption{FAA effects of norm-matched masked minus unmasked distillation for each ImageNet-100 order--seed pair, in pp. Pair indices refer to the separately sampled seven-order experiment, not to the earlier three-order support study.}
\label{tab:normmatch-orders}
\begin{tabular}{@{}c | cc@{}}
\toprule
\textbf{Pair} & \textbf{ResNet-18 FAA} & \textbf{ViT-Tiny FAA} \\
\midrule
$P_{1}$ & $-41.32$ & $-37.08$ \\
$P_{2}$ & $-32.88$ & $-29.40$ \\
$P_{3}$ & $-40.32$ & $-30.60$ \\
$P_{4}$ & $-40.26$ & $-32.48$ \\
$P_{5}$ & $-46.44$ & $-30.60$ \\
$P_{6}$ & $-42.84$ & $-32.12$ \\
$P_{7}$ & $-43.62$ & $-30.50$ \\
\bottomrule
\end{tabular}

\end{table}

\paragraph{Interpreting cross-task errors.}
At the final stage, let $A$ be FAA, $W$ accuracy when the true task restricts the candidate classes, and $T_{\mathrm{pred}}$ the probability that the all-class argmax belongs to the true task. There is no additional task-prediction head. These quantities obey $1-A=(1-T_{\mathrm{pred}})+(T_{\mathrm{pred}}-A)$, separating wrong-task predictions from within-task errors after correct task assignment. The gap $G=W-A$ measures how often supplying task identity recovers a correct prediction, and $E_{\mathrm{comp}}=G/W$ is its proportion among examples classified correctly with task identity. All task identities are used for evaluation only. Because the sets of correctly classified examples can differ between conditions, differences in $E_{\mathrm{comp}}$ do not describe a fixed subset of examples harmed by an intervention.

\paragraph{Execution and scope.}
ResNet-18 pairs run on an RTX 4070 Ti SUPER with PyTorch 2.10.0/CUDA 12.8, and ViT-Tiny pairs on an RTX 5070 Ti with PyTorch 2.13.0/CUDA 13.0. Hardware and software are constant within pairs, so between-pipeline effect sizes are not a pure architecture comparison. All 28 runs satisfy the paired numerical checks described above before joint outcome analysis.

\section{Within-Task and Cross-Task Effects of Support Restriction}
\label{app:competition-posthoc}

Table~\ref{tab:competition-posthoc} analyzes the completed unmasked and masked/full trajectories at $\beta=.5$: 60 CIFAR-100 runs from the component study and 36 ImageNet-100 runs from the support comparison. Paired seed differences are averaged within each order and then equally across orders, using five orders on CIFAR-100 and three on ImageNet-100. The analysis decomposes the support effects reported in Section~\ref{sec:findings} rather than supplying an independent replication.

\begin{table}[ht]
\centering\small
\caption{Final-stage decomposition of masked/full minus unmasked effects at $\beta=.5$, in pp. $\Delta A=\Delta W-\Delta G$ by definition, and the $\Delta A$ entries round to the corresponding FAA differences in Tables~\ref{tab:support} and~\ref{tab:in100-support}. The gap relates to the competition share in Table~\ref{tab:normmatch} through $E_{\mathrm{comp}}=G/W$. The gap $G$ and task-prediction accuracy $T_{\mathrm{pred}}$ characterize different events.}
\label{tab:competition-posthoc}
\begin{tabular}{ll | rrrr}
\toprule
\textbf{Dataset} & \textbf{Pipeline} & $\boldsymbol{\Delta W}$ & $\boldsymbol{\Delta G}$ & $\boldsymbol{\Delta A}$ & $\boldsymbol{\Delta T_{\mathrm{pred}}}$ \\
\midrule
CIFAR-100 & ResNet-18 & +5.58 & +17.66 & -12.08 & -13.32 \\
CIFAR-100 & ViT-Tiny & +3.97 & +12.83 & -8.86 & -9.33 \\
ImageNet-100 & ResNet-18 & +3.46 & +18.02 & -14.56 & -15.35 \\
ImageNet-100 & ViT-Tiny & +9.79 & +6.93 & +2.86 & +2.65 \\
\bottomrule
\end{tabular}

\end{table}

Both within-task accuracy and the gap increase in every order within each setting. For ImageNet-100 with ViT-Tiny, the within-task gain is large enough that all-class accuracy and task-prediction accuracy improve despite the larger gap. An increased gap alone therefore does not imply worse overall task prediction. These endpoint identities locate the observed errors without predicting the outcome of a different training setting.

\section{Local Measurements of Omitted Constraints}
\label{app:local-probes}

We measure two reference trajectories, unmasked and masked/full at $\beta=.5$, in each of the four dataset--pipeline settings. Each trajectory uses one development order and one seed, with three tasks and the same 20-epoch training budget per task. Probes are taken before the final update of each task and before the first update of the second task. Candidate losses and gradients are evaluated on the same current-data and replay forward graph without changing the training gradient.

\paragraph{Separating when a class becomes available.}
For each stored example, $S$ denotes coordinates seen at storage, $N$ those unseen at storage but seen at the current stage, and $F$ those still unseen. Their squared-error contributions use the common full-head denominator and sum to the unmasked loss. Table~\ref{tab:component-probe} reports the third-task final-batch measurement on masked trajectories, where the group $N$ covers classes learned in up to two subsequent tasks. The same ordering of group magnitudes already appears at the end of the second task, the first probe checkpoint at which $N$ is populated. The large $N$ contribution shows that deleting unseen-at-storage terms also removes constraints on subsequently learned classes. Gradient energy for $N$ is predominantly in the backbone, so this effect is not confined to the head. Each quantity is a local measurement from one exploratory trajectory per setting, so the supported conclusion is the group ordering, which is consistent across the four settings and separated by one to two orders of magnitude, rather than the exact values.

\begin{figure}[ht]
\centering
\includegraphics[width=0.85\linewidth]{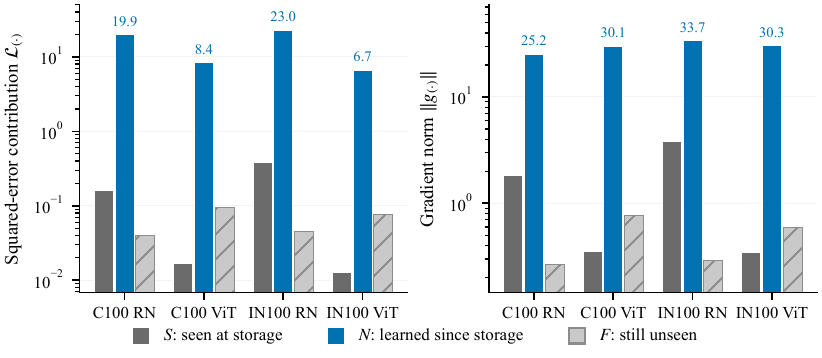}
\caption{The omitted constraints remain active on subsequently learned classes. Squared-error contributions (left) and gradient norms over all trainable parameters (right) before the last update of task three on masked/full trajectories at $\beta=.5$. $S$, $N$, and $F$ denote coordinates seen at storage ($S$), newly learned since storage ($N$), and future/unseen ($F$). Axes are logarithmic, and each bar group is one exploratory trajectory. Appendix Table~\ref{tab:component-probe} gives exact values.}
\label{fig:component-probe}
\end{figure}

\begin{table}[ht]
\centering\small
\setlength{\tabcolsep}{3pt}
\caption{Local masked-trajectory measurements before the last update of task three. $\mathcal{L}_S,\mathcal{L}_N,\mathcal{L}_F$ use the full-head denominator. Gradient norms cover all trainable parameters: $g_S$ is the component retained by masking, whereas $g_N$ and $g_F$ are the two components it omits. Head share is $100\|g_{N,\mathrm{head}}\|^2/\|g_N\|^2$. Each row is a single development trajectory, and the group differences span one to two orders of magnitude in all four settings.}
\label{tab:component-probe}
\begin{tabular}{ll | rrrrrrr}
\toprule
\textbf{Dataset} & \textbf{Pipeline} & $\mathcal{L}_{S}$ & $\mathcal{L}_{N}$ & $\mathcal{L}_{F}$ & $\|g_{S}\|$ & $\|g_{N}\|$ & $\|g_{F}\|$ & \textbf{Head share (\%)} \\
\midrule
CIFAR-100 & ResNet-18 & 0.159 & 19.854 & 0.040 & 1.830 & 25.229 & 0.265 & 26.30 \\
CIFAR-100 & ViT-Tiny & 0.017 & 8.409 & 0.096 & 0.352 & 30.074 & 0.770 & 8.38 \\
ImageNet-100 & ResNet-18 & 0.382 & 22.974 & 0.045 & 3.821 & 33.663 & 0.293 & 16.87 \\
ImageNet-100 & ViT-Tiny & 0.013 & 6.652 & 0.077 & 0.348 & 30.285 & 0.588 & 4.54 \\
\bottomrule
\end{tabular}

\end{table}

\paragraph{Relative structure and common shifts.}
For example $i$, write $q_i=|S_i|/C$ for the fraction of coordinates seen at storage and $\bar S_i=N_i\cup F_i$ for its complement. The batch fraction in Equation~\ref{eq:scale} is $q=B^{-1}\sum_i q_i$. Let $m_G = |G|^{-1}\sum_{c\in G} e_{ic}$ and $v_G = |G|^{-1}\sum_{c\in G} (e_{ic}-m_G)^2$ denote the sample mean and variance of error coordinates over non-empty subset $G\subseteq\{1,\ldots,C\}$. Suppressing the example index on group means and variances, the exact decomposition is
\begin{equation}
\mathcal{L}_{U,i}=q_i v_S+(1-q_i)v_{\bar S}+q_i(1-q_i)(m_S-m_{\bar S})^2+
\bigl(q_i m_S+(1-q_i)m_{\bar S}\bigr)^2.
\end{equation}
The terms separate within-group variation, a relative group shift, and a common shift. Empty-group terms are zero, and the decomposition is applied per example before batch averaging. A common shift leaves softmax probabilities and argmax unchanged, whereas the other terms can affect relative outputs. Masking retains $q_i(v_S+m_S^2)$, so it does not simply remove one orthogonal component of this decomposition. The recorded losses reconstruct the full loss to within $1.81\times10^{-6}$ absolute error. Component-gradient norms are not additive because their inner products need not vanish.

The shared local patterns appear in settings with both positive and negative accuracy effects of masking. They clarify what the omitted constraints act on but do not identify a sufficient predictor of the sign reversal.

\section{Combined Recipe Across the Component-Study Orders}
\label{app:combined-posthoc}

Table~\ref{tab:combined-posthoc} compares masked/active regression at $\beta=.1$ with unmasked regression at $\beta=.5$ and ER across the five orders of the component study. We pair seeds, average within each order, and report the mean with a pointwise 95\% $t$ interval over five orders. These contrasts combine the support, averaging, and weight effects measured separately in that study, complementing the separate-order comparison in Appendix~\ref{app:combined}.

\begin{table}[ht]
\centering\footnotesize
\setlength{\tabcolsep}{3pt}
\caption{Combined-recipe effects over five CIFAR-100 orders: masked/active at $\beta=.1$ minus the indicated control, in pp with pointwise 95\% $t$ intervals.}
\label{tab:combined-posthoc}
\begin{tabular}{lll | r}
\toprule
\textbf{Pipeline} & \textbf{Control} & \textbf{Outcome} & \textbf{Mean [95\% CI]} \\
\midrule
ResNet-18 & Unmasked .5 & FAA & -11.92 [-13.66, -10.18] \\
ResNet-18 & Unmasked .5 & $\mathrm{AIA}_{\mathrm{time}}$ & -7.81 [-9.23, -6.39] \\
ResNet-18 & Unmasked .5 & AF & +31.33 [+26.00, +36.65] \\
ResNet-18 & Unmasked .5 & Acquisition & +19.23 [+11.59, +26.86] \\
ResNet-18 & ER & FAA & -0.80 [-2.05, +0.45] \\
ResNet-18 & ER & $\mathrm{AIA}_{\mathrm{time}}$ & -0.39 [-0.68, -0.10] \\
ResNet-18 & ER & AF & +1.06 [-0.29, +2.41] \\
ResNet-18 & ER & Acquisition & +0.15 [+0.10, +0.21] \\
ViT-Tiny & Unmasked .5 & FAA & -9.12 [-10.37, -7.88] \\
ViT-Tiny & Unmasked .5 & $\mathrm{AIA}_{\mathrm{time}}$ & -5.63 [-6.21, -5.06] \\
ViT-Tiny & Unmasked .5 & AF & +12.23 [+11.08, +13.39] \\
ViT-Tiny & Unmasked .5 & Acquisition & +1.89 [+1.54, +2.23] \\
ViT-Tiny & ER & FAA & +3.41 [+2.56, +4.25] \\
ViT-Tiny & ER & $\mathrm{AIA}_{\mathrm{time}}$ & +2.85 [+2.64, +3.07] \\
ViT-Tiny & ER & AF & -4.03 [-4.98, -3.08] \\
ViT-Tiny & ER & Acquisition & -0.22 [-0.38, -0.07] \\
\bottomrule
\end{tabular}

\end{table}

Relative to unmasked regression, all five orders in both pipelines show higher acquisition and forgetting but lower final and time-averaged accuracy. Relative to ER, ViT-Tiny improves accuracy and retention with a small acquisition cost, whereas ResNet-18 has mixed order-level FAA and AF effects. Thus the same recipe can be favorable relative to one control and unfavorable relative to another, consistent with the separate-order comparison.

\section{Scope of the Comparisons}
\label{app:scope}

The checkpoint and learning-rate controls of Appendix~\ref{app:ctrl-recipes} separate the pre-training source and the learning rates from the dataset, while architecture and recipe remain coupled within each pipeline. ImageNet-100 is not a novel semantic domain relative to the ImageNet pre-training data. All evaluations assess classifiers as trained, without post-hoc bias correction or task-level score offsets. Norm matching controls the same-state distillation component, not its alignment with classification gradients, accumulated momentum, or the full optimization path. The static-weight and add-back comparisons of Appendices~\ref{app:ctrl-coefficient} and~\ref{app:ctrl-addback} train complete objectives and therefore include these trajectory interactions. With one seed per order, the seven-pair experiment cannot separate order variance from optimization variance. Appendix~\ref{app:ctrl-coefficient} adds the masked condition without norm matching on the same pairs. We compare specified rescaling and weight choices rather than all scalar schedules or methods under equal tuning budgets. The local probes are three-task exploratory measurements, the external-framework comparison changes complete recipes, and the large-buffer reference uses additional memory and a single class order.

\begingroup\small\setlength{\tabcolsep}{3pt}
\begin{longtable}{llp{.66\linewidth}}
\caption{Exact class sequences for gradient-norm matching. Class IDs are zero-based ImageNet-1K indices. Each order uses its listed optimization seed in both arms and pipelines.}\label{tab:normmatch-classorders}\\
\toprule Pair & Task & Class IDs \\ \midrule\endfirsthead
\toprule Pair & Task & Class IDs \\ \midrule\endhead
\multicolumn{3}{l}{Pair 1, seed 801672745} \\
1 & 1 & 927, 159, 424, 155, 156, 436, 926, 370, 513, 541 \\
1 & 2 & 8, 924, 158, 389, 308, 306, 833, 160, 423, 7 \\
1 & 3 & 395, 402, 409, 408, 420, 367, 929, 373, 307, 974 \\
1 & 4 & 978, 971, 365, 309, 394, 9, 609, 546, 925, 16 \\
1 & 5 & 13, 511, 975, 151, 933, 369, 305, 15, 396, 154 \\
1 & 6 & 12, 407, 372, 368, 889, 486, 671, 654, 932, 374 \\
1 & 7 & 11, 931, 928, 366, 392, 569, 14, 973, 832, 834 \\
1 & 8 & 977, 970, 397, 10, 579, 157, 558, 835, 301, 390 \\
1 & 9 & 391, 979, 371, 303, 398, 153, 393, 765, 555, 846 \\
1 & 10 & 300, 972, 302, 930, 152, 401, 304, 559, 976, 831 \\
\midrule
\multicolumn{3}{l}{Pair 2, seed 1982377523} \\
2 & 1 & 10, 559, 834, 579, 159, 977, 392, 397, 369, 925 \\
2 & 2 & 14, 152, 370, 933, 304, 541, 303, 300, 973, 160 \\
2 & 3 & 154, 555, 302, 401, 972, 424, 156, 486, 835, 971 \\
2 & 4 & 930, 301, 157, 924, 407, 391, 393, 654, 926, 546 \\
2 & 5 & 309, 511, 927, 371, 409, 12, 831, 366, 11, 396 \\
2 & 6 & 373, 765, 153, 931, 846, 609, 306, 372, 420, 976 \\
2 & 7 & 558, 374, 16, 974, 408, 155, 423, 979, 978, 368 \\
2 & 8 & 889, 367, 832, 932, 402, 151, 929, 513, 928, 8 \\
2 & 9 & 308, 389, 158, 15, 13, 307, 671, 7, 305, 436 \\
2 & 10 & 395, 394, 833, 569, 390, 975, 365, 9, 970, 398 \\
\midrule
\multicolumn{3}{l}{Pair 3, seed 1078471058} \\
3 & 1 & 609, 160, 973, 302, 155, 390, 546, 765, 834, 933 \\
3 & 2 & 654, 555, 972, 154, 157, 926, 486, 569, 373, 371 \\
3 & 3 & 889, 308, 367, 152, 408, 971, 559, 307, 151, 158 \\
3 & 4 & 309, 976, 12, 831, 832, 424, 931, 579, 396, 978 \\
3 & 5 & 671, 365, 407, 558, 13, 7, 11, 974, 10, 306 \\
3 & 6 & 370, 928, 16, 369, 924, 374, 930, 975, 835, 368 \\
3 & 7 & 402, 392, 153, 395, 423, 156, 397, 159, 301, 394 \\
3 & 8 & 393, 372, 409, 401, 436, 846, 303, 929, 977, 541 \\
3 & 9 & 391, 398, 305, 15, 513, 14, 389, 511, 979, 304 \\
3 & 10 & 925, 932, 927, 420, 366, 300, 8, 9, 970, 833 \\
\midrule
\multicolumn{3}{l}{Pair 4, seed 1213180375} \\
4 & 1 & 367, 152, 511, 13, 160, 423, 407, 424, 8, 308 \\
4 & 2 & 846, 9, 372, 833, 927, 395, 373, 14, 157, 301 \\
4 & 3 & 370, 154, 16, 831, 513, 11, 158, 558, 978, 159 \\
4 & 4 & 155, 391, 929, 928, 979, 368, 408, 304, 569, 931 \\
4 & 5 & 401, 7, 974, 420, 975, 371, 834, 765, 609, 12 \\
4 & 6 & 409, 305, 555, 932, 15, 369, 151, 396, 366, 486 \\
4 & 7 & 402, 579, 153, 398, 973, 389, 156, 307, 924, 302 \\
4 & 8 & 972, 10, 832, 546, 309, 300, 393, 436, 374, 889 \\
4 & 9 & 394, 654, 971, 977, 541, 976, 397, 930, 392, 671 \\
4 & 10 & 365, 306, 835, 303, 933, 926, 925, 559, 970, 390 \\
\midrule
\multicolumn{3}{l}{Pair 5, seed 1232458940} \\
5 & 1 & 301, 978, 300, 409, 303, 395, 569, 424, 370, 926 \\
5 & 2 & 609, 10, 546, 671, 8, 765, 372, 832, 929, 930 \\
5 & 3 & 160, 833, 835, 511, 392, 970, 368, 155, 14, 15 \\
5 & 4 & 156, 307, 579, 389, 394, 305, 924, 157, 304, 7 \\
5 & 5 & 367, 558, 928, 927, 979, 308, 13, 976, 158, 309 \\
5 & 6 & 11, 973, 513, 391, 555, 393, 397, 486, 152, 541 \\
5 & 7 & 154, 423, 932, 371, 408, 931, 159, 9, 153, 654 \\
5 & 8 & 972, 365, 398, 834, 151, 401, 396, 831, 302, 559 \\
5 & 9 & 975, 306, 16, 436, 974, 889, 933, 373, 366, 925 \\
5 & 10 & 12, 977, 420, 402, 971, 369, 407, 390, 846, 374 \\
\midrule
\multicolumn{3}{l}{Pair 6, seed 1261875866} \\
6 & 1 & 15, 156, 930, 374, 671, 368, 513, 300, 16, 609 \\
6 & 2 & 970, 929, 973, 835, 366, 13, 396, 308, 370, 157 \\
6 & 3 & 511, 7, 159, 160, 971, 834, 389, 10, 977, 436 \\
6 & 4 & 569, 979, 541, 928, 393, 424, 976, 555, 11, 978 \\
6 & 5 & 833, 9, 394, 831, 309, 889, 974, 304, 390, 423 \\
6 & 6 & 559, 12, 765, 846, 924, 402, 654, 371, 486, 397 \\
6 & 7 & 302, 306, 303, 154, 401, 155, 372, 408, 926, 151 \\
6 & 8 & 14, 420, 305, 933, 395, 558, 365, 546, 153, 152 \\
6 & 9 & 158, 931, 832, 8, 932, 392, 407, 398, 579, 975 \\
6 & 10 & 927, 972, 409, 391, 373, 925, 301, 367, 369, 307 \\
\midrule
\multicolumn{3}{l}{Pair 7, seed 615771557} \\
7 & 1 & 835, 436, 395, 408, 394, 13, 10, 513, 486, 306 \\
7 & 2 & 372, 159, 16, 158, 975, 511, 392, 305, 931, 367 \\
7 & 3 & 832, 424, 971, 765, 304, 671, 933, 833, 846, 156 \\
7 & 4 & 393, 11, 157, 423, 374, 889, 307, 927, 303, 401 \\
7 & 5 & 970, 930, 834, 12, 546, 402, 15, 154, 370, 407 \\
7 & 6 & 924, 579, 300, 153, 974, 390, 371, 928, 926, 541 \\
7 & 7 & 7, 151, 368, 976, 302, 8, 366, 555, 14, 559 \\
7 & 8 & 972, 301, 609, 9, 398, 932, 569, 391, 973, 831 \\
7 & 9 & 369, 396, 308, 929, 152, 409, 977, 979, 925, 309 \\
7 & 10 & 978, 389, 365, 558, 420, 373, 397, 160, 654, 155 \\
\midrule
\bottomrule\end{longtable}\endgroup

\section{Additional Controls}
\label{app:controls}

This appendix collects the controls that test which omitted constraints drive the masking effect, whether scalar strength can replace them, and whether the support effect persists beyond the reference recipe. Every comparison pairs a treatment with a control trained on the same GPU model and software, under the class orders and seeds stated below, and the predicted direction of each comparison was fixed in advance. Unless stated otherwise, runs follow the component-study recipe of Section~\ref{sec:setting} with $\beta=.5$ and the full denominator, and classifiers are evaluated as trained without post-hoc bias correction.

\subsection{Notation}
\label{app:ctrl-symbols}

\begin{table}[ht]
\centering\small
\caption{Symbols used for stored-logit replay and its decomposition.}
\label{tab:ctrl-symbols}
\begin{tabular}{ll}
\toprule
\textbf{Symbol} & \textbf{Meaning} \\
\midrule
$x_i$, $y_i$ & stored input and label of memory example $i$ \\
$z_{ic}$ & logit of class $c$ stored with example $i$ when it entered memory \\
$f_\theta(x_i)_c$ & current logit of class $c$ for example $i$ \\
$e_{ic}=f_\theta(x_i)_c-z_{ic}$ & deviation of the current logit from the stored logit \\
$B$, $C$ & number of replayed examples in a batch, number of head outputs \\
$M_{ic}$ & one if class $c$ had been observed when example $i$ was stored, zero otherwise \\
$q$ & fraction of active entries $M_{ic}=1$ in a replay batch \\
$S$, $N$, $F$ & classes seen at storage, learned since storage, and still unseen at replay \\
$\mathcal{L}_{\mathrm{cur\,CE}}$ & cross-entropy on current-task examples \\
$\mathcal{L}_{\mathrm{rep\,CE}}$ & cross-entropy on replayed inputs and their stored labels \\
$\mathcal{L}_{\mathrm{dis}}$ & logit-regression loss, one of the three losses in Equation~\ref{eq:losses} \\
$\alpha$, $\beta$ & weights of $\mathcal{L}_{\mathrm{rep\,CE}}$ and $\mathcal{L}_{\mathrm{dis}}$ \\
\bottomrule
\end{tabular}
\end{table}

\subsection{Restoring Single Groups of Omitted Constraints}
\label{app:ctrl-addback}

The $S\cup N$ condition retains the outputs seen at storage and those learned since storage, and $S\cup F$ retains the outputs seen at storage and those still unseen at replay. On CIFAR-100, all four conditions ($\mathrm{U}$, $\mathrm{M}$, $S\cup N$, $S\cup F$) are trained on the five component-study orders with the first optimization seed of each order. On ImageNet-100, $S\cup N$ and $S\cup F$ use the seven order--seed pairs of Section~\ref{sec:normmatch} and are paired with unmasked and masked runs on the same GPU. Table~\ref{tab:ctrl-addback-full} reports all outcomes. In ResNet-18 on CIFAR-100, the unmasked run of the second order reaches a final accuracy of $38.2\%$, about twenty points below the other orders and below the three masked conditions of that order. This single run widens the interval of the masked effect. Excluding that order, $\mathrm{M}-\mathrm{U}$ is $-13.71$~pp, $(S\cup N)-\mathrm{M}$ is $+11.87$~pp, and $(S\cup F)-\mathrm{M}$ is $+0.84$~pp, leaving the conclusion drawn from Table~\ref{tab:addback} unchanged.

Direct paired comparisons $(S\cup N)-(S\cup F)$ yield $+8.75$~pp ($95\%$ interval [$+1.37$, $+16.13$], $\Delta G=-15.28$~pp) for ResNet-18 on CIFAR-100, $+7.03$~pp ([$+5.79$, $+8.27$], $\Delta G=-11.36$~pp) for ViT-Tiny on CIFAR-100, and $+13.35$~pp ([$+10.57$, $+16.12$], $\Delta G=-16.86$~pp) for ResNet-18 on ImageNet-100. On ImageNet-100 with ViT-Tiny, $(S\cup N)-(S\cup F)$ is instead $-5.41$~pp ([$-6.55$, $-4.27$], 0/7): although $G$ falls by $4.12$~pp, within-task accuracy $W$ falls by $9.53$~pp. Because $(S\cup N)-(S\cup F)$ swaps two coordinate groups at once, attribution to $N$ and $F$ separately relies on the four-arm contrasts in Table~\ref{tab:ctrl-addback-full}.

\begin{table}[ht]
\centering\scriptsize
\setlength{\tabcolsep}{2.5pt}
\caption{Restoring single groups of omitted constraints. Paired effects ($X-Y$) in pp with 95\% $t$ intervals and the number of positive orders or pairs.}
\label{tab:ctrl-addback-full}
\resizebox{\linewidth}{!}{\begin{tabular}{llll|c|ccccc}
\toprule
\textbf{Setting} & \textbf{Dataset} & \textbf{Pipeline} & \textbf{Contrast} & $\Delta$FAA & $\Delta$Acq. & $\Delta$AF & $\Delta W$ & $\Delta T_{\mathrm{pred}}$ & $\Delta G$ \\
\midrule
Five orders & CIFAR-100 & ResNet-18 & $(S\cup N)-\mathrm{U}$ & $+0.20$ {\scriptsize [$-6.2$, $+6.6$]} {\scriptsize (2/5)} & $+4.13$ & $+3.77$ & $+0.48$ & $-0.03$ & $+0.28$ \\
Five orders & CIFAR-100 & ResNet-18 & $(S\cup F)-\mathrm{U}$ & $-8.55$ {\scriptsize [$-20.6$, $+3.5$]} {\scriptsize (1/5)} & $+20.63$ & $+30.22$ & $+7.01$ & $-10.08$ & $+15.56$ \\
Five orders & CIFAR-100 & ResNet-18 & $(S\cup N)-\mathrm{M}$ & $+9.42$ {\scriptsize [$+1.7$, $+17.1$]} {\scriptsize (4/5)} & $-16.46$ & $-27.16$ & $-6.34$ & $+10.73$ & $-15.76$ \\
Five orders & CIFAR-100 & ResNet-18 & $(S\cup F)-\mathrm{M}$ & $+0.67$ {\scriptsize [$+0.1$, $+1.2$]} {\scriptsize (4/5)} & $+0.04$ & $-0.71$ & $+0.19$ & $+0.68$ & $-0.49$ \\
Five orders & CIFAR-100 & ResNet-18 & $\mathrm{M}-\mathrm{U}$ & $-9.22$ {\scriptsize [$-21.7$, $+3.3$]} {\scriptsize (1/5)} & $+20.59$ & $+30.92$ & $+6.82$ & $-10.75$ & $+16.04$ \\
Five orders & CIFAR-100 & ViT-Tiny & $(S\cup N)-\mathrm{U}$ & $-1.37$ {\scriptsize [$-2.2$, $-0.5$]} {\scriptsize (0/5)} & $+0.05$ & $+1.58$ & $-0.57$ & $-1.45$ & $+0.80$ \\
Five orders & CIFAR-100 & ViT-Tiny & $(S\cup F)-\mathrm{U}$ & $-8.41$ {\scriptsize [$-9.5$, $-7.3$]} {\scriptsize (0/5)} & $+1.83$ & $+11.37$ & $+3.75$ & $-8.90$ & $+12.16$ \\
Five orders & CIFAR-100 & ViT-Tiny & $(S\cup N)-\mathrm{M}$ & $+7.98$ {\scriptsize [$+7.2$, $+8.8$]} {\scriptsize (5/5)} & $-1.91$ & $-10.99$ & $-4.29$ & $+8.40$ & $-12.27$ \\
Five orders & CIFAR-100 & ViT-Tiny & $(S\cup F)-\mathrm{M}$ & $+0.95$ {\scriptsize [$+0.2$, $+1.7$]} {\scriptsize (5/5)} & $-0.12$ & $-1.19$ & $+0.04$ & $+0.95$ & $-0.91$ \\
Five orders & CIFAR-100 & ViT-Tiny & $\mathrm{M}-\mathrm{U}$ & $-9.36$ {\scriptsize [$-10.2$, $-8.6$]} {\scriptsize (0/5)} & $+1.95$ & $+12.56$ & $+3.72$ & $-9.85$ & $+13.07$ \\
Seven pairs & ImageNet-100 & ResNet-18 & $(S\cup N)-\mathrm{U}$ & $-0.40$ {\scriptsize [$-5.0$, $+4.2$]} {\scriptsize (3/7)} & $+3.91$ & $+2.93$ & $-0.43$ & $-0.44$ & $-0.03$ \\
Seven pairs & ImageNet-100 & ResNet-18 & $(S\cup F)-\mathrm{U}$ & $-13.75$ {\scriptsize [$-18.8$, $-8.7$]} {\scriptsize (0/7)} & $+21.95$ & $+34.29$ & $+3.09$ & $-14.56$ & $+16.83$ \\
Seven pairs & ImageNet-100 & ResNet-18 & $(S\cup N)-\mathrm{M}$ & $+13.49$ {\scriptsize [$+11.1$, $+15.9$]} {\scriptsize (7/7)} & $-18.00$ & $-31.47$ & $-3.49$ & $+14.28$ & $-16.97$ \\
Seven pairs & ImageNet-100 & ResNet-18 & $(S\cup F)-\mathrm{M}$ & $+0.14$ {\scriptsize [$-0.3$, $+0.6$]} {\scriptsize (5/7)} & $+0.04$ & $-0.11$ & $+0.03$ & $+0.16$ & $-0.11$ \\
Seven pairs & ImageNet-100 & ViT-Tiny & $(S\cup N)-\mathrm{U}$ & $-1.39$ {\scriptsize [$-1.8$, $-1.0$]} {\scriptsize (0/7)} & $-0.33$ & $+1.17$ & $-0.25$ & $-1.30$ & $+1.13$ \\
Seven pairs & ImageNet-100 & ViT-Tiny & $(S\cup F)-\mathrm{U}$ & $+4.02$ {\scriptsize [$+2.6$, $+5.4$]} {\scriptsize (7/7)} & $+0.65$ & $-3.75$ & $+9.27$ & $+3.93$ & $+5.25$ \\
Seven pairs & ImageNet-100 & ViT-Tiny & $(S\cup N)-\mathrm{M}$ & $-4.80$ {\scriptsize [$-5.6$, $-4.0$]} {\scriptsize (0/7)} & $-0.97$ & $+4.26$ & $-9.24$ & $-4.63$ & $-4.44$ \\
Seven pairs & ImageNet-100 & ViT-Tiny & $(S\cup F)-\mathrm{M}$ & $+0.61$ {\scriptsize [$+0.0$, $+1.2$]} {\scriptsize (6/7)} & $+0.01$ & $-0.67$ & $+0.29$ & $+0.59$ & $-0.32$ \\
\bottomrule
\end{tabular}
}
\end{table}

\subsection{Unamplified Masking, Static Weights, and Amplification Coefficients}
\label{app:ctrl-coefficient}

The masked/full condition at $\beta=.5$ is trained on the seven pairs of Section~\ref{sec:normmatch}, completing the comparison of unmasked, masked, and norm-matched training. For ViT-Tiny, the norm-matched runs in Table~\ref{tab:normmatch} used a different GPU model from the unamplified masked runs, so Table~\ref{tab:normmatch} pairs them with unmasked controls on the original GPU ($\Delta\mathrm{FAA}=-31.83$~pp), whereas Table~\ref{tab:ctrl-threearm} pairs them with fresh unmasked controls on the second GPU ($\Delta\mathrm{FAA}=-31.98$~pp). Unmasked ViT-Tiny runs with identical configurations differ by $+0.16$~pp between the two GPUs (Table~\ref{tab:ctrl-threearm}), matching this difference up to rounding and remaining far below the treatment effects. The static-weight comparison trains the masked/full condition with $\beta\in\{2,8,32\}$ on the first three pairs. At $\beta=32$, the ViT-Tiny training loss becomes non-finite in the first epoch of the second task in all three pairs, so its accuracy reflects a diverged model. Table~\ref{tab:ctrl-threearm} reports both comparisons, and Table~\ref{tab:ctrl-coefficient} reports the amplification factor $\|g_U\|/\|g_M\|$ applied by norm matching, which controls only the current-state distillation gradient norm.

\begin{table}[ht]
\centering\scriptsize
\setlength{\tabcolsep}{2.5pt}
\caption{Unamplified masking, norm matching, and static weights on ImageNet-100. Paired effects ($X-Y$) in pp with 95\% $t$ intervals and the number of positive pairs.}
\label{tab:ctrl-threearm}
\resizebox{\linewidth}{!}{\begin{tabular}{llll|c|ccccc}
\toprule
\textbf{Setting} & \textbf{Dataset} & \textbf{Pipeline} & \textbf{Contrast} & $\Delta$FAA & $\Delta$Acq. & $\Delta$AF & $\Delta W$ & $\Delta T_{\mathrm{pred}}$ & $\Delta G$ \\
\midrule
Seven pairs & ImageNet-100 & ResNet-18 & $\mathrm{M}-\mathrm{U}$ & $-13.89$ {\scriptsize [$-18.8$, $-9.0$]} {\scriptsize (0/7)} & $+21.91$ & $+34.40$ & $+3.06$ & $-14.72$ & $+16.95$ \\
Seven pairs & ImageNet-100 & ResNet-18 & $\mathrm{NM}-\mathrm{M}$ & $-27.21$ {\scriptsize [$-30.0$, $-24.4$]} {\scriptsize (0/7)} & $-2.75$ & $+27.18$ & $-5.47$ & $-26.65$ & $+21.74$ \\
Seven pairs & ImageNet-100 & ResNet-18 & $\mathrm{NM}-\mathrm{U}$ & $-41.10$ {\scriptsize [$-45.0$, $-37.2$]} {\scriptsize (0/7)} & $+19.16$ & $+61.58$ & $-2.41$ & $-41.37$ & $+38.69$ \\
Seven pairs & ImageNet-100 & ViT-Tiny & $\mathrm{M}-\mathrm{U}$ & $+3.41$ {\scriptsize [$+2.4$, $+4.4$]} {\scriptsize (7/7)} & $+0.64$ & $-3.08$ & $+8.98$ & $+3.33$ & $+5.57$ \\
Seven pairs & ImageNet-100 & ViT-Tiny & $\mathrm{NM}-\mathrm{M}$ & $-35.40$ {\scriptsize [$-37.4$, $-33.4$]} {\scriptsize (0/7)} & $-4.99$ & $+33.78$ & $-8.82$ & $-34.74$ & $+26.58$ \\
Seven pairs & ImageNet-100 & ViT-Tiny & $\mathrm{NM}-\mathrm{U}$ & $-31.98$ {\scriptsize [$-34.3$, $-29.6$]} {\scriptsize (0/7)} & $-4.35$ & $+30.70$ & $+0.17$ & $-31.41$ & $+32.15$ \\
Seven pairs & ImageNet-100 & ViT-Tiny & $\mathrm{U}-\mathrm{U}$ (cross-GPU) & $+0.16$ {\scriptsize [$-0.1$, $+0.4$]} {\scriptsize (5/7)} & $+0.23$ & $+0.08$ & $+0.17$ & $+0.15$ & $+0.01$ \\
Static weight & ImageNet-100 & ResNet-18 & $\mathrm{M}(\beta=2)-\mathrm{U}$ & $-10.66$ {\scriptsize [$-20.0$, $-1.3$]} {\scriptsize (0/3)} & $+32.39$ & $+37.24$ & $+3.89$ & $-11.62$ & $+14.55$ \\
Static weight & ImageNet-100 & ResNet-18 & $\mathrm{M}(\beta=8)-\mathrm{U}$ & $-17.60$ {\scriptsize [$-31.7$, $-3.5$]} {\scriptsize (0/3)} & $+31.88$ & $+44.39$ & $+3.09$ & $-18.41$ & $+20.69$ \\
Static weight & ImageNet-100 & ResNet-18 & $\mathrm{M}(\beta=32)-\mathrm{U}$ & $-46.46$ {\scriptsize [$-54.1$, $-38.9$]} {\scriptsize (0/3)} & $+12.36$ & $+54.77$ & $-19.18$ & $-45.58$ & $+27.28$ \\
Static weight & ImageNet-100 & ResNet-18 & $\mathrm{M}(\beta=2)-\mathrm{M}$ & $-1.48$ {\scriptsize [$-2.8$, $-0.1$]} {\scriptsize (0/3)} & $+0.21$ & $+1.88$ & $+0.18$ & $-1.54$ & $+1.66$ \\
Static weight & ImageNet-100 & ViT-Tiny & $\mathrm{M}(\beta=2)-\mathrm{U}$ & $+4.14$ {\scriptsize [$-0.3$, $+8.5$]} {\scriptsize (3/3)} & $+0.71$ & $-3.81$ & $+8.80$ & $+4.03$ & $+4.66$ \\
Static weight & ImageNet-100 & ViT-Tiny & $\mathrm{M}(\beta=8)-\mathrm{U}$ & $-27.03$ {\scriptsize [$-71.0$, $+16.9$]} {\scriptsize (0/3)} & $-11.03$ & $+17.79$ & $-5.45$ & $-26.27$ & $+21.58$ \\
Static weight & ImageNet-100 & ViT-Tiny & $\mathrm{M}(\beta=32)-\mathrm{U}$ & $-52.53$ {\scriptsize [$-56.0$, $-49.0$]} {\scriptsize (0/3)} & $-85.16$ & $-36.25$ & $-75.76$ & $-44.33$ & $-23.23$ \\
Static weight & ImageNet-100 & ViT-Tiny & $\mathrm{M}(\beta=2)-\mathrm{M}$ & $+0.79$ {\scriptsize [$-2.0$, $+3.6$]} {\scriptsize (2/3)} & $+0.01$ & $-0.87$ & $+0.09$ & $+0.75$ & $-0.71$ \\
\bottomrule
\end{tabular}
}
\end{table}

\begin{table}[ht]
\centering\small
\caption{Amplification coefficient $\|g_U\|/\|g_M\|$ of norm matching on the seven ImageNet-100 pairs: median with 10th and 90th percentiles over replay batches, by task and over all batches.}
\label{tab:ctrl-coefficient}
\begin{tabular}{c|cc}
\toprule
\textbf{Task} & \textbf{ResNet-18} & \textbf{ViT-Tiny} \\
\midrule
2 & $23.5$ [$13.2$, $39.9$] & $143.6$ [$33.2$, $1252.8$] \\
4 & $64.9$ [$37.1$, $112.3$] & $314.5$ [$82.5$, $2731.5$] \\
6 & $111.5$ [$62.4$, $194.1$] & $429.7$ [$137.8$, $3926.5$] \\
8 & $154.3$ [$74.4$, $289.5$] & $406.8$ [$162.2$, $3952.8$] \\
10 & $197.3$ [$89.6$, $396.3$] & $358.3$ [$154.2$, $3969.7$] \\
\midrule
All batches & $\mathbf{97.3}$ [$27.4$, $248.5$] & $\mathbf{336.6}$ [$90.4$, $3118.4$] \\
\bottomrule
\end{tabular}

\end{table}

\subsection{Recipes, Checkpoints, and Benchmarks}
\label{app:ctrl-recipes}

KL distillation uses $T^2\,\mathrm{KL}(\mathrm{softmax}(z/T)\,\|\,\mathrm{softmax}(f_\theta(x)/T))$ with $T=2$ and weight $.5$, and its masked version renormalizes both distributions over the classes seen at storage. Its $S\cup N$ version renormalizes over the classes seen at storage or learned since, and its norm-matched version rescales the masked KL gradient to the norm of the full KL gradient at the same state and replay batch, as in Equation~\ref{eq:normmatch}. The seen-class-only cross-entropy protocol restricts both cross-entropy terms to currently observed classes, simulating an expanding head on the fixed classifier without allocating new parameters or changing optimizer state at task boundaries. The slow learner uses a backbone learning rate of $10^{-4}$ and a head learning rate of $10^{-2}$ \citep{zhang2023slca}. The checkpoint controls keep the ViT-Tiny architecture and recipe and replace the pre-trained weights by an ImageNet-21K-only checkpoint (timm \texttt{vit\_tiny\_patch16\_224.augreg\_in21k}) or an ImageNet-1K-only checkpoint (timm \texttt{deit\_tiny\_patch16\_224.fb\_in1k}). CIFAR-100 comparisons use the five component-study orders with the first seed, except the slow learner, which uses two seeds per order, and the checkpoint controls, which use three orders. ImageNet-100 comparisons use the three support-restriction orders with one seed, or two seeds for the checkpoint controls. The ViT-B/16 control follows the DER++ setting of SLCA on CUB-200: the timm \texttt{vit\_base\_patch16\_224.augreg\_in21k} checkpoint, the slow-learner rates, SGD with momentum $0.9$, 50 epochs per task, batch size 64, a memory of 1,000 examples, ten tasks of twenty classes, three class orders with one seed, and gradient checkpointing, which leaves the computation unchanged. The same control on ImageNet-R uses the fixed 80/20 split of the transfer benchmarks. The transfer benchmarks use the reference recipe with a memory of 1,000 examples, three class orders, and two seeds per order: CUB-200 with its official split in ten tasks of twenty classes, ImageNet-R and ImageNet-A, each with a fixed 80/20 split in ten tasks of twenty classes, and Stanford Cars with its official split in seven tasks of twenty-eight classes. Tables~\ref{tab:ctrl-recipe-full}, \ref{tab:ctrl-kl-full}, and~\ref{tab:ctrl-benchmark-full} report all outcomes.

\begin{table}[ht]
\centering\scriptsize
\setlength{\tabcolsep}{2.5pt}
\caption{Masked minus unmasked ($\mathrm{M}-\mathrm{U}$) effects under checkpoint, learning-rate, and seen-class-only cross-entropy controls, in pp with 95\% $t$ intervals and the number of positive orders.}
\label{tab:ctrl-recipe-full}
\resizebox{\linewidth}{!}{\begin{tabular}{llll|c|ccccc}
\toprule
\textbf{Setting} & \textbf{Dataset} & \textbf{Pipeline} & \textbf{Contrast} & $\Delta$FAA & $\Delta$Acq. & $\Delta$AF & $\Delta W$ & $\Delta T_{\mathrm{pred}}$ & $\Delta G$ \\
\midrule
Checkpoint & ImageNet-100 & ViT-Tiny (IN-1K only) & $\mathrm{M}-\mathrm{U}$ & $+2.65$ {\scriptsize [$+1.8$, $+3.5$]} {\scriptsize (3/3)} & $+0.67$ & $-2.20$ & $+5.66$ & $+2.54$ & $+3.01$ \\
Checkpoint & ImageNet-100 & ViT-Tiny (IN-21K only) & $\mathrm{M}-\mathrm{U}$ & $+3.76$ {\scriptsize [$+2.5$, $+5.0$]} {\scriptsize (3/3)} & $+1.03$ & $-3.03$ & $+10.85$ & $+3.38$ & $+7.09$ \\
Checkpoint & CIFAR-100 & ViT-Tiny (IN-1K only) & $\mathrm{M}-\mathrm{U}$ & $-3.91$ {\scriptsize [$-5.9$, $-1.9$]} {\scriptsize (0/3)} & $+1.21$ & $+5.68$ & $+3.32$ & $-4.23$ & $+7.22$ \\
Checkpoint & CIFAR-100 & ViT-Tiny (IN-21K only) & $\mathrm{M}-\mathrm{U}$ & $-6.80$ {\scriptsize [$-11.4$, $-2.2$]} {\scriptsize (0/3)} & $+1.92$ & $+9.69$ & $+4.80$ & $-7.45$ & $+11.60$ \\
Slow learner & CIFAR-100 & ResNet-18 & $\mathrm{M}-\mathrm{U}$ & $-6.76$ {\scriptsize [$-8.9$, $-4.6$]} {\scriptsize (0/5)} & $+8.64$ & $+17.12$ & $+1.75$ & $-7.60$ & $+8.51$ \\
Slow learner & CIFAR-100 & ViT-Tiny & $\mathrm{M}-\mathrm{U}$ & $-3.73$ {\scriptsize [$-4.6$, $-2.9$]} {\scriptsize (0/5)} & $+2.59$ & $+7.02$ & $+2.14$ & $-4.13$ & $+5.87$ \\
Slow learner & ImageNet-100 & ResNet-18 & $\mathrm{M}-\mathrm{U}$ & $-6.47$ {\scriptsize [$-13.1$, $+0.2$]} {\scriptsize (0/3)} & $+14.85$ & $+21.91$ & $+2.29$ & $-7.08$ & $+8.76$ \\
Slow learner & ImageNet-100 & ViT-Tiny & $\mathrm{M}-\mathrm{U}$ & $-0.40$ {\scriptsize [$-1.2$, $+0.4$]} {\scriptsize (0/3)} & $+1.03$ & $+1.59$ & $+3.15$ & $-0.75$ & $+3.55$ \\
Seen-class CE & CIFAR-100 & ResNet-18 & $\mathrm{M}-\mathrm{U}$ & $-17.20$ {\scriptsize [$-19.5$, $-14.9$]} {\scriptsize (0/5)} & $+2.06$ & $+21.40$ & $+2.55$ & $-17.84$ & $+19.75$ \\
Seen-class CE & CIFAR-100 & ViT-Tiny & $\mathrm{M}-\mathrm{U}$ & $-11.07$ {\scriptsize [$-12.0$, $-10.1$]} {\scriptsize (0/5)} & $+1.37$ & $+13.81$ & $+2.26$ & $-11.27$ & $+13.33$ \\
Slow learner & CUB-200 & ViT-B/16 & $\mathrm{M}-\mathrm{U}$ & $-4.94$ {\scriptsize [$-7.7$, $-2.2$]} {\scriptsize (0/3)} & $+3.43$ & $+9.29$ & $+1.22$ & $-5.46$ & $+6.16$ \\
Slow learner & ImageNet-R & ViT-B/16 & $\mathrm{M}-\mathrm{U}$ & $-8.45$ {\scriptsize [$-10.4$, $-6.5$]} {\scriptsize (0/3)} & $+1.27$ & $+10.80$ & $+4.03$ & $-9.12$ & $+12.48$ \\
\bottomrule
\end{tabular}
}
\end{table}

\begin{table}[ht]
\centering\scriptsize
\setlength{\tabcolsep}{2.5pt}
\caption{Support restriction, restoring $S\cup N$, and norm matching (NM) under temperature-scaled KL distillation, in pp with 95\% $t$ intervals and the number of positive orders.}
\label{tab:ctrl-kl-full}
\resizebox{\linewidth}{!}{\begin{tabular}{llll|c|ccccc}
\toprule
\textbf{Setting} & \textbf{Dataset} & \textbf{Pipeline} & \textbf{Contrast} & $\Delta$FAA & $\Delta$Acq. & $\Delta$AF & $\Delta W$ & $\Delta T_{\mathrm{pred}}$ & $\Delta G$ \\
\midrule
KL & CIFAR-100 & ResNet-18 & masked KL $-$ KL & $-12.16$ {\scriptsize [$-13.1$, $-11.2$]} {\scriptsize (0/5)} & $+1.90$ & $+15.63$ & $+2.34$ & $-12.73$ & $+14.50$ \\
KL & CIFAR-100 & ResNet-18 & $(S\cup N)$ KL $-$ KL & $+0.17$ {\scriptsize [$-0.6$, $+1.0$]} {\scriptsize (3/5)} & $-0.06$ & $-0.26$ & $+0.27$ & $+0.18$ & $+0.10$ \\
KL & CIFAR-100 & ResNet-18 & $(S\cup N)$ KL $-$ masked KL & $+12.33$ {\scriptsize [$+11.1$, $+13.6$]} {\scriptsize (5/5)} & $-1.96$ & $-15.88$ & $-2.06$ & $+12.91$ & $-14.40$ \\
KL & CIFAR-100 & ResNet-18 & NM KL $-$ masked KL & $-5.46$ {\scriptsize [$-6.0$, $-4.9$]} {\scriptsize (0/5)} & $-0.28$ & $+5.76$ & $+0.33$ & $-5.46$ & $+5.79$ \\
KL & CIFAR-100 & ResNet-18 & NM KL $-$ KL & $-17.62$ {\scriptsize [$-18.4$, $-16.8$]} {\scriptsize (0/5)} & $+1.62$ & $+21.38$ & $+2.67$ & $-18.19$ & $+20.29$ \\
KL & CIFAR-100 & ViT-Tiny & masked KL $-$ KL & $-6.50$ {\scriptsize [$-6.8$, $-6.2$]} {\scriptsize (0/5)} & $+1.92$ & $+9.36$ & $+2.58$ & $-7.23$ & $+9.08$ \\
KL & CIFAR-100 & ViT-Tiny & $(S\cup N)$ KL $-$ KL & $+0.68$ {\scriptsize [$+0.2$, $+1.2$]} {\scriptsize (5/5)} & $-0.02$ & $-0.78$ & $+0.06$ & $+0.55$ & $-0.62$ \\
KL & CIFAR-100 & ViT-Tiny & $(S\cup N)$ KL $-$ masked KL & $+7.18$ {\scriptsize [$+6.6$, $+7.8$]} {\scriptsize (5/5)} & $-1.94$ & $-10.14$ & $-2.52$ & $+7.79$ & $-9.70$ \\
KL & CIFAR-100 & ViT-Tiny & NM KL $-$ masked KL & $-8.41$ {\scriptsize [$-9.7$, $-7.1$]} {\scriptsize (0/5)} & $-1.81$ & $+7.34$ & $-0.87$ & $-8.24$ & $+7.54$ \\
KL & CIFAR-100 & ViT-Tiny & NM KL $-$ KL & $-14.91$ {\scriptsize [$-16.2$, $-13.6$]} {\scriptsize (0/5)} & $+0.12$ & $+16.70$ & $+1.71$ & $-15.48$ & $+16.62$ \\
KL & ImageNet-100 & ResNet-18 & masked KL $-$ KL & $-10.27$ {\scriptsize [$-16.2$, $-4.4$]} {\scriptsize (0/3)} & $+0.81$ & $+12.31$ & $+1.35$ & $-10.47$ & $+11.62$ \\
KL & ImageNet-100 & ViT-Tiny & masked KL $-$ KL & $-0.29$ {\scriptsize [$-1.0$, $+0.5$]} {\scriptsize (0/3)} & $+0.52$ & $+0.90$ & $+3.43$ & $-0.35$ & $+3.72$ \\
\bottomrule
\end{tabular}
}
\end{table}

\begin{table}[ht]
\centering\scriptsize
\setlength{\tabcolsep}{2.5pt}
\caption{Masked minus unmasked ($\mathrm{M}-\mathrm{U}$) effects on transfer benchmarks under the reference recipe, in pp with 95\% $t$ intervals and the number of positive orders.}
\label{tab:ctrl-benchmark-full}
\resizebox{\linewidth}{!}{\begin{tabular}{llll|c|ccccc}
\toprule
\textbf{Setting} & \textbf{Dataset} & \textbf{Pipeline} & \textbf{Contrast} & $\Delta$FAA & $\Delta$Acq. & $\Delta$AF & $\Delta W$ & $\Delta T_{\mathrm{pred}}$ & $\Delta G$ \\
\midrule
Reference recipe & CUB-200 & ResNet-18 & $\mathrm{M}-\mathrm{U}$ & $-11.47$ {\scriptsize [$-15.5$, $-7.5$]} {\scriptsize (0/3)} & $+1.71$ & $+14.65$ & $+0.50$ & $-12.26$ & $+11.97$ \\
Reference recipe & CUB-200 & ViT-Tiny & $\mathrm{M}-\mathrm{U}$ & $-5.07$ {\scriptsize [$-8.9$, $-1.2$]} {\scriptsize (0/3)} & $+1.67$ & $+7.48$ & $+1.19$ & $-5.59$ & $+6.25$ \\
Reference recipe & ImageNet-R & ResNet-18 & $\mathrm{M}-\mathrm{U}$ & $-12.76$ {\scriptsize [$-15.0$, $-10.6$]} {\scriptsize (0/3)} & $+5.61$ & $+20.41$ & $+5.44$ & $-14.55$ & $+18.20$ \\
Reference recipe & ImageNet-R & ViT-Tiny & $\mathrm{M}-\mathrm{U}$ & $-0.65$ {\scriptsize [$-2.2$, $+0.9$]} {\scriptsize (0/3)} & $+2.10$ & $+3.05$ & $+11.45$ & $-1.24$ & $+12.11$ \\
Reference recipe & Stanford Cars & ResNet-18 & $\mathrm{M}-\mathrm{U}$ & $-11.87$ {\scriptsize [$-14.5$, $-9.2$]} {\scriptsize (0/3)} & $+1.33$ & $+15.40$ & $+2.78$ & $-13.22$ & $+14.65$ \\
Reference recipe & Stanford Cars & ViT-Tiny & $\mathrm{M}-\mathrm{U}$ & $-6.22$ {\scriptsize [$-9.8$, $-2.6$]} {\scriptsize (0/3)} & $+1.87$ & $+9.43$ & $+3.20$ & $-7.25$ & $+9.42$ \\
Reference recipe & ImageNet-A & ResNet-18 & $\mathrm{M}-\mathrm{U}$ & $-1.89$ {\scriptsize [$-3.7$, $-0.1$]} {\scriptsize (0/3)} & $+2.71$ & $+5.11$ & $+2.41$ & $-2.11$ & $+4.30$ \\
Reference recipe & ImageNet-A & ViT-Tiny & $\mathrm{M}-\mathrm{U}$ & $-1.89$ {\scriptsize [$-4.1$, $+0.3$]} {\scriptsize (0/3)} & $+0.95$ & $+3.16$ & $+4.32$ & $-2.27$ & $+6.22$ \\
\bottomrule
\end{tabular}
}
\end{table}

\subsection{Stored-Logit Methods in Public Implementations}
\label{app:ctrl-methods}

The Mammoth control runs the official DER++ implementation \citep{buzzega2020dark} with its best configuration for sequential CIFAR-100 \citep{boschini2022class}: ResNet-18 trained from scratch, a memory of 500 examples, $\alpha=.3$ and $\beta=.5$ in the notation of that code, SGD with learning rate $0.03$ decayed by $0.2$ after epochs 35 and 45, 50 epochs per task, batch size 32, and a fixed class order. The masked version changes only the logit-matching term, which ignores the outputs of classes not yet seen when the example was stored while keeping the same denominator. The two versions are paired over five seeds. Masking lowers final accuracy from $36.56\%$ to $21.42\%$, a difference of $-15.14$~pp with 95\% interval [$-15.93$, $-14.35$], and raises acquisition by $5.21$~pp, forgetting by $22.61$~pp, within-task accuracy by $5.30$~pp, and $G$ by $20.44$~pp, each in all five seeds.

The same intervention is applied inside four further methods of the official code: X-DER with relational prototype classifiers (X-DER-RPC) \citep{boschini2022class}, DER++ with Lipschitz-driven rehearsal (LiDER) \citep{bonicelli2022lider}, and DER++ and X-DER-RPC with stability-inducing weight perturbation (STAR) \citep{eskandar2025star}. All runs use ten tasks and five paired seeds. X-DER-RPC and LiDER use the best configurations of the code for this benchmark and memory size. STAR uses the hyperparameters that its authors report for sequential CIFAR-100 with a memory of 500 examples, which were chosen for a split into five tasks. In each pair, the masked version changes only the logit-matching term. Because X-DER rewrites the stored task index of an example, the classes seen at storage are derived from the task of the stored label. Table~\ref{tab:ctrl-methods} shows that masking lowers final accuracy and widens $G$ in all five seeds of every method. The added mechanisms change the size of the loss, from $4.20$~pp in X-DER-RPC to $18.29$~pp in X-DER-RPC with STAR, but not its direction. The STAR variant of X-DER-RPC in the code also differs from X-DER-RPC in other details, so the gap between these two rows is not attributed to STAR alone.

Recent replay methods use stored outputs with different choices of distillation support. Published methods that evaluate their contribution on top of DER++ or X-DER include STAR, coreset selection by reducible loss \citep{tong2025csrel}, speed-based sampling \citep{hacohen2025sbs}, auxiliary classifiers \citep{szatkowski2025acs}, VBM \citep{kang2025vbm}, adversarially robust replay \citep{mi2025aflc}, selective unlearning in DEDUCE \citep{wang2026deduce}, feature regularization in ProNC \citep{wang2026pronc}, the online optimizer SPIN \citep{wu2026spin}, and state space regularization in Inf-SSM \citep{lee2026infssm}. In the \href{https://github.com/fszatkowski/cl-auxiliary-classifiers}{implementation of auxiliary classifiers}, the DER++ variant expands the classifier and averages the distillation loss only over outputs present when each target was stored. EBDR instead stores averaged soft predictions for reassembled examples \citep{wang2026ebdr}. These examples illustrate where the choice of distillation support arises. Table~\ref{tab:ctrl-methods} reports the measured effect of restricting that support in the tested Mammoth variants, and Tables~\ref{tab:ctrl-author} and~\ref{tab:ctrl-csrel-addback} report it inside the public code of CSReL and ProNC.

\begin{table}[ht]
\centering\scriptsize
\setlength{\tabcolsep}{3pt}
\caption{Masking inside stored-logit methods of the official Mammoth code on sequential CIFAR-100 with a memory of 500 examples. Final accuracy of the unmasked and masked versions in \%, and masked minus unmasked ($\mathrm{M}-\mathrm{U}$) effects in pp with 95\% $t$ intervals and the number of positive seeds.}
\label{tab:ctrl-methods}
\begin{tabular}{l|cc|c|cccc}
\toprule
\textbf{Method} & FAA (U) & FAA (M) & $\Delta$FAA & $\Delta$Acq. & $\Delta$AF & $\Delta W$ & $\Delta G$ \\
\midrule
DER++ & $36.56$ & $21.42$ & $-15.14$ {\scriptsize [$-15.9$, $-14.4$]} {\scriptsize (0/5)} & $+5.21$ & $+22.61$ & $+5.30$ & $+20.44$ \\
DER++ + STAR & $39.70$ & $28.59$ & $-11.12$ {\scriptsize [$-13.1$, $-9.2$]} {\scriptsize (0/5)} & $+8.60$ & $+21.91$ & $+3.11$ & $+14.23$ \\
DER++ + LiDER & $36.58$ & $19.64$ & $-16.95$ {\scriptsize [$-17.9$, $-16.0$]} {\scriptsize (0/5)} & $+10.75$ & $+30.78$ & $+4.00$ & $+20.95$ \\
X-DER-RPC & $48.45$ & $44.25$ & $-4.20$ {\scriptsize [$-5.0$, $-3.4$]} {\scriptsize (0/5)} & $+10.81$ & $+16.66$ & $-1.74$ & $+2.47$ \\
X-DER-RPC + STAR & $47.72$ & $29.43$ & $-18.29$ {\scriptsize [$-19.3$, $-17.3$]} {\scriptsize (0/5)} & $+8.09$ & $+28.54$ & $-1.06$ & $+17.23$ \\
\bottomrule
\end{tabular}

\end{table}

X-DER differs from the other methods in how it treats the outputs that were unseen when an example was stored: it updates their stored targets once their classes are learned. Three policies for these outputs are compared within X-DER-RPC, namely the original update, frozen targets that keep the stored values, and masked targets that receive no distillation. As Table~\ref{tab:ctrl-xder} shows, updating reaches the highest final accuracy, $4.78$~pp above frozen targets and $4.20$~pp above masked targets, in all five seeds. The two alternatives fail in opposite directions: frozen targets hold new classes back with lower acquisition and lower forgetting, whereas masked targets let new classes dominate with higher acquisition and higher forgetting. The masked-minus-frozen FAA difference is $+0.58$~pp with a 95\% interval spanning zero, so these runs do not establish an advantage of freezing over masking. Since each policy acts on all outputs unseen at storage, these runs do not separate classes learned after storage from classes that are still unseen.

\begin{table}[ht]
\centering\scriptsize
\setlength{\tabcolsep}{3pt}
\caption{Three policies for the stored targets of outputs unseen at storage in X-DER-RPC, over five paired seeds. Absolute values in \% and paired differences ($X-Y$) in pp, with the 95\% $t$ interval and the number of positive seeds for $\Delta$FAA.}
\label{tab:ctrl-xder}
\begin{tabular}{l|c|cccc}
\toprule
\textbf{Policy or contrast} & FAA & Acq. & AF & $W$ & $G$ \\
\midrule
Update (original) & $48.45$ & $70.47$ & $24.48$ & $85.53$ & $37.08$ \\
Frozen & $43.67$ & $62.12$ & $22.65$ & $81.36$ & $37.70$ \\
Masked & $44.25$ & $81.27$ & $41.14$ & $83.79$ & $39.54$ \\
\midrule
Frozen $-$ update & $-4.78$ {\scriptsize [$-5.7$, $-3.8$]} {\scriptsize (0/5)} & $-8.34$ & $-1.83$ & $-4.16$ & $+0.62$ \\
Masked $-$ update & $-4.20$ {\scriptsize [$-5.0$, $-3.4$]} {\scriptsize (0/5)} & $+10.81$ & $+16.66$ & $-1.74$ & $+2.47$ \\
Masked $-$ frozen & $+0.58$ {\scriptsize [$-0.2$, $+1.3$]} {\scriptsize (4/5)} & $+19.15$ & $+18.49$ & $+2.43$ & $+1.85$ \\
\bottomrule
\end{tabular}

\end{table}

The same intervention is applied inside the public code of CSReL \citep{tong2025csrel}, which selects stored examples with a reducible loss while retaining the DER++ replay terms in its training objective. Masking acts only on the logit-matching term of the training loss, and the example-selection score still uses the full stored outputs. On sequential CIFAR-100 (ten tasks, 50 epochs per task, no LODE) with a memory of 500 examples and logit-matching weight $0.2$ (the value listed in the hyperparameter table of \citet{tong2025csrel}), the unmasked version reaches $37.11\%$ over five paired seeds against $39.80\%$ reported, and masking lowers final accuracy by $16.79$~pp while widening $G$ by $19.29$~pp in every seed (Table~\ref{tab:ctrl-author}). Using the public script weight of $0.1$ over four paired seeds yields a similar drop of $-15.59$~pp (0/4) and $\Delta G=+15.52$~pp, and reducing the memory to 200 examples at weight $0.2$ lowers accuracy by $15.00$~pp (unmasked $28.80\%$ against $27.79\%$ reported). On sequential Tiny-ImageNet (ten tasks of 20 classes, memory 200, public script weight $0.1$) over four paired seeds, the unmasked baseline reaches $14.53\%$, below the $16.78\%$ reported by \citet{tong2025csrel}, and masking lowers final accuracy to $9.53\%$ ($\Delta\mathrm{FAA}=-4.99$~pp, 0/4) while widening $G$ by $6.98$~pp. Table~\ref{tab:ctrl-csrel-addback} further reports the four-arm restoration test on CIFAR-100 with memory 500 and weight $0.2$ across all five seeds: restoring $N$ ($(S\cup N)-\mathrm{M}$) raises final accuracy by $+15.60$~pp (5/5) and shrinks $G$ by $20.91$~pp, leaving $(S\cup N)-\mathrm{U}=-1.19$~pp (interval spanning zero), whereas restoring $F$ ($(S\cup F)-\mathrm{M}$) changes accuracy by $-0.80$~pp (2/5), leaving $(S\cup F)-\mathrm{U}=-17.59$~pp (0/5). Direct comparison $(S\cup N)-(S\cup F)$ gives $+16.40$~pp ([$+12.61$, $+20.19$], 5/5) with $\Delta G=-21.45$~pp. These runs show that the training-objective dependence on $N$ persists under coreset selection, though they do not decouple the selection score from full outputs or test four-arm restoration on Tiny-ImageNet.

ProNC \citep{wang2026pronc} illustrates an empirical boundary. Its DER++ version stores only examples and labels, recomputes the replay targets at every step with the model saved at the end of the previous task, and from the second task on predicts with fixed equiangular prototypes in feature space rather than with the classifier head. The logit-matching term has weight $0.1$, whereas the prototype distillation term has weight $170$. The runs follow the ProNC settings reported for sequential CIFAR-100 with a memory of 500 examples and the DER++ settings of its code, and masking again changes only the logit-matching term. Over five paired seeds, the unmasked version reaches $46.25\%$ against $47.34\%$ reported, and Table~\ref{tab:ctrl-author} shows no clear accuracy loss under prototype prediction ($\Delta\mathrm{FAA}=+0.84$~pp, 95\% interval [$-0.9$, $+2.5$], $\Delta G=+0.18$~pp). Because this interval spans small losses as well as modest gains, these runs do not establish equivalence between masked and unmasked training. Because ProNC also differs from DER++ in prototype prediction, target recomputation, and strong feature distillation simultaneously, these runs do not isolate which factor accounts for the absence of a measured drop.

\begin{table}[ht]
\centering\scriptsize
\setlength{\tabcolsep}{2.5pt}
\caption{Masking ($\mathrm{M}-\mathrm{U}$) inside the public code of CSReL and ProNC, both in their DER++ versions, over ten tasks. Memory size (Mem.) and logit-matching weight (Wt.) are listed per row. Final accuracy in \%, and paired differences in pp with 95\% $t$ intervals and the number of positive seeds.}
\label{tab:ctrl-author}
\resizebox{\linewidth}{!}{\begin{tabular}{llcc|cc|c|cccc}
\toprule
\textbf{Method} & \textbf{Dataset} & Mem. & Wt. & FAA (U) & FAA (M) & $\Delta$FAA & $\Delta$Acq. & $\Delta$AF & $\Delta W$ & $\Delta G$ \\
\midrule
CSReL--DER++ & CIFAR-100 & 500 & $0.2$ & $37.11$ & $20.33$ & $-16.79$ {\scriptsize [$-21.7$, $-11.9$]} {\scriptsize (0/5)} & $+6.56$ & $+25.94$ & $+2.50$ & $+19.29$ \\
CSReL--DER++ & CIFAR-100 & 500 & $0.1$ & $36.30$ & $20.71$ & $-15.59$ {\scriptsize [$-21.3$, $-9.9$]} {\scriptsize (0/4)} & $+5.72$ & $+23.68$ & $-0.07$ & $+15.52$ \\
CSReL--DER++ & CIFAR-100 & 200 & $0.2$ & $28.80$ & $13.80$ & $-15.00$ {\scriptsize [$-16.9$, $-13.1$]} {\scriptsize (0/4)} & $+11.00$ & $+28.89$ & $-1.31$ & $+13.69$ \\
CSReL--DER++ & Tiny-ImageNet & 200 & $0.1$ & $14.53$ & $9.53$ & $-4.99$ {\scriptsize [$-7.3$, $-2.7$]} {\scriptsize (0/4)} & $+13.72$ & $+20.79$ & $+1.98$ & $+6.98$ \\
ProNC--DER++ & CIFAR-100 & 500 & $0.1$ & $46.25$ & $47.09$ & $+0.84$ {\scriptsize [$-0.9$, $+2.5$]} {\scriptsize (4/5)} & $+5.17$ & $+2.63$ & $+1.02$ & $+0.18$ \\
\bottomrule
\end{tabular}
}
\end{table}

\begin{table}[ht]
\centering\small
\caption{Four-arm restoration inside CSReL--DER++ on sequential CIFAR-100 (memory 500, logit-matching weight $0.2$, five paired seeds). Absolute values in \% and paired differences ($X-Y$) in pp, with 95\% $t$ intervals and the number of positive seeds for $\Delta$FAA.}
\label{tab:ctrl-csrel-addback}
\begin{tabular}{l|c|cccc}
\toprule
\textbf{Condition or contrast} & FAA & Acq. & AF & $W$ & $G$ \\
\midrule
Unmasked (U) & $37.11$ & $78.64$ & $46.14$ & $73.15$ & $36.03$ \\
Masked (M) & $20.33$ & $85.21$ & $72.09$ & $75.64$ & $55.32$ \\
$S\cup N$ & $35.92$ & $76.02$ & $44.56$ & $70.33$ & $34.41$ \\
$S\cup F$ & $19.53$ & $86.39$ & $74.29$ & $75.38$ & $55.85$ \\
\midrule
$\mathrm{M}-\mathrm{U}$ & $-16.79$ {\scriptsize [$-21.7$, $-11.9$]} {\scriptsize (0/5)} & $+6.56$ & $+25.94$ & $+2.50$ & $+19.29$ \\
$(S\cup N)-\mathrm{M}$ & $+15.60$ {\scriptsize [$+12.8$, $+18.4$]} {\scriptsize (5/5)} & $-9.18$ & $-27.53$ & $-5.32$ & $-20.91$ \\
$(S\cup F)-\mathrm{M}$ & $-0.80$ {\scriptsize [$-3.3$, $+1.7$]} {\scriptsize (2/5)} & $+1.18$ & $+2.20$ & $-0.26$ & $+0.54$ \\
$(S\cup N)-\mathrm{U}$ & $-1.19$ {\scriptsize [$-5.5$, $+3.1$]} {\scriptsize (2/5)} & $-2.62$ & $-1.59$ & $-2.82$ & $-1.63$ \\
$(S\cup F)-\mathrm{U}$ & $-17.59$ {\scriptsize [$-23.8$, $-11.4$]} {\scriptsize (0/5)} & $+7.74$ & $+28.15$ & $+2.23$ & $+19.82$ \\
\bottomrule
\end{tabular}

\end{table}

\subsection{Text Classification Checks}
\label{app:ctrl-text}

The mechanism requires only a classifier with one output per class and stored predictions, so the comparison is repeated on intent classification. The first setting uses CLINC150 \citep{larson2019clinc} without its out-of-scope class. Its 150 intents form fifteen tasks of ten classes, and five class orders serve as the unit of analysis. A pre-trained BERT-base encoder \citep{devlin2019bert} is trained in full together with a 150-way linear head, using AdamW with learning rates of $3\times10^{-5}$ for the encoder and $10^{-3}$ for the head, five epochs per task, batch size 32, and inputs of at most 32 tokens. The memory holds 750 examples, five per class on average, filled by reservoir sampling during the last epoch of each task, and the loss weights and squared-error distillation follow the component study. Two further settings change one factor each. Banking77 \citep{casanueva2020banking77} contains 77 finer-grained intents from a single domain, split into seven tasks of eleven classes with a memory of 385 examples, again five per class. RoBERTa-base \citep{liu2019roberta} replaces BERT-base on CLINC150, with all other settings unchanged.

Table~\ref{tab:ctrl-text} shows the same pattern as on images in all three settings. Masking changes within-task accuracy by less than 1~pp, widens $G$ by $6.53$ to $10.04$~pp, and lowers final accuracy in every class order, by $7.51$, $9.31$, and $6.49$~pp. On CLINC150 with BERT-base, restoring later-learned classes ($(S\cup N)-\mathrm{M}$) raises final accuracy by $+7.75$~pp (95\% interval [$+6.2$, $+9.3$], 5/5) and shrinks $G$ by $7.69$~pp, leaving $(S\cup N)-\mathrm{U}=+0.24$~pp. Restoring still-unseen classes ($(S\cup F)-\mathrm{M}$) raises final accuracy by $+1.33$~pp ([$+0.4$, $+2.3$], 5/5) and shrinks $G$ by $1.42$~pp, leaving $(S\cup F)-\mathrm{U}=-6.18$~pp (0/5). Direct comparison $(S\cup N)-(S\cup F)$ yields $+6.41$~pp ([$+5.73$, $+7.10$], 5/5) with $\Delta G=-6.27$~pp. These checks show that the support effect does not depend on image data, although they do not characterize text classification in general.

\begin{table}[ht]
\centering\small
\caption{Masking in class-incremental intent classification over five class orders, including the four-arm restoration contrasts on CLINC150 with BERT-base. Absolute values in \% and paired effects ($X-Y$) in pp, with the 95\% $t$ interval and the number of positive orders for $\Delta$FAA.}
\label{tab:ctrl-text}
\begin{tabular}{l|c|cccc}
\toprule
\textbf{Condition or contrast} & FAA & Acq. & AF & $W$ & $G$ \\
\midrule
\multicolumn{6}{l}{\textit{CLINC150, BERT-base}} \\
Unmasked (U) & $91.78$ & $98.08$ & $6.81$ & $98.81$ & $7.03$ \\
Masked (M) & $84.27$ & $98.75$ & $15.51$ & $98.88$ & $14.60$ \\
$S\cup N$ & $92.02$ & $97.81$ & $6.24$ & $98.93$ & $6.92$ \\
$S\cup F$ & $85.60$ & $98.76$ & $14.10$ & $98.79$ & $13.18$ \\
$\mathrm{M}-\mathrm{U}$ & $-7.51$ {\scriptsize [$-8.6$, $-6.4$]} {\scriptsize (0/5)} & $+0.67$ & $+8.70$ & $+0.06$ & $+7.57$ \\
$(S\cup N)-\mathrm{M}$ & $+7.75$ {\scriptsize [$+6.2$, $+9.3$]} {\scriptsize (5/5)} & $-0.94$ & $-9.28$ & $+0.06$ & $-7.69$ \\
$(S\cup F)-\mathrm{M}$ & $+1.33$ {\scriptsize [$+0.4$, $+2.3$]} {\scriptsize (5/5)} & $+0.01$ & $-1.41$ & $-0.09$ & $-1.42$ \\
$(S\cup N)-\mathrm{U}$ & $+0.24$ {\scriptsize [$-0.5$, $+1.0$]} {\scriptsize (3/5)} & $-0.27$ & $-0.57$ & $+0.12$ & $-0.12$ \\
$(S\cup F)-\mathrm{U}$ & $-6.18$ {\scriptsize [$-6.9$, $-5.4$]} {\scriptsize (0/5)} & $+0.68$ & $+7.29$ & $-0.03$ & $+6.15$ \\
\midrule
\multicolumn{6}{l}{\textit{Banking77, BERT-base}} \\
Unmasked (U) & $87.10$ & $96.39$ & $10.83$ & $96.60$ & $9.49$ \\
Masked (M) & $77.80$ & $97.14$ & $22.56$ & $97.33$ & $19.53$ \\
$\mathrm{M}-\mathrm{U}$ & $-9.31$ {\scriptsize [$-10.4$, $-8.2$]} {\scriptsize (0/5)} & $+0.75$ & $+11.73$ & $+0.73$ & $+10.04$ \\
\midrule
\multicolumn{6}{l}{\textit{CLINC150, RoBERTa-base}} \\
Unmasked (U) & $92.37$ & $98.00$ & $6.08$ & $98.84$ & $6.48$ \\
Masked (M) & $85.88$ & $98.80$ & $13.86$ & $98.88$ & $13.01$ \\
$\mathrm{M}-\mathrm{U}$ & $-6.49$ {\scriptsize [$-7.9$, $-5.1$]} {\scriptsize (0/5)} & $+0.80$ & $+7.78$ & $+0.04$ & $+6.53$ \\
\bottomrule
\end{tabular}

\end{table}

\subsection{Failure Analysis of Early Sign Heuristics}
\label{app:ctrl-early}

We evaluated three candidate early signals to test whether the sign of the final $\mathrm{M}-\mathrm{U}$ accuracy effect can be selected reliably before training completes. The first candidate, the ratio of gradient norms on later-learned and stored coordinates at the end of the third task, does not separate the two signs: in ViT-Tiny it is about $85$ on CIFAR-100 and $87$ on ImageNet-100, where masking has opposite effects (Table~\ref{tab:component-probe}). The remaining two candidates compare masked and unmasked runs at the end of the second task using the difference in seen-class accuracy and the difference in task-prediction accuracy across the 84 setting--order comparisons of the vision controls in Table~\ref{tab:ctrl-early}. Across these 84 comparisons, final $\mathrm{M}-\mathrm{U}$ accuracy is negative in 77 orders, positive in 6 orders (all six from the two ImageNet-100 ViT-Tiny checkpoint controls), and exactly zero in 1 order. An order in which either the early signal or the final difference equals zero counts as a sign miss.

Because 77 of 84 comparisons are negative, raw sign-match counts must be evaluated against the baseline rule of always selecting unmasked distillation ($\mathrm{U}$). For any rule that selects $\mathrm{M}$ when its signal is strictly positive and $\mathrm{U}$ otherwise, we compute the mean accuracy shortfall relative to the post-hoc better arm, $\max(0, d) - d\,\mathbb{I}[\text{select }\mathrm{M}]$, where $d=\mathrm{FAA}(\mathrm{M})-\mathrm{FAA}(\mathrm{U})$, weighted equally across the 84 comparisons. Table~\ref{tab:ctrl-early} shows that neither task-2 heuristic outperforms always selecting $\mathrm{U}$. Always selecting $\mathrm{U}$ achieves $77/84$ sign matches and a mean shortfall of $0.229$~pp. The seen-class accuracy gap matches $77/84$ signs with a higher mean shortfall of $0.260$~pp. The task-prediction gap matches $78/84$ signs by identifying all six positive orders, yet misclassifies five negative orders and one tie as positive, including two ImageNet-100 KL ResNet-18 orders losing $7.92$ and $12.68$~pp and one ViT-B/16 order losing $6.22$~pp, raising its mean shortfall to $0.330$~pp. These shortfalls also omit the extra training cost of running both arms through the second task, the 84 comparisons share datasets and recipes rather than forming an independent validation split, and on CLINC150 text classification the task-2 seen-class difference is slightly positive even though every order ends negative. These results show that simple two-task sign heuristics do not provide a reliable selection rule over retaining unmasked distillation.

\begin{table}[ht]
\centering\small
\caption{Comparison of task-2 sign heuristics against always selecting unmasked distillation ($\mathrm{U}$) across 84 vision setting--order pairs. Rows report strict sign matches with final $\mathrm{M}-\mathrm{U}$ accuracy, and the bottom row reports mean final-accuracy shortfall relative to the post-hoc better arm.}
\label{tab:ctrl-early}
\begin{tabular}{l|ccc}
\toprule
\textbf{Setting} & \textbf{Always select U} & \textbf{Seen-class gap} & \textbf{Task-pred.\ gap} \\
\midrule
KL & $10/10$ & $9/10$ & $10/10$ \\
Checkpoint (IN-100) & $0/6$ & $6/6$ & $6/6$ \\
Checkpoint (CIFAR-100) & $6/6$ & $6/6$ & $6/6$ \\
Slow learner (CIFAR-100) & $10/10$ & $10/10$ & $10/10$ \\
Slow learner (IN-100) & $6/6$ & $6/6$ & $6/6$ \\
Seen-class-only CE & $10/10$ & $10/10$ & $10/10$ \\
Transfer benchmarks & $24/24$ & $23/24$ & $24/24$ \\
KL (IN-100) & $5/6$ & $1/6$ & $1/6$ \\
ViT-B/16 & $6/6$ & $6/6$ & $5/6$ \\
\midrule
\textbf{Total sign matches} & $\mathbf{77/84}$ & $\mathbf{77/84}$ & $\mathbf{78/84}$ \\
\textbf{Mean shortfall vs.\ oracle (pp)} & $\mathbf{0.229}$ & $0.260$ & $0.330$ \\
\bottomrule
\end{tabular}

\end{table}

\section{Relation to Concurrent Work}
\label{app:concurrent}

Concurrent work by \citet{deng2026what} also examines cached predictions in fixed-head stored-logit replay by partitioning classes according to when they were learned relative to example storage, separating classes known at storage, classes learned afterward, and classes still unseen at replay. In fixed-head DER++ trained from scratch on ten-task CIFAR-100, both studies observe that removing the matching constraint on classes learned after storage accounts for most of the accuracy drop relative to unmasked replay.

Within fixed-head DER and DER++ trained from scratch, primarily on ten-task CIFAR-100 with ResNet-18 and extended to Tiny-ImageNet, ResNet-32, additional memory sizes, and image distillation, \citet{deng2026what} ask whether the unrefreshed historical logit values of later-learned classes are themselves necessary and how much of each accuracy cost survives a post-training task-level output offset that leaves within-task rankings unchanged. On CIFAR-100 with DER++, they report that suitable fixed constants ($a=-2$ and $a=-4$) replace the unrefreshed later-class scores within a $\pm 1$~pp equivalence margin, that a task-level offset fitted on withheld training images reduces the cost of deleting later-class matching from $14.9$ to $1.8$~pp, and that value-preserving reassignment of non-gold known-class scores incurs a smaller cost ($4.3$~pp before and $4.0$~pp after the offset) that largely persists.

Our study investigates a different set of questions. Rather than replacing target values or evaluating post-training bias correction, we separate three coupled choices in the stored-logit objective, namely support restriction, averaging denominator, and nominal weight. We then evaluate same-state gradient-norm matching and static reweighting to distinguish constraint direction from scalar strength, and characterize when the net accuracy effect of identical support deletion reverses across pre-trained vision and text pipelines, KL distillation, seen-class-only cross-entropy, slow-learner fine-tuning, and public implementations of DER++, X-DER-RPC, LiDER, STAR, CSReL, and ProNC. Because our experiments evaluate trained classifiers without post-hoc task-level offsets, how post-training bias correction interacts with the setting-dependent reversals observed in pre-trained pipelines, where constraining later-learned classes narrows $G$ while simultaneously lowering within-task accuracy $W$, remains an open question.

\end{document}